\documentclass{article}

\usepackage{microtype}
\usepackage{graphicx}
\usepackage{subcaption}
\usepackage{booktabs} % for professional tables

\usepackage{multirow}
\usepackage{algorithmic}

\renewcommand{\algorithmicrequire}{\textbf{Input:}}
\renewcommand{\algorithmicensure}{\textbf{Output:}}

\usepackage{hyperref}

\usepackage[preprint]{icml2027}

\usepackage{amsmath}
\usepackage{amssymb}
\usepackage{mathtools}
\usepackage{amsthm}

\usepackage[capitalize,noabbrev]{cleveref}

\theoremstyle{plain}

\theoremstyle{definition}

\theoremstyle{remark}

\usepackage[textsize=tiny]{todonotes}

\icmltitlerunning{PTQ4SAM3D: Post-Training Quantization for 3Dfying Anything Model}

\begin{document}

\twocolumn[
  \icmltitle{PTQ4SAM3D: Post-Training Quantization for 3Dfying Anything Model}

  % the [accepted] option to the icml2027 package.


  \icmlsetsymbol{equal}{*}

  \begin{icmlauthorlist}
    \icmlauthor{Wenlun Zhang}{Keio}
    \icmlauthor{Yunshan Zhong}{HNU}
    \icmlauthor{Zihao Ding}{Keio}
    \icmlauthor{Zhen Xu}{Keio}
    \icmlauthor{Xinghao Lu}{Keio}
    \icmlauthor{Kentaro Yoshioka}{Keio}
  \end{icmlauthorlist}

  \icmlaffiliation{Keio}{Department of Electronics and Electrical Engineering, Keio University, Kanagawa, Japan}
  \icmlaffiliation{HNU}{School of Computer Science and Technology, Hainan University, Hainan, China}

  \icmlcorrespondingauthor{Yunshan Zhong}{yszhong01@gmail.com}

  \icmlkeywords{Machine Learning, ICML}

  \vskip 0.3in
]



\printAffiliationsAndNotice{}  % no special notice (required even if empty)

\begin{abstract}
Despite its remarkable 3D object reconstruction capabilities, SAM3D incurs substantial computational costs that hinder practical deployment. Post-Training Quantization (PTQ) offers a promising solution, yet existing methods exhibit considerable performance degradation. Our investigation reveals two distinctive quantization challenges: distributional heterogeneity within the Mixture-of-Transformers architecture and nonuniform geometric sensitivity to quantization errors. To address these challenges, we propose PTQ4SAM3D, an architecture- and geometry-aware PTQ framework. Cross-Stream Reparameterization (CSR) reconciles the distinct scaling requirements of the shape and pose streams and balances heterogeneous query and key distributions through equivalent transformations at no additional inference cost. Geometry-Preserving Reconstruction (GPR) incorporates geometric information into block-wise reconstruction to prioritize boundary feature fidelity and preserve local feature contrasts. Extensive experiments across two datasets demonstrate the consistent superiority of PTQ4SAM3D across varying quantization precisions and baselines. Our GPU acceleration engine further achieves up to 1.72$\times$ end-to-end speedup over FP16 inference on the NVIDIA RTX 5090.
\textbf{Training code and Acceleration Engine is available at} \href{https://github.com/Wenlun-Zhang/PTQ4SAM3D}{\textit{https://github.com/Wenlun-Zhang/PTQ4SAM3D}}
\end{abstract}

\section{Introduction}

SAM3D~\cite{SAM3D} is a powerful generative foundation model for 3D object reconstruction, demonstrating remarkable capabilities across diverse real-world scenarios, with broad applications in augmented and virtual reality~\cite{Object_Wake-up}, robotics~\cite{ZeroGrasp}, and digital content creation~\cite{MakeIt3D}. However, its large model size and computationally intensive iterative generation process pose significant challenges for deployment on resource-constrained devices~\cite{Fast-SAM3D}.

Model quantization~\cite{White_Paper} offers a promising solution by representing weights and activations with low-bit integers, thereby reducing memory requirements and facilitating efficient hardware execution~\cite{AHCPTQ,AHCQ-SAM}. Quantization-Aware Training (QAT)~\cite{LSQ,APoT,Q-ViT} incorporates quantization effects into the training process, allowing models to adapt to reduced numerical precision. However, applying QAT to SAM3D is particularly challenging due to its computationally expensive multi-stage training pipeline, which involves large-scale synthetic pretraining and subsequent alignment with real-world 3D data~\cite{SAM3D}. In contrast, Post-Training Quantization (PTQ)~\cite{APQ,D4C,RSMAQ,SNNQ,PTQ4ViT,FIMA-Q} quantizes pretrained models using only a small calibration dataset without extensive retraining, making it a particularly attractive approach for the efficient deployment of SAM3D.

Despite recent advances in PTQ for Transformers, SAM3D remains largely unexplored in the context of quantization, and existing approaches fail to maintain satisfactory performance under aggressive quantization. We attribute this limitation to two distinctive challenges inherent in its architectural and geometric characteristics. First, the Mixture-of-Transformers (MoT) architecture introduces pronounced activation distribution discrepancies across the shape and pose streams (Fig.~\ref{Fig_Challenge_Heterogeneity_AdaLN}) and between queries and keys (Fig.~\ref{Fig_Challenge_Heterogeneity_RMSNorm}). Such heterogeneity is difficult to mitigate through conventional reparameterization due to the constraints imposed by shared modulation parameters and cross-stream attention interactions. Second, the spatial representation of SAM3D gives rise to nonuniform geometric sensitivity to quantization errors. As illustrated in Fig.~\ref{Fig_Spatial_Error_Occupancy}, shape tokens near object boundaries are particularly susceptible to quantization errors, which translate into localized voxel occupancy flips upon decoding, compromising structural integrity and surface fidelity. Conventional block-wise reconstruction, however, treats all tokens uniformly without accounting for their varying geometric significance, limiting its ability to preserve fine-grained geometric structures.

To overcome these challenges, we propose PTQ4SAM3D, an architecture- and geometry-aware PTQ framework specifically designed for SAM3D. First, we develop Cross-Stream Reparameterization (CSR), which mitigates activation distribution heterogeneity while respecting the architectural constraints of MoT. CSR reconciles the distinct channel-wise scaling preferences of the shape and pose streams through a shared reparameterization that balances their quantization errors under shared modulation parameters. Furthermore, CSR leverages the affine parameters of query and key normalization to reshape their activation distributions without altering intra- or cross-stream attention computations. By folding all transformations into existing model parameters, CSR improves quantization performance without incurring additional inference overhead. Second, we propose Geometry-Preserving Reconstruction (GPR) to account for the varying geometric significance of shape tokens during block-wise reconstruction. Specifically, GPR leverages decoded voxel occupancy to identify geometrically sensitive boundary tokens and introduces two complementary reconstruction objectives that prioritize boundary feature reconstruction and preserve local feature contrasts between neighboring tokens, thereby maintaining geometric integrity and surface fidelity. Extensive experiments across two datasets demonstrate that PTQ4SAM3D consistently achieves superior performance on both shape and layout metrics across varying quantization precisions, even outperforming advanced PTQ methods that incur additional inference overhead. Beyond quantization accuracy, we demonstrate practical inference acceleration through a tailored GPU acceleration engine, achieving up to 1.72$\times$ end-to-end speedup over FP16 inference on the NVIDIA RTX 5090.

\section{Related Works}

\textbf{3Dfying Anything Model.} SAM3D~\cite{SAM3D} has emerged as a versatile foundation model for visually grounded 3D reconstruction, inspiring a growing body of research across diverse downstream applications. Its powerful 3D generative priors have been leveraged for physics-based interactive simulation~\cite{SAM3D-Phys}, multi-view scene reconstruction~\cite{Scene-SAM3D}, robotic grasping and manipulation~\cite{SAM3D_VLA}, and dynamic hand-object interaction reconstruction~\cite{GraG}. Related efforts, including SAM3D Body~\cite{SAM3D_Body} and SAM3D Animal~\cite{SAM3D_Animal}, further extend promptable 3D reconstruction to humans and animals. Despite its versatility, SAM3D incurs substantial inference costs. Fast-SAM3D~\cite{Fast-SAM3D} addresses this bottleneck by exploiting computational redundancy through token pruning, aggregation, and caching. However, model quantization, a complementary approach to efficient inference, remains largely unexplored for SAM3D. Our work narrows this gap by investigating the unique quantization challenges of SAM3D and developing a dedicated PTQ framework.

\textbf{Post-Training Quantization.} Conventional PTQ methods improve quantization accuracy through adaptive rounding~\cite{Adaround} and block-wise reconstruction~\cite{BRECQ}. For Transformer-based models, various techniques have been developed to address quantization-unfriendly activation distributions~\cite{PTQ4ViT}. Among them, reparameterization-based methods, such as SmoothQuant~\cite{SmoothQuant} and RepQ-ViT~\cite{RepQ}, leverage mathematically equivalent transformations to improve quantizability without incurring additional inference overhead. For Diffusion Transformers, early studies~\cite{PTQ4DiT,ViDiT-Q} address timestep-dependent activation variations through channel-wise distribution balancing. Other approaches further improve low-bit quantization accuracy by introducing lightweight computations, such as online rotations~\cite{QuaRot,VETA-DiT} and high-precision low-rank branches~\cite{SVDQuant}. Recent efforts have also extended PTQ to 3D vision foundation models, such as VGGT~\cite{QuantVGGT,QVGGT}. However, PTQ for SAM3D remains largely unexplored. We address this gap by developing an architecture- and geometry-aware PTQ framework that enables efficient 3D generation at no additional inference cost.

\section{Methodology}

\subsection{Preliminaries}
\label{Chapt_Preliminaries}

\begin{figure*}[htbp]
    \centering
    \includegraphics[width=\textwidth]{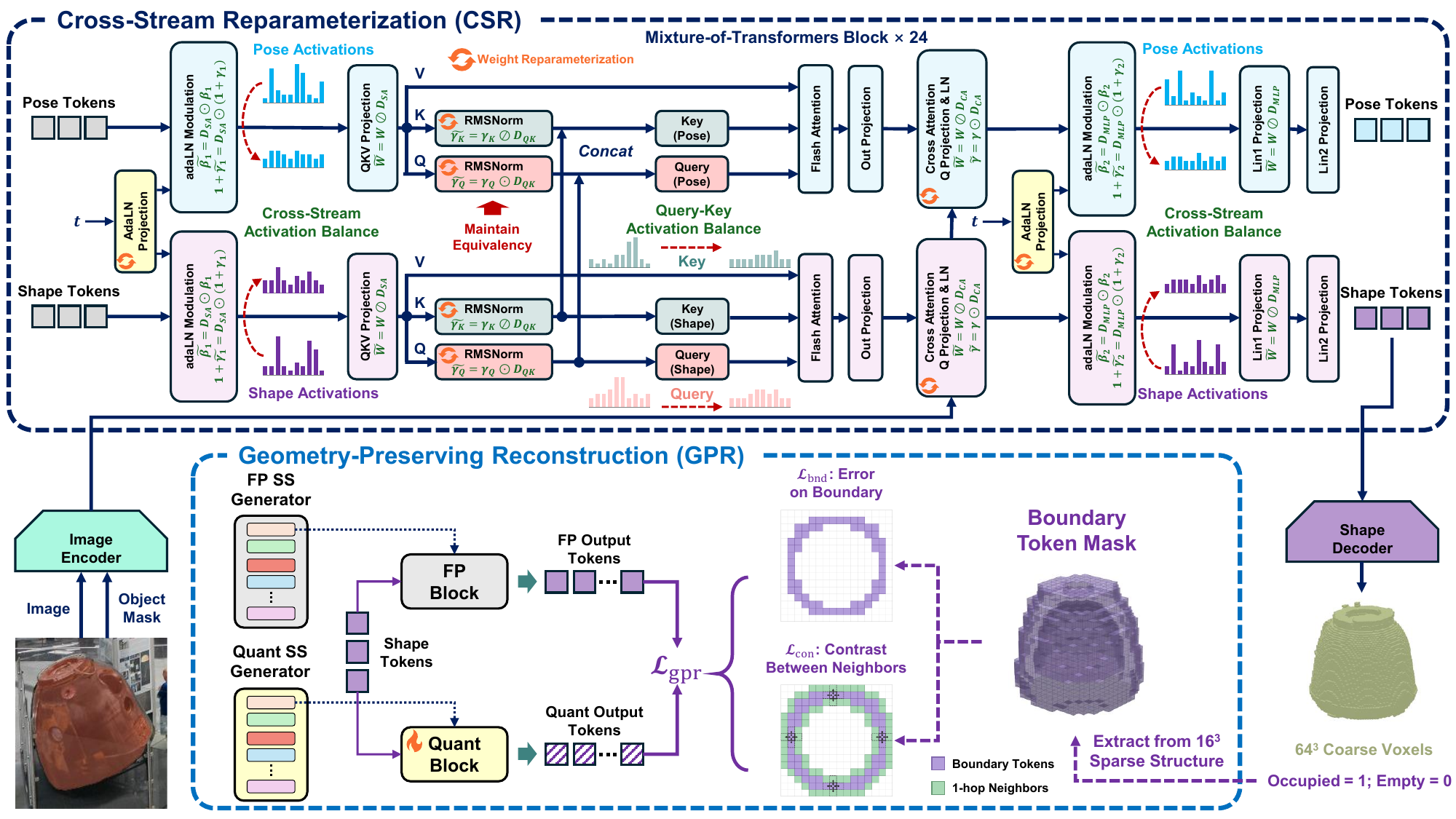}
    \caption{Overview of PTQ4SAM3D. CSR leverages weight reparameterization to balance cross-stream and query–key activation distributions and reshape cross-attention query distributions without incurring any additional inference overhead. GPR guides block-wise reconstruction of the SS generator using decoder-derived boundary token masks, preserving geometric integrity and surface fidelity.}
    \label{Fig_PTQ4SAM3D_Framework}
\end{figure*}

\textbf{SAM3D Model Architecture.} SAM3D employs a Sparse Structure (SS) generator comprising 24 MoT blocks to jointly model object geometry and pose. As illustrated in Fig.~\ref{Fig_PTQ4SAM3D_Framework}, timestep embeddings condition both streams through stream-specific Adaptive Layer Normalization (AdaLN) modulation. The two streams maintain independent projections while exchanging information through joint self-attention. Pose tokens encode the spatial layout of the object, whereas shape tokens are spatially arranged into a $16^3$ latent grid. The shape decoder subsequently maps these tokens to a $64^3$ binary voxel occupancy grid, indicating occupied and empty spatial locations. The resulting sparse structure serves as the foundation for subsequent geometry refinement and appearance generation.

\textbf{Quantization Setup.} We first establish a PTQ baseline for SAM3D before investigating its model-specific quantization challenges. Given the substantial token- and step-wise variations (Appendix~\ref{Chapt_Appendix_Token_Step_Variation}) in activation distributions arising from heterogeneous shape and pose representations, we adopt static per-channel symmetric weight quantization and dynamic per-token asymmetric activation quantization. Weight scaling factors are determined offline and applied after accumulation without introducing additional computational overhead, while activation quantization accommodates token- and step-wise variations with only a lightweight online min/max search per token. For example, asymmetric quantization and dequantization are defined as:
\begin{equation}
x_{q} = \text{clamp} \left( \left\lfloor \frac{x}{s} \right\rceil + z, 0, 2^k - 1 \right),
\label{Eq_Quantion}
\end{equation}
\begin{equation}
x \approx \hat{x} = s \cdot (x_{q} - z),
\label{Eq_Dequantization}
\end{equation}
where $s$, $z$, and $k$ denote the scaling factor, zero-point, and quantization bit-width, respectively. We further employ block-wise reconstruction~\cite{BRECQ} to improve generation quality by jointly optimizing the weight rounding parameters~\cite{Adaround} within each block:
\begin{equation}
\underset{\boldsymbol{\alpha}_l}{\min} \;\mathcal{L}_{\mathrm{rec}}^{(l)} = \frac{1}{2} \sum_{i\in\{\mathbb{S},\mathbb{P}\}} \mathbb{E}_{\mathbf{X}_l}
\left[ \frac{\left\| \mathcal{B}_{l,i}(\mathbf{X}_l) - \widehat{\mathcal{B}}_{l,i} (\mathbf{X}_l;\boldsymbol{\alpha}_l) \right\|_F^2}{N_iD_i} \right].
\label{Eq_Block_Recon}
\end{equation}
Here, $i\in\{\mathbb{S},\mathbb{P}\}$ indexes the shape and pose streams, respectively, and $\mathcal{B}_{l,i}$ and $\widehat{\mathcal{B}}_{l,i}$ denote their corresponding FP and quantized block outputs. $\mathbf{X}_l$ is the shared calibration input, and $\boldsymbol{\alpha}_l$ comprises the learnable weight rounding parameters. Normalization by the token count $N_i$ and feature dimension $D_i$ ensures equal weighting of the two streams despite their different sizes.

\begin{figure}[t!]
\centering
\begin{subfigure}{\linewidth}
    \centering
    \includegraphics[width=\linewidth]{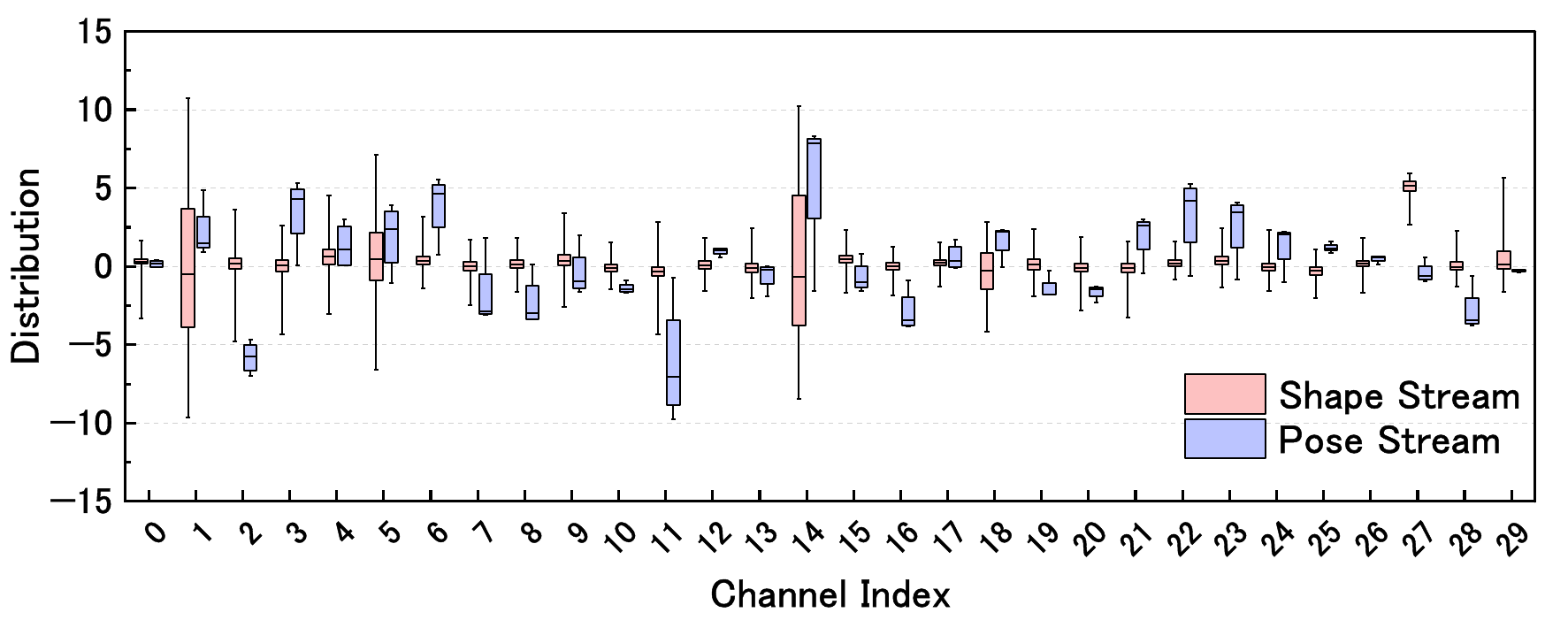}
    \caption{QKV projection activations in the 21st self-attention block.}
    \label{Fig_Challenge_Heterogeneity_AdaLN}
\end{subfigure}
\hfill
\begin{subfigure}{\linewidth}
        \includegraphics[width=\linewidth]{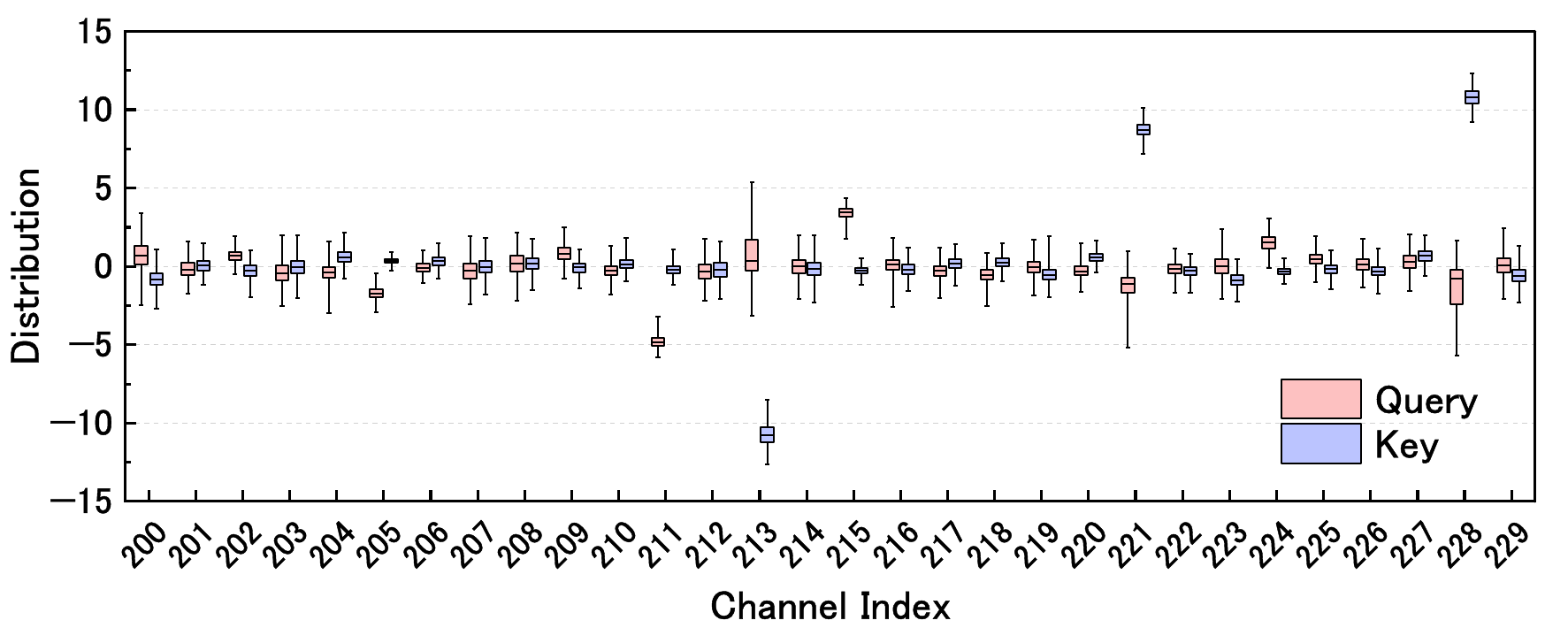}
        \caption{Query and key activations in the 23rd self-attention block.}
        \label{Fig_Challenge_Heterogeneity_RMSNorm}
\end{subfigure}
\caption{Distributional heterogeneity between shape/pose streams and query/key activations, posing challenges to quantization-oriented reparameterization. Activations are sampled from 30 consecutive channels at the first timestep of the SS generator.}
\label{Fig_Challenge_Heterogeneity}
\end{figure}

\subsection{Challenges on SAM3D Quantization}
\label{Chapt_Quant_Challenges}

Building upon the above quantization setup, we investigate the characteristics of SAM3D and identify two major bottlenecks that limit its quantization performance.

\textbf{Heterogeneity in Mixture-of-Transformers.} Similar to conventional Transformers, SAM3D exhibits channel-wise activation outliers in its QKV and MLP projections. However, its MoT architecture introduces additional distributional heterogeneity and reparameterization constraints. First, as shown in Fig.~\ref{Fig_Challenge_Heterogeneity_AdaLN}, the shape and pose streams exhibit heterogeneous activation distributions, with outliers concentrated in different channels. While conventional reparameterization transfers quantization difficulty from activations to weights through equivalent transformations of projection weights and AdaLN parameters~\cite{PTQ4DiT}, the shared timestep projection couples these transformations across streams, complicating stream-specific distribution optimization. Second, query and key activations exhibit distinct distributions during self-attention, as shown in Fig.~\ref{Fig_Challenge_Heterogeneity_RMSNorm}. While the preceding RMSNorm layers offer an opportunity to reshape these distributions, preserving the equivalence of the QK dot product requires reciprocal channel-wise scaling~\cite{OmniQuant}, necessitating joint consideration of both distributions. Consequently, SAM3D introduces additional cross-stream and activation-to-activation trade-offs, posing unique challenges to reparameterization.

\begin{figure}[t!]
\centering
\begin{subfigure}{\linewidth}
    \centering
    \includegraphics[width=\linewidth]{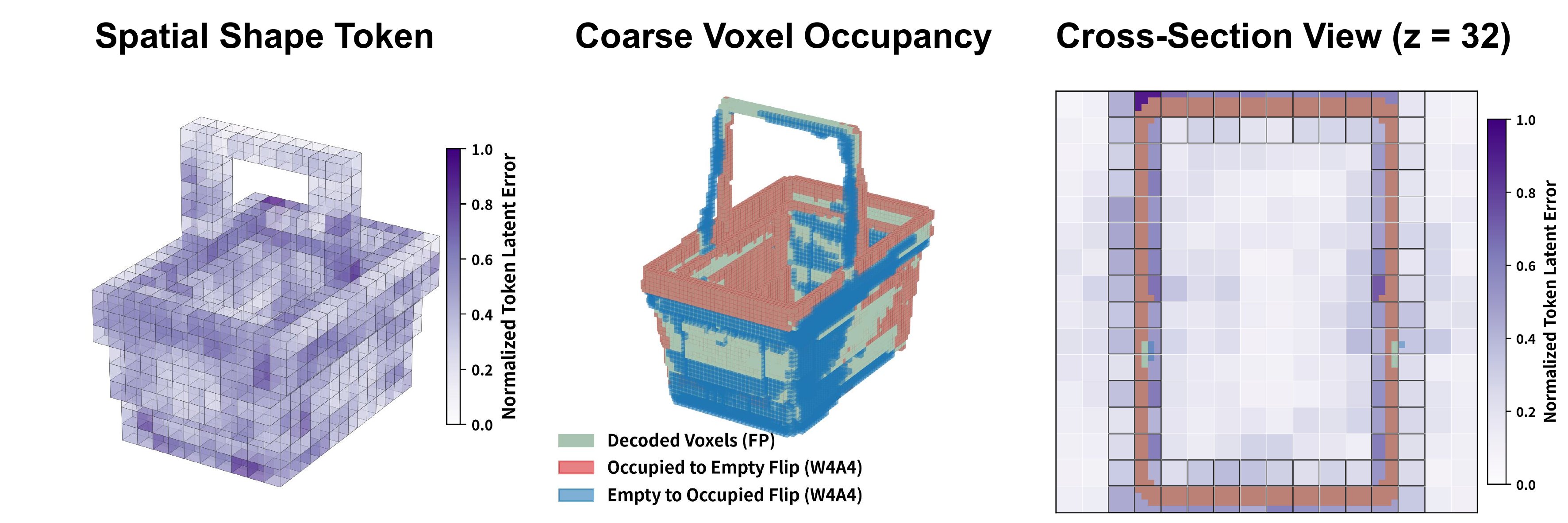}
    \caption{Basket.}
    \label{Fig_Spatial_Error_Occupancy_Basket}
\end{subfigure}
\hfill
\begin{subfigure}{\linewidth}
        \includegraphics[width=\linewidth]{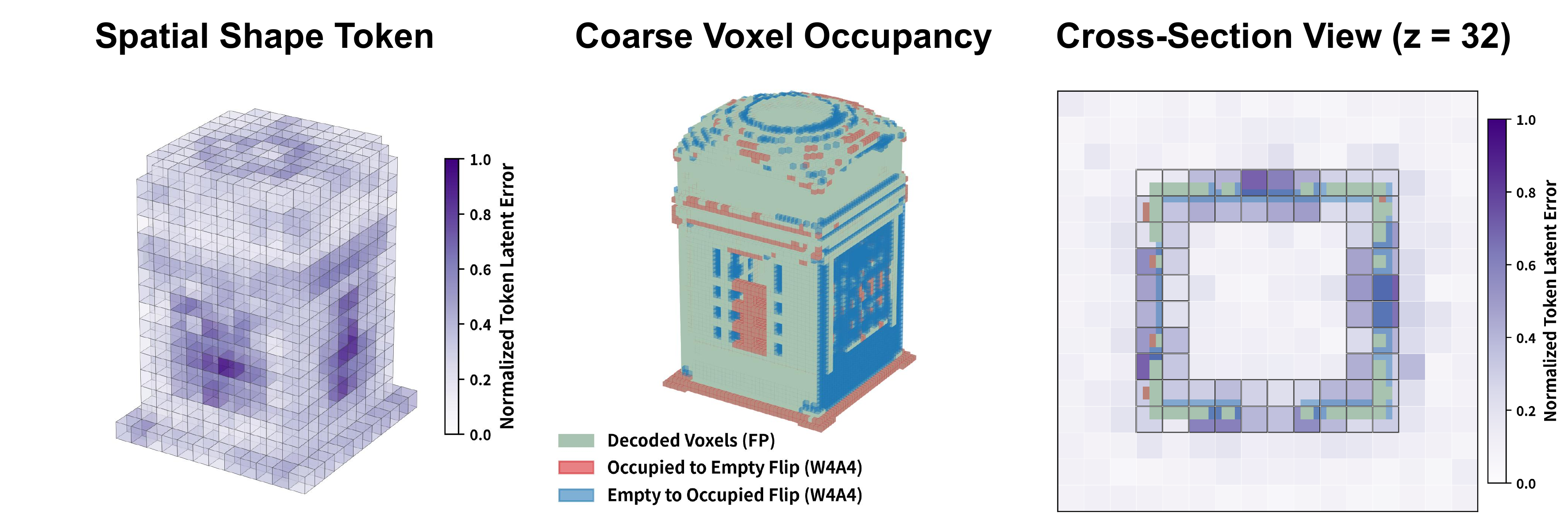}
        \caption{Telephone booth.} 
        \label{Fig_Spatial_Error_Occupancy_Telephone}
\end{subfigure}
\caption{Spatial distribution of shape token quantization errors and the resulting voxel occupancy flips. Quantization errors are particularly pronounced along the object boundary, inducing occupancy flips in the decoded voxel grid. Results are obtained by comparing FP and W4A4 models on two randomly selected samples depicting a basket and a telephone booth.}
\label{Fig_Spatial_Error_Occupancy}
\end{figure}

\textbf{Nonuniform Geometric Quantization Sensitivity.} As shown in the left column of Fig.~\ref{Fig_Spatial_Error_Occupancy}, we visualize the spatial distribution of quantization errors in shape tokens before decoding, with darker colors indicating larger errors. Interestingly, quantization errors are particularly pronounced in tokens near the object surface. These localized errors in the latent space induce binary occupancy flips when shape tokens are decoded into coarse voxels by the shape decoder. As illustrated in the middle column, quantization causes originally empty voxels to become occupied and vice versa, compromising the geometric integrity of the generated SS. Such geometric perturbations hinder the reconstruction of intricate geometries and surface smoothness. The cross-sectional views in the right column further highlight the spatial correspondence between latent quantization errors and occupancy flips along object boundaries. Consequently, minimizing overall feature reconstruction errors does not necessarily preserve geometric fidelity, posing an additional challenge to learning optimal quantization parameters.

\subsection{PTQ4SAM3D}

To address the aforementioned challenges, we propose PTQ4SAM3D, a PTQ framework that integrates CSR and GPR to improve quantization performance without incurring additional inference overhead, as illustrated in Fig.~\ref{Fig_PTQ4SAM3D_Framework}. The detailed training algorithm is provided in Appendix~\ref{Chapt_Appendix_Training_Algorithm}.

\subsubsection{Cross-Stream Reparameterization}

To address the aforementioned challenges arising from distributional heterogeneity, we revisit the distinctive MoT architecture of SAM3D and uncover inherent opportunities for reparameterization. Although different streams exhibit distinct salient channels, their channel-wise salience patterns remain stable across input samples (Appendix~\ref{Chapt_Appendix_Sample_Consistency}), providing an opportunity to address such heterogeneity through static reparameterization. Building upon these insights, CSR reshapes and balances heterogeneous activation distributions while preserving mathematical equivalence, enabling accurate quantization at no additional inference cost.

\textbf{Cross-Stream Activation Balance.} PTQ4DiT~\cite{PTQ4DiT} mitigates activation outliers through equivalent reparameterization that shifts quantization difficulty from activations to weights. Following this principle, we exploit the AdaLN modulation mechanism in SAM3D to reshape activations via transformations foldable into the preceding linear projection (Fig.~\ref{Fig_PTQ4SAM3D_Framework}). Taking the QKV projections in self-attention as an example, their input activations in stream $i\in\{\mathbb{S},\mathbb{P}\}$ are formulated as:
\begin{equation}
    \mathbf{X}_i = \mathrm{LN}(\mathbf{Z}_i) \odot (1+\boldsymbol{\gamma}_1) + \boldsymbol{\beta}_1,
\label{Eq_AdaLN}
\end{equation}
where $\mathbf{Z}_i$ represents the input tokens of stream $i$, and $\boldsymbol{\gamma}_1$ and $\boldsymbol{\beta}_1$ are timestep-dependent modulation parameters. Introducing a channel-wise scaling vector $\mathbf{D}_{\mathrm{SA}}$ yields the following equivalent transformations:
\begin{equation}
\begin{gathered}
    1+\widetilde{\boldsymbol{\gamma}}_1 = \mathbf{D}_{\mathrm{SA}} \odot (1+\boldsymbol{\gamma}_1),
    \quad
    \widetilde{\boldsymbol{\beta}}_1 = \mathbf{D}_{\mathrm{SA}} \odot \boldsymbol{\beta}_1, \\
    \widetilde{\mathbf{W}}_i = \mathbf{W}_i \oslash \mathbf{D}_{\mathrm{SA}},
\end{gathered}
\label{Eq_AdaLN_Reparam}
\end{equation}
where weight scaling is performed along the input channel dimension. These transformations reshape the activation distribution while preserving the original projection output:
\begin{equation}
    \widetilde{\mathbf{X}}_i \widetilde{\mathbf{W}}_i^\top = \mathbf{X}_i\mathbf{W}_i^\top.
\label{Eq_AdaLN_Equivalence}
\end{equation}
However, the distinctive MoT architecture of SAM3D imposes an additional constraint on reparameterization: the shared AdaLN modulation parameters require identical scaling factors across the shape and pose streams, despite their substantially different activation distributions (Sec.~\ref{Chapt_Quant_Challenges}). To reconcile these conflicting scaling requirements, we first derive individual balancing vectors $\mathbf{D}_i$ for each stream, whose $c$-th element is given by:
\begin{equation}
    D_{i,c} = \sqrt{\frac{\max_{p,o}|W^{p}_{i,o,c}|}{\max_n|X_{i,n,c}|}},
    \quad i\in\{\mathbb{S},\mathbb{P}\},
\label{Eq_Balance_Factors}
\end{equation}
where $p$, $c$, $o$, and $n$ index the QKV projections, input channels, output channels, and calibration tokens, respectively. We then geometrically interpolate between the stream-specific balancing vectors to obtain a set of shared scaling candidates:
\begin{equation}
    \mathbf{D}_{\mathrm{SA}}(\tau) = \mathbf{D}_\mathbb{S}^{1-\tau} \odot \mathbf{D}_\mathbb{P}^\tau,
\label{Eq_Cadidate_Interpolation}
\end{equation}
where $\tau \in \{0,0.05,\ldots,1\}$ controls the trade-off between the two streams. To account for potential disparities in the scale of quantization errors across two streams, we define the relative reconstruction error for candidate evaluation as:
\begin{equation}
    \mathcal{R}_i(\tau) = \frac{\|\widehat{\mathbf{Y}}_i(\tau) - \mathbf{Y}_i\|_F^2}{\|\widehat{\mathbf{Y}}_i^{\mathrm{base}} - \mathbf{Y}_i\|_F^2},
\label{Eq_Relative_Reconstruction_Error}
\end{equation}
where $\mathbf{Y}_i$ is the FP output, and $\widehat{\mathbf{Y}}_i(\tau)$ and $\widehat{\mathbf{Y}}_i^{\mathrm{base}}$ are the quantized outputs with and without reparameterization, respectively. This normalization facilitates balanced cross-stream optimization despite disparities in tensor sizes and baseline errors. The optimal candidate is obtained by minimizing the aggregate relative reconstruction error:
\begin{equation}
    \tau^* = \underset{\tau} {\arg\min} \left[\mathcal{R}_\mathbb{S}(\tau) + \mathcal{R}_\mathbb{P}(\tau) \right].
\label{Eq_AdaLN_Search_Objective}
\end{equation}
The selected $\mathbf{D}_{\mathrm{SA}}(\tau^*)$ serves as the initial cross-stream scaling vector for self-attention. Applying the same procedure to the AdaLN modulation preceding the MLP projections yields its MLP counterpart, $\mathbf{D}_{\mathrm{MLP}}$.

\textbf{Query-Key Activation Balance.} Beyond activation-to-weight balancing, the heterogeneous query and key distributions (Fig.~\ref{Fig_Challenge_Heterogeneity_RMSNorm}) necessitate activation-to-activation balancing. While existing approach~\cite{OmniQuant} achieves such balancing through reciprocal scaling of projection weights, we identify the RMSNorm layers between the QK projections and attention computation in SAM3D as an architectural opportunity to reshape activation distributions without perturbing projection weights (Fig.~\ref{Fig_PTQ4SAM3D_Framework}). Specifically, the query and key activations of stream $i$ are formulated as:
\begin{equation}
\begin{aligned}
    \mathbf{Q}_i
    &= \mathrm{RMSNorm}(\mathbf{q}_i;\boldsymbol{\gamma}_{Q,i}), \\
    \mathbf{K}_i
    &= \mathrm{RMSNorm}(\mathbf{k}_i;\boldsymbol{\gamma}_{K,i}),
\end{aligned}
\label{Eq_QK_RMSNorm}
\end{equation}
where $\boldsymbol{\gamma}_{Q,i}$ and $\boldsymbol{\gamma}_{K,i}$ denote the respective learnable scaling parameters of the RMSNorm layers. We introduce a channel-wise scaling vector $\mathbf{D}_{\mathrm{QK}}$ to directly incorporate reciprocal scaling into these parameters:
\begin{equation}
    \widetilde{\boldsymbol{\gamma}}_{Q,i}
    = \boldsymbol{\gamma}_{Q,i} \odot \mathbf{D}_{\mathrm{QK}},
    \quad
    \widetilde{\boldsymbol{\gamma}}_{K,i}
    = \boldsymbol{\gamma}_{K,i} \oslash \mathbf{D}_{\mathrm{QK}}.
\label{Eq_QK_Reparameterization}
\end{equation}
However, as illustrated in Fig.~\ref{Fig_PTQ4SAM3D_Framework}, the shape and pose streams interact through joint self-attention. Consequently, independent stream-wise reparameterization preserves intra-stream query-key dot products but does not guarantee their cross-stream counterparts. We therefore adopt a shared scaling vector $\mathbf{D}_{\mathrm{QK}}$ across both streams, ensuring that:
\begin{equation}
    \widetilde{\mathbf{Q}}_i \widetilde{\mathbf{K}}_j^\top = \mathbf{Q}_i\mathbf{K}_j^\top, \quad i,j\in\{\mathbb{S},\mathbb{P}\}.
\label{Eq_QK_Equivalence}
\end{equation}
To balance the channel-wise magnitudes of query and key activations, we initialize $\mathbf{D}_{\mathrm{QK}}$ using the activation statistics of the shape stream, which offers a substantially larger sample of tokens for statistical estimation. The scaling factor corresponding to head $h$ and channel $c$ is given by:
\begin{equation}
    D_{\mathrm{QK},h,c} = \sqrt{\frac{P_{99}(|K_{\mathbb{S},h,c}|)}{P_{99}(|Q_{\mathbb{S},h,c}|)}},
\label{Eq_QK_Balance_Factors}
\end{equation}
where $P_{99}(\cdot)$ denotes the 99th percentile computed over calibration tokens to reduce sensitivity to extreme activation values. The resulting scaling vector balances the channel-wise magnitudes of query and key activations in the shape stream while preserving cross-stream attention equivalence.

\textbf{Cross-Attention Query Reshaping.} We further exploit the LayerNorm layers preceding the cross-attention query projections to alleviate inter-channel variations in activation ranges~\cite{RepQ}. Introducing a stream-specific scaling vector $\mathbf{D}_{\mathrm{CA},i}$ yields the following mathematically equivalent transformations:
\begin{equation}
\begin{gathered}
    \widetilde{\boldsymbol{\gamma}}_i = \boldsymbol{\gamma}_i \odot \mathbf{D}_{\mathrm{CA},i},
    \quad
    \widetilde{\boldsymbol{\beta}}_i = \boldsymbol{\beta}_i \odot \mathbf{D}_{\mathrm{CA},i}, \\
    \widetilde{\mathbf{W}}_i^Q = \mathbf{W}_i^Q \oslash \mathbf{D}_{\mathrm{CA},i},
\end{gathered}
\label{Eq_CA_Reparameterization}
\end{equation}
where $\boldsymbol{\gamma}_i$ and $\boldsymbol{\beta}_i$ denote the LayerNorm affine parameters. Unlike the preceding schemes, the stream-specific LayerNorm layers and query projections permit independent scaling optimization. To alleviate inter-channel activation variation without excessively increasing weight quantization difficulty, we employ a partial range equalization scheme:
\begin{equation}
    D_{\mathrm{CA},i,c}(\lambda) = \left(\frac{\bar{r}_i}{r_{i,c}}\right)^\lambda,
\label{Eq_CA_Balance_Factors}
\end{equation}
where $r_{i,c}$ denotes the activation range of channel $c$ over the calibration tokens, and $\bar{r}_i$ is the mean range across channels. The exponent $\lambda \in \{0,0.05,\ldots,1\}$ governs the degree of range equalization and is independently selected for each stream to minimize the relative reconstruction error (Eq.~\ref{Eq_Relative_Reconstruction_Error}) of the query projection output.

\textbf{Joint Refinement via Training.} The scaling vectors derived from above schemes serve as initializations rather than fixed parameters. We further refine them as learnable parameters within the block-wise reconstruction framework introduced in Eq.~\ref{Eq_Block_Recon}, with logarithmic parameterization to ensure positivity. After optimization, all scaling vectors are folded into the corresponding model parameters without incurring additional inference overhead.

\subsubsection{Geometry-Preserving Reconstruction}

As revealed in Sec.~\ref{Chapt_Quant_Challenges}, quantization errors in shape tokens near object boundaries induce localized voxel occupancy flips upon decoding, compromising geometric integrity and surface fidelity. However, conventional block-wise reconstruction (Eq.~\ref{Eq_Block_Recon}) minimizes reconstruction errors uniformly across shape tokens, overlooking their heterogeneous geometric significance. Motivated by this observation, we propose GPR, which leverages geometric information to guide latent-space reconstruction, emphasizing the preservation of boundary features and their local spatial relationships.

As illustrated in Fig.~\ref{Fig_PTQ4SAM3D_Framework}, we first extract the geometric boundary of each calibration sample from the coarse voxel occupancy $\mathbf{O}\in\{0,1\}^{64\times64\times64}$ generated by the FP shape decoder. Specifically, we identify a surface band through morphological dilation and erosion:
\begin{equation}
    \mathcal{S} = \mathrm{Dilate}_3(\mathbf{O}) - \mathrm{Erode}_3(\mathbf{O}),
    \label{Eq_Surface_Band}
\end{equation}
where both morphological operations employ a $3\times3\times3$ neighborhood. To map the surface band $\mathcal{S}$ from voxel space to latent space, we exploit the spatial correspondence between each shape token and its associated $4^3$ voxel region. Tokens whose regions overlap with $\mathcal{S}$ constitute the boundary token set $\mathcal{B}$. The resulting mask is computed per calibration sample and reused across all reconstruction blocks.

Let $\mathbf{y}_j$ and $\widehat{\mathbf{y}}_j$ denote the FP and quantized block outputs of the $j$-th shape token, respectively, and $\mathbf{e}_j=\widehat{\mathbf{y}}_j-\mathbf{y}_j$ denote its reconstruction error. Based on the identified boundary tokens, we introduce two complementary loss terms to preserve geometric fidelity: \textbf{i) Boundary Reconstruction Loss}, which prioritizes geometrically sensitive tokens by imposing an additional penalty on the reconstruction errors of boundary tokens:
\begin{equation}
    \mathcal{L}_{\mathrm{bnd}} = \frac{1}{|\mathcal{B}|} \sum_{j\in\mathcal{B}} \|\mathbf{e}_j\|_2^2.
    \label{Eq_Boundary_Loss}
\end{equation}
\textbf{ii) Neighbor Contrast Preservation Loss}, which complements the boundary reconstruction loss by explicitly preserving local feature relationships between neighboring tokens. As illustrated in Fig.~\ref{Fig_PTQ4SAM3D_Framework}, we construct a set of 1-hop neighboring token pairs $\mathcal{E}$, with at least one token in each pair belonging to $\mathcal{B}$. For each pair $(j,k)\in\mathcal{E}$, we define the unit FP contrast direction as:
\begin{equation}
    \mathbf{u}_{jk} = \frac{\mathbf{y}_j-\mathbf{y}_k}{\|\mathbf{y}_j-\mathbf{y}_k\|_2}.
    \label{Eq_Contrast_Direction}
\end{equation}
The neighbor contrast preservation loss is formulated as:
\begin{equation}
    \mathcal{L}_{\mathrm{con}} = \frac{1}{|\mathcal{E}|} \sum_{(j,k)\in\mathcal{E}} \left[(\mathbf{e}_j-\mathbf{e}_k)^\top \mathbf{u}_{jk} \right]^2,
    \label{Eq_Contrast_Loss}
\end{equation}
which suppresses differential reconstruction errors along the original FP contrast directions while remaining insensitive to common-mode errors, thereby preserving local feature contrasts. Combining the two complementary loss terms yields our geometry-preserving reconstruction loss:
\begin{equation}
    \mathcal{L}_{\mathrm{gpr}} = \mathcal{L}_{\mathrm{bnd}} + \mathcal{L}_{\mathrm{con}}.
    \label{Eq_Gpr_Loss}
\end{equation}
Finally, we derive the overall optimization objective of PTQ4SAM3D by combining the conventional block-wise reconstruction loss $\mathcal{L}_{\mathrm{rec}}$ (Eq.~\ref{Eq_Block_Recon}) with the geometry-preserving loss $\mathcal{L}_{\mathrm{gpr}}$. By incorporating geometric constraints during block-wise reconstruction, PTQ4SAM3D prioritizes geometrically sensitive features and their local spatial relationships while maintaining overall reconstruction fidelity.

\begin{table*}[htbp]
\tiny
\centering
\caption{Comparison of PTQ4SAM3D with state-of-the-art quantization methods on shape metrics across two datasets under varying bit-width configurations. W/A denotes the weight/activation bit-widths. Our method consistently achieves the best performance.}
\label{Table_PTQ4SAM3D_Shape_Results}
\begin{tabular}{c|c|c|c|ccc|c|ccc|c|ccc}
\toprule
\multirow{2}{*}{\textbf{Dataset}} & \multirow{2}{*}{\textbf{Method}} & \multirow{2}{*}{\textbf{Cost-Free}} & \multicolumn{4}{c|}{\textbf{F1@0.01 ($\uparrow$)}} & \multicolumn{4}{c|}{\textbf{vIoU ($\uparrow$)}} & \multicolumn{4}{c}{\textbf{EMD ($\downarrow$)}} \\
\cmidrule(lr){4-7} \cmidrule(lr){8-11} \cmidrule(lr){12-15}
 & & & \textbf{FP} & \textbf{W4A4} & \textbf{W4A8} & \textbf{W8A8} & \textbf{FP} & \textbf{W4A4} & \textbf{W4A8} & \textbf{W8A8} & \textbf{FP} & \textbf{W4A4} & \textbf{W4A8} & \textbf{W8A8} \\
\midrule
\multirow{7}{*}{\textbf{SA3DAO}} 
& SmoothQuant & $\checkmark$ & \multirow{7}{*}{0.2109} & 0.1805 & 0.1896 & 0.2064 & \multirow{7}{*}{0.2150} & 0.1838 & 0.1952 & 0.2129 & \multirow{7}{*}{0.1915} & 0.2088 & 0.1965 & 0.1927 \\
& RepQ-ViT & $\checkmark$ & & 0.1567 & 0.1829 & 0.2055 & & 0.1574 & 0.1867 & 0.2112 & & 0.2286 & 0.2126 & 0.1946 \\
& PTQ4DiT & $\checkmark$ & & 0.1953 & 0.2012 & 0.2068 & & 0.1911 & 0.2018 & 0.2118 & & 0.2041 & 0.1976 & 0.1909 \\
& SVDQuant & $\times$ & & 0.1977 & 0.2021 & 0.2068 & & 0.1961 & 0.2047 & 0.2140 & & 0.2021 & 0.1945 & 0.1915 \\
& VETA-DiT & $\times$ & & 0.1936 & 0.2000 & 0.2070 & & 0.1941 & 0.2031 & 0.2132 & & 0.2015 & 0.1949 & 0.1914 \\
& BRECQ & $\checkmark$ & & 0.1958 & 0.2031 & 0.2066 & & 0.1925 & 0.2041 & 0.2137 & & 0.2114 & 0.1999 & 0.1912 \\
& PTQ4SAM3D & $\checkmark$ & & \textbf{0.1980} & \textbf{0.2039} & \textbf{0.2075} & & \textbf{0.1978} & \textbf{0.2051} & \textbf{0.2144} & & \textbf{0.1979} & \textbf{0.1893} & \textbf{0.1903} \\
\midrule
\multirow{7}{*}{\textbf{ADT}}
& SmoothQuant & $\checkmark$ & \multirow{7}{*}{0.2735} & 0.2460 & 0.2525 & 0.2696 & \multirow{7}{*}{0.2686} & 0.2412 & 0.2517 & 0.2683 & \multirow{7}{*}{0.1535} & 0.1645 & 0.1596 & 0.1550 \\
& RepQ-ViT & $\checkmark$ & & 0.1949 & 0.2116 & 0.2731 & & 0.1936 & 0.2162 & 0.2602 & & 0.1874 & 0.1745 & 0.1538 \\
& PTQ4DiT & $\checkmark$ & & 0.2322 & 0.2637 & 0.2729 & & 0.2398 & 0.2612 & 0.2678 & & 0.1604 & 0.15644 & 0.1559 \\
& SVDQuant & $\times$ & & 0.2533 & 0.2634 & 0.2724 & & 0.2525 & 0.2615 & 0.2685 & & 0.1599 & 0.1559 & 0.1559 \\
& VETA-DiT & $\times$ & & 0.2606 & 0.2648 & \textbf{0.2738} & & 0.2522 & 0.2610 & 0.2686 & & 0.1602 & 0.1554 & 0.1561 \\
& BRECQ & $\checkmark$ & & 0.2226 & 0.2650 & 0.2730 & & 0.2312 & 0.2605 & 0.2687 & & 0.1626 & 0.1554 & 0.1539 \\
& PTQ4SAM3D & $\checkmark$ & & \textbf{0.2610} & \textbf{0.2657} & \textbf{0.2738} & & \textbf{0.2532} & \textbf{0.2625} & \textbf{0.2693} & & \textbf{0.1596} & \textbf{0.1553} & \textbf{0.1537} \\
\bottomrule
\end{tabular}
\end{table*}

\begin{table*}[htbp]
\tiny
\centering
\caption{Comparison of PTQ4SAM3D with state-of-the-art quantization methods on layout metrics.}
\label{Table_PTQ4SAM3D_Layout_Results}
\begin{tabular}{c|c|c|c|ccc|c|ccc|c|ccc}
\toprule
\multirow{2}{*}{\textbf{Dataset}} & \multirow{2}{*}{\textbf{Method}} & \multirow{2}{*}{\textbf{Cost-Free}} & \multicolumn{4}{c|}{\textbf{3D IoU ($\uparrow$)}} & \multicolumn{4}{c|}{\textbf{ICP-Rot ($\downarrow$)}} & \multicolumn{4}{c}{\textbf{ADD-S@0.1 ($\uparrow$)}} \\
\cmidrule(lr){4-7} \cmidrule(lr){8-11} \cmidrule(lr){12-15}
 & & & \textbf{FP} & \textbf{W4A4} & \textbf{W4A8} & \textbf{W8A8} & \textbf{FP} & \textbf{W4A4} & \textbf{W4A8} & \textbf{W8A8} & \textbf{FP} & \textbf{W4A4} & \textbf{W4A8} & \textbf{W8A8} \\
\midrule
\multirow{7}{*}{\textbf{SA3DAO}} 
& SmoothQuant & $\checkmark$ & \multirow{7}{*}{0.4019} & 0.0752 & 0.0994 & 0.3813 & \multirow{7}{*}{17.78} & 40.87 & 31.51 & 19.44 & \multirow{7}{*}{0.7312} & 0.0753 & 0.1075 & 0.6452 \\
& RepQ-ViT & $\checkmark$ & & 0.0644 & 0.1107 & 0.3850 & & 39.72 & 30.16 & 20.04 & & 0.0538 & 0.1075 & 0.6559 \\
& PTQ4DiT & $\checkmark$ & & 0.1969 & 0.3592 & 0.3904 & & 27.89 & 19.18 & 19.45 & & 0.3441 & 0.5914 & 0.6667\\
& SVDQuant & $\times$ & & 0.2415 & 0.3627 & 0.3909 & & 26.90 & 21.31 & 18.55 & & \textbf{0.3763} & 0.6022 & \textbf{0.6774} \\
& VETA-DiT & $\times$ & & 0.2447 & 0.3669 & 0.3905 & & 25.94 & 21.87 & 18.60 & & 0.3656 & \textbf{0.6129} & \textbf{0.6774} \\
& BRECQ & $\checkmark$ & & 0.1634 & 0.3540 & 0.3902 & & 34.67 & 22.77 & 18.77 & & 0.2151 & 0.5591 & 0.6559 \\
& PTQ4SAM3D & $\checkmark$ & & \textbf{0.2478} & \textbf{0.3726} & \textbf{0.3914} & & \textbf{23.91} & \textbf{18.66} & \textbf{18.42} & & \textbf{0.3763} & \textbf{0.6129} & \textbf{0.6774} \\
\midrule
\multirow{7}{*}{\textbf{ADT}}
& SmoothQuant & $\checkmark$ & \multirow{7}{*}{0.5089} & 0.0373 & 0.0801 & 0.4869 & \multirow{7}{*}{15.16} & 35.29 & 26.04 & 15.09 & \multirow{7}{*}{0.7779} & 0.0077 & 0.0452 & 0.7308 \\
& RepQ-ViT & $\checkmark$ & & 0.0348 & 0.0783 & 0.4882 & & 43.88 & 27.33 & 15.16 & & 0.0058 & 0.0490 & 0.7442 \\
& PTQ4DiT & $\checkmark$ & & 0.1641 & 0.4369 & 0.4880 & & 20.15 & 16.20 & 15.31 & & 0.1548 & 0.6317 & 0.7385 \\
& SVDQuant & $\times$ & & 0.2053 & 0.4497 & 0.4856 & & 19.38 & 15.97 & 15.07 & & 0.2154 & 0.6356 & 0.7452 \\
& VETA-DiT & $\times$ & & 0.1922 & 0.4543 & 0.4820 & & 19.93 & 15.98 & 15.50 & & 0.2087 & 0.6327 & 0.7404 \\
& BRECQ & $\checkmark$ & & 0.1409 & 0.4427 & 0.4857 & & 24.35 & 16.18 & 15.05 & & 0.1279 & 0.6375 & 0.7442 \\
& PTQ4SAM3D & $\checkmark$ & & \textbf{0.2062} & \textbf{0.4564} & \textbf{0.4887} & & \textbf{19.33} & \textbf{15.86} & \textbf{15.04} & & \textbf{0.2163} & \textbf{0.6394} & \textbf{0.7462} \\
\bottomrule
\end{tabular}
\end{table*}

\section{Experiments}

\textbf{Experiment and Implementation Details.} We evaluate PTQ4SAM3D on shape and layout metrics across \textbf{SA3DAO}~\cite{SAM3D} and \textbf{ADT}~\cite{ADT}, with detailed evaluation protocols and dataset compositions provided in Appendix~\ref{Chapt_Appendix_Evaluation_Protocols}. We compare against four established baselines with no additional inference overhead: \textbf{SmoothQuant}~\cite{SmoothQuant}, \textbf{RepQ-ViT}~\cite{RepQ}, \textbf{PTQ4DiT}~\cite{PTQ4DiT}, and \textbf{BRECQ}~\cite{BRECQ}. We also include two competitive methods, \textbf{SVDQuant}~\cite{SVDQuant} and \textbf{VETA-DiT}, which improve quantization accuracy through low-rank compensation and Hadamard rotation, respectively, at the cost of additional computation. Following their original recipes, PTQ4DiT and SVDQuant are further optimized using block-wise reconstruction~\cite{BRECQ} and GPTQ~\cite{GPTQ}, respectively. We employ symmetric per-channel weight quantization and asymmetric per-token activation quantization, with OMSE~\cite{OMSE} for weight calibration. Except for VETA-DiT, calibration data comprise eight randomly selected samples from the SA3DAO training split and 16 uniform sampling steps per sample. We perform block-wise reconstruction for 20,000 iterations. To facilitate practical GPU acceleration (Appendix~\ref{Chapt_Appendix_Acceleration_Engine}), the PV product in FlashAttention~\cite{FlashAttention2} and sparse convolutions remain in FP16 due to the lack of efficient integer kernels. The first and last projections of each generator and decoder, timestep embedders, and AdaLN modulation projections also remain unquantized to balance accuracy and efficiency. All baselines follow the same quantization setup for fair comparison.

\textbf{Experimental Results.} Tables~\ref{Table_PTQ4SAM3D_Shape_Results} and \ref{Table_PTQ4SAM3D_Layout_Results} report the quantitative results on shape and layout metrics, respectively. Without introducing additional inference overhead, PTQ4SAM3D consistently achieves the best or joint-best performance across both datasets and all evaluated bit-widths, outperforming even SVDQuant and VETA-DiT, which rely on additional inference computations. Under the particularly challenging W4A4 configuration, PTQ4SAM3D reduces EMD by 6.4\% on SA3DAO and improves F1@0.01 by 17.3\% on ADT over BRECQ. The improvements in layout estimation are even more substantial, with 3D IoU gains of 51.7\% on SA3DAO and 46.3\% on ADT. PTQ4SAM3D further maintains near-FP performance under W8A8 quantization, highlighting its effectiveness across varying quantization precisions.

\begin{figure*}[t!]
    \centering
    \includegraphics[width=0.95\textwidth]{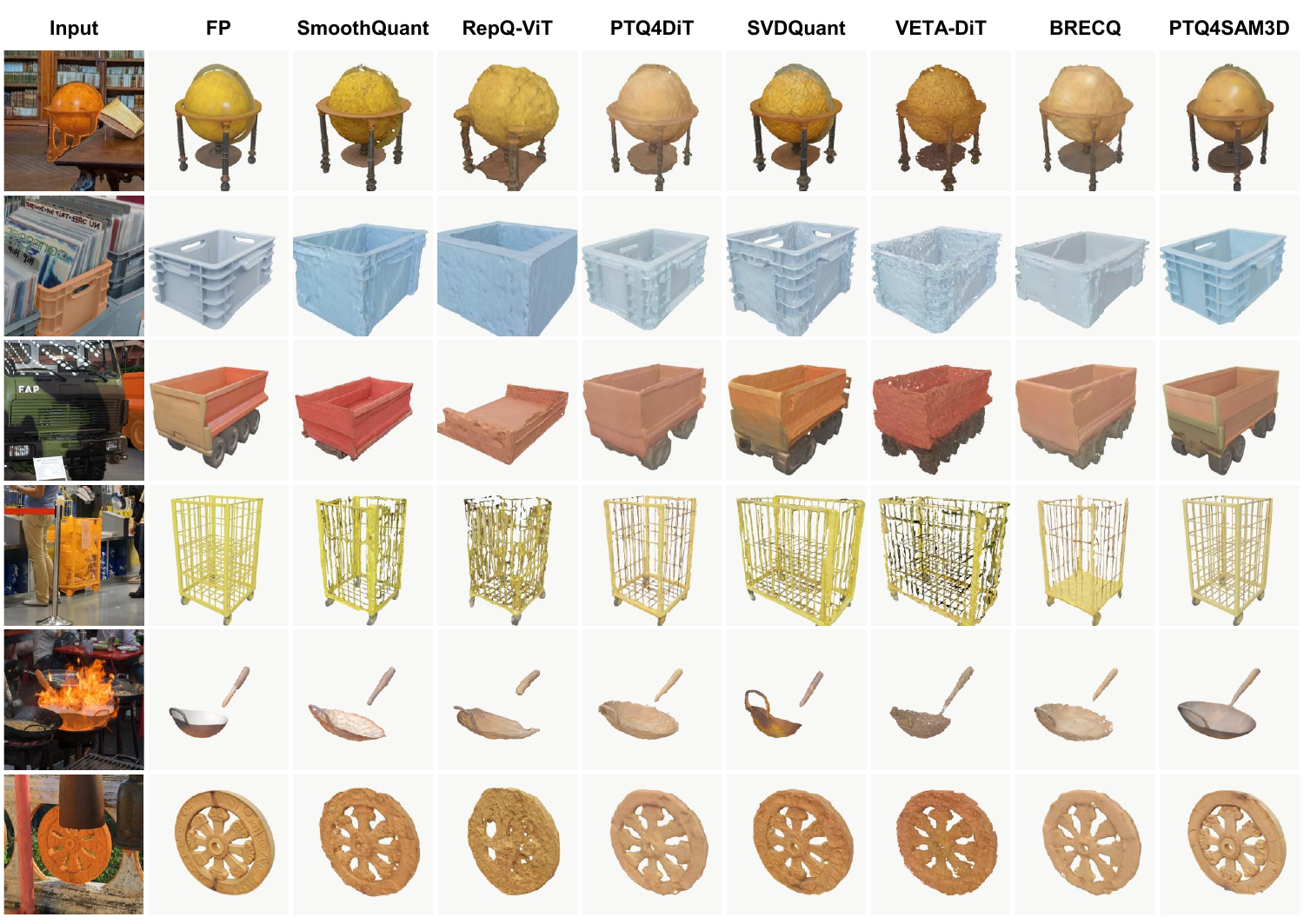}
    \caption{Qualitative comparison of various PTQ methods under W4A4 quantization on SAM3D. PTQ4SAM3D demonstrates superior preservation of complex geometries and fine-grained structures, closely matching the FP counterpart.}
    \label{Fig_Qualitative_Visualization}
\end{figure*}

Fig.~\ref{Fig_Qualitative_Visualization} provides further qualitative evidence under W4A4 quantization. Existing methods introduce noticeable geometric artifacts, ranging from surface irregularities to the loss of delicate structures and distortion of hollow regions. PTQ4SAM3D, by contrast, faithfully preserves fine-grained geometric structures, such as the supporting frame of the globe, the thin wires of the rolling cage, and the openings in the wheel. It also maintains smoother surfaces and more coherent overall geometry, as illustrated by the storage container. These visual comparisons demonstrate the ability of PTQ4SAM3D to preserve both geometric details and structural fidelity under aggressive low-bit quantization.

\begin{figure}[htbp]
\centering
\begin{subfigure}{0.49\linewidth}
    \includegraphics[width=\linewidth]{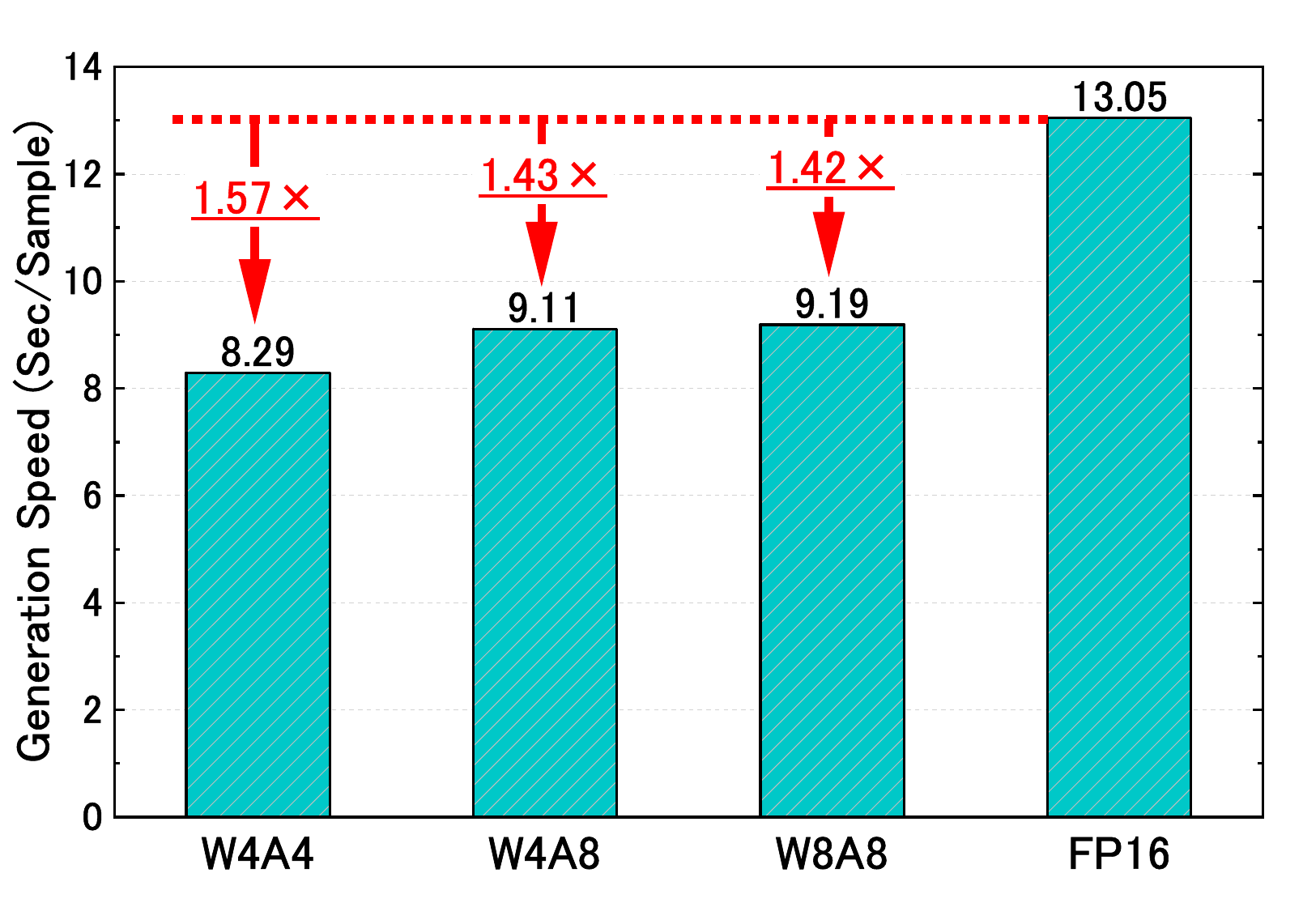}
    \caption{RTX A6000}
    \label{Fig_Acceleration_Measurement_A6000}
\end{subfigure}
\hfill
\begin{subfigure}{0.49\linewidth}
    \includegraphics[width=\linewidth]{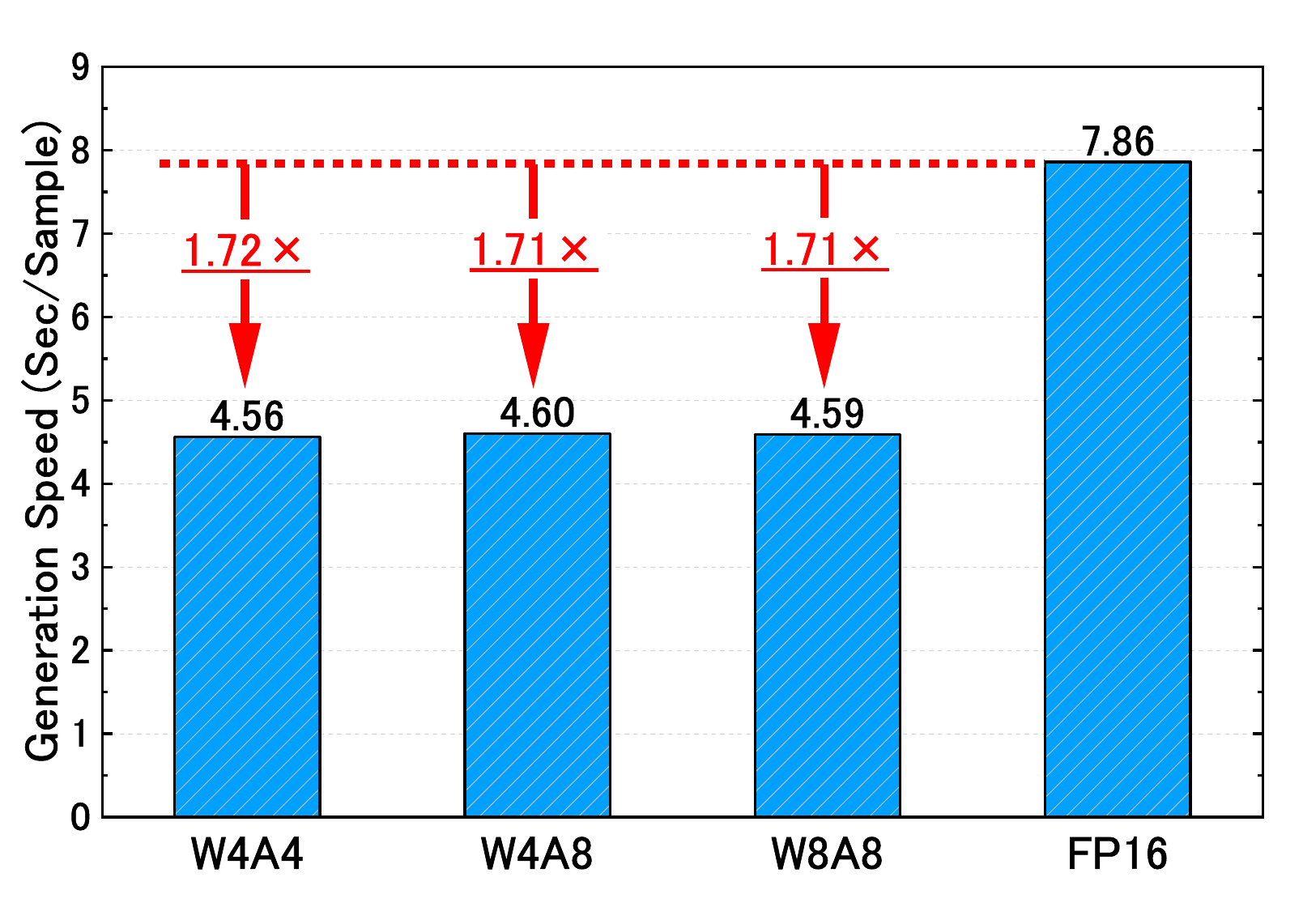}
    \caption{RTX 5090}
    \label{Fig_Acceleration_Measurement_5090}
\end{subfigure}
\caption{Average per-sample generation latency on SA3DAO using our acceleration engine across two GPU platforms.}
\label{Fig_Acceleration_Measurement}
\end{figure}

\begin{table}[htbp]
\tiny
\centering
\caption{Ablation study evaluating the contribution of each component under W4A4 quantization on SA3DAO.}
\label{Table_Component_Ablation}
\begin{tabular}{cc|cc|cc}
\toprule
\multirow{2}{*}{\textbf{CSR}} & \multirow{2}{*}{\textbf{GPR}} & \multicolumn{2}{c|}{\textbf{Shape}} & \multicolumn{2}{c}{\textbf{Layout}} \\
\cmidrule(lr){3-4} \cmidrule(lr){5-6}
 & & \textbf{vIoU ($\uparrow$)} & \textbf{EMD ($\downarrow$)} & \textbf{3D IoU ($\uparrow$)} & \textbf{ICP-Rot ($\downarrow$)} \\
\midrule
$\times$ & $\times$ & 0.1925 & 0.2114 & 0.1634 & 34.67 \\
$\checkmark$ & $\times$ & 0.1934 & 0.2027 & 0.2288 & 28.31 \\
$\times$ & $\checkmark$ & 0.1970 & 0.1999 & 0.1972 & 25.00 \\
$\checkmark$ & $\checkmark$ & \textbf{0.1978} & \textbf{0.1979} & \textbf{0.2478} & \textbf{23.91} \\
\bottomrule
\end{tabular}
\end{table}

\textbf{Ablation Studies.} Table~\ref{Table_Component_Ablation} reports the ablation results of PTQ4SAM3D under W4A4 quantization on SA3DAO. CSR and GPR independently improve quantization performance with complementary benefits. Specifically, CSR effectively mitigates distributional heterogeneity within the MoT architecture, substantially improving 3D IoU from 0.1634 to 0.2288. Meanwhile, GPR contributes more prominently to shape reconstruction, reducing EMD and ICP-Rot by 5.4\% and 27.9\%, respectively. Their combination achieves the best results across all metrics, demonstrating the effectiveness of jointly addressing distributional heterogeneity and geometric sensitivity. Further ablations of individual CSR reparameterization schemes are provided in Appendix~\ref{Chapt_Appendix_CSR_Ablation}.

\textbf{Acceleration Engine.} To demonstrate the practical efficiency of PTQ4SAM3D, we implement a GPU acceleration engine using CUTLASS~\cite{CUTLASS} and Triton~\cite{Triton}, incorporating low-bit integer Tensor Core computations, kernel fusion, and hybrid FlashAttention quantization. Fig.~\ref{Fig_Acceleration_Measurement} reports the average per-sample generation latency on SA3DAO, where PTQ4SAM3D achieves up to 1.57$\times$ and 1.72$\times$ speedups over FP16 FlashAttention inference on the RTX A6000 and RTX 5090, respectively. Notably, W8A8 achieves 1.42$\times$ and 1.71$\times$ speedups on the two GPU platforms while maintaining near-FP generation quality, offering an attractive trade-off for practical deployment. Implementation details and additional measurement results are provided in Appendix~\ref{Chapt_Appendix_Acceleration_Engine}.

\section{Conclusions}

In this work, we systematically investigate the distinctive quantization challenges of SAM3D and introduce PTQ4SAM3D, the first efficient PTQ framework without additional inference overhead. By addressing architectural distributional heterogeneity and nonuniform geometric sensitivity through CSR and GPR, PTQ4SAM3D achieves superior quantization performance and practical inference speedups. We hope this work will pave the way for further advances in SAM3D quantization and efficient deployment.

\clearpage

\section*{Acknowledgements}

This work uses SAM3D Objects~\cite{SAM3D}, including its model code and trained model weights, released by Meta under the SAM License. The quantized models presented in this paper are derived from the SAM3D Objects checkpoints.

% \textbf{Do not} include acknowledgements in the initial version of the paper
% submitted for blind r?eview.

% If a paper is accepted, the final camera-ready version can (and usually should)
% include acknowledgements.  Such acknowledgements should be placed at the end of
% the section, in an unnumbered section that does not count towards the paper
% page limit. Typically, this will include thanks to reviewers who gave useful
% comments, to colleagues who contributed to the ideas, and to funding agencies
% and corporate sponsors that provided financial support.

\section*{AI Use Statement}

We used generative AI tools to assist with language polishing, text editing, code generation, kernel optimization, and preliminary drafting of prompt templates. AI-generated outputs served solely as auxiliary materials and were subsequently refined, integrated, and maintained by the authors. All scientific conclusions and final research decisions were made independently by the authors. The first and corresponding authors carefully reviewed and verified all AI-assisted content for technical correctness, consistency with the implementation and experimental results, and appropriateness of presentation. The authors take full responsibility for all content presented in this work, including text, scientific claims, code, and other AI-assisted artifacts.

\section*{Impact Statement}

This paper presents work whose goal is to advance the field of Machine Learning. The potential societal impacts and ethical considerations of our work largely align with those discussed in the original SAM3D paper~\cite{SAM3D}, whose stance on responsible use we share. Beyond these existing considerations, we identify no additional societal consequences that warrant specific discussion here.

\nocite{langley00}

\bibliography{reference}
\bibliographystyle{icml2027}

%%%%%%%%%%%%%%%%%%%%%%%%%%%%%%%%%%%%%%%%%%%%%%%%%%%%%%%%%%%%%%%%%%%%%%%%%%%%%%%
%%%%%%%%%%%%%%%%%%%%%%%%%%%%%%%%%%%%%%%%%%%%%%%%%%%%%%%%%%%%%%%%%%%%%%%%%%%%%%%
% APPENDIX
%%%%%%%%%%%%%%%%%%%%%%%%%%%%%%%%%%%%%%%%%%%%%%%%%%%%%%%%%%%%%%%%%%%%%%%%%%%%%%%
%%%%%%%%%%%%%%%%%%%%%%%%%%%%%%%%%%%%%%%%%%%%%%%%%%%%%%%%%%%%%%%%%%%%%%%%%%%%%%%
\newpage
\appendix
\onecolumn

\section{Limitations and Future Directions}
\label{Chapt_Appendix_Limitations}

Despite the promising performance of PTQ4SAM3D, further opportunities remain to improve low-bit quantization accuracy and extend its deployment to a broader range of hardware platforms.

\textbf{1. Quantization Performance.} Although PTQ4SAM3D retains the 3D reconstruction capabilities of SAM3D even under aggressive W4A4 quantization, a performance gap still remains compared with its FP counterpart. As the first exploration of SAM3D quantization, we deliberately adopt a minimalist and extensible design that improves quantization accuracy solely through equivalent reparameterization and parameter optimization, without introducing additional computational modules or inference overhead. This design allows PTQ4SAM3D to serve as a foundation for integrating complementary quantization techniques. In our preliminary experiments, incorporating additional techniques, such as SVD-based low-rank compensation and Hadamard rotation, consistently yields further performance improvements over current version of PTQ4SAM3D. These observations suggest that future research could explore combinations of complementary quantization techniques, selectively introducing lightweight computational overhead in exchange for improved low-bit quantization effectiveness.

\textbf{2. Hardware Compatibility.} Our acceleration engine is currently optimized and empirically validated on GPU platforms. Extending PTQ4SAM3D to other edge platforms may require additional hardware-specific quantization strategies. In particular, we retain the PV product and sparse convolutions in FP16. Quantizing the PV product without dedicated fused kernels may compromise the memory efficiency of FlashAttention, while irregular memory accesses and limited kernel support constrain the practical acceleration of low-bit sparse convolutions. Consequently, retaining the existing FP16 implementations is more efficient in practice than further quantizing these operations in our current acceleration engine. On alternative hardware platforms, such as FPGAs, where equivalent FlashAttention implementations may be unavailable, quantizing these operations could provide further opportunities for inference acceleration. However, the highly skewed, long-tailed distribution of post-softmax attention probabilities poses additional challenges to conventional uniform quantization, particularly at low bit-widths. Hardware-friendly nonuniform quantization schemes, such as power-of-two quantization, offer a promising direction for addressing this issue. We leave the exploration of these additional quantization strategies and their hardware implementations to future work and encourage further research into the algorithm-hardware co-design of efficient SAM3D inference.

\section{Overall Training Algorithm and Hyper-Parameter Settings}
\label{Chapt_Appendix_Training_Algorithm}

Algorithm~\ref{Algorithm_Appendix_PTQ4SAM3D} summarizes the overall training procedure of PTQ4SAM3D using the SS generator as an example. The procedure consists of four phases. We first cache the FP block inputs and outputs and extract sample-specific boundary token masks using the FP shape decoder. For each MoT block, we then initialize the CSR scaling vectors and calibrate the quantization parameters, followed by geometry-preserving block-wise reconstruction. Finally, the optimized scaling vectors are folded into the corresponding model parameters, eliminating additional inference overhead.

\begin{algorithm}[htbp]
    \caption{Training Process of PTQ4SAM3D}
    \label{Algorithm_Appendix_PTQ4SAM3D}

    \textbf{Input:} FP SS generator $\mathcal{M}$, FP shape decoder $\mathcal{D}$, calibration dataset $\mathcal{C}$, target bit-widths $b_w, b_a$, reconstruction iterations $T$, warm-up ratio $\rho$.

    \textbf{Output:} Quantized SS generator $\widehat{\mathcal{M}}$.

    \smallskip
    \noindent\textbf{\textcolor{teal}{\# Stage 1: I/O Caching and Mask Extraction}}
    \begin{algorithmic}[1]
        \FOR{each calibration sample $x\in\mathcal{C}$}
            \STATE Cache FP block inputs, outputs, and activation statistics.
            \STATE Extract the surface band $\mathcal{S}_x$ from voxel occupancy $\mathbf{O}_x$ generated by $\mathcal{D}$ using Eq.~\ref{Eq_Surface_Band}.
            \STATE Construct and cache boundary tokens $\mathcal{B}_x$ and neighboring token pairs $\mathcal{E}_x$.
        \ENDFOR
    \end{algorithmic}

    \smallskip
    \noindent\textbf{\textcolor{teal}{\# Stage 2: Quantization Parameter Calibration}}
    \begin{algorithmic}[1]
        \STATE Initialize $\widehat{\mathcal{M}}\leftarrow\mathcal{M}$.
        \FOR{each MoT block $\widehat{\mathcal{B}_l}$ in $\widehat{\mathcal{M}}$}
            \STATE Initialize shared $\mathbf{D}_{\mathrm{SA}}$ and $\mathbf{D}_{\mathrm{MLP}}$ using Eqs.~\ref{Eq_Balance_Factors}-\ref{Eq_AdaLN_Search_Objective}.
            \STATE Initialize shared $\mathbf{D}_{\mathrm{QK}}$ and stream-specific $\mathbf{D}_{\mathrm{CA},i}$ using Eqs.~\ref{Eq_QK_Balance_Factors} and \ref{Eq_CA_Balance_Factors}, respectively.
            \STATE Calibrate $b_w$-bit weight quantizers using OMSE and initialize rounding parameters $\boldsymbol{\alpha}_l$.
            \STATE Calibrate $b_a$-bit activation quantizers and initialize clipping ratios $\boldsymbol{\eta}_l$.
        \ENDFOR
    \end{algorithmic}

    \smallskip
    \noindent\textbf{\textcolor{teal}{\# Stage 3: Block-wise Reconstruction}}
    \begin{algorithmic}[1]
        \FOR{each MoT block $\widehat{\mathcal{B}_l}$ in $\widehat{\mathcal{M}}$}
            \FOR{$t=1,\ldots,T$}
                \STATE Sample cached calibration data and retrieve the corresponding $\mathcal{B}_x$ and $\mathcal{E}_x$.
                \STATE Compute quantized block outputs and evaluate $\mathcal{L}_{\mathrm{rec}}^{(l)}$ using Eq.~\ref{Eq_Block_Recon}.
                \STATE Compute $\mathcal{L}_{\mathrm{gpr}}^{(l)}$ over $\mathcal{B}_x$ and $\mathcal{E}_x$ using Eqs.~\ref{Eq_Boundary_Loss}-\ref{Eq_Gpr_Loss}.
                \STATE $\mathcal{L}^{(l)}\leftarrow\mathcal{L}_{\mathrm{rec}}^{(l)}+\mathcal{L}_{\mathrm{gpr}}^{(l)}$.
                \STATE $\Theta_l\leftarrow\{\boldsymbol{\alpha}_l,\boldsymbol{\eta}_l,\mathbf{D}_{\mathrm{QK}},\mathbf{D}_{\mathrm{CA},\mathbb{S}},\mathbf{D}_{\mathrm{CA},\mathbb{P}}\}$.
                \IF{$t\leq\rho \cdot T$}
                    \STATE $\Theta_l\leftarrow\Theta_l\cup\{\mathbf{D}_{\mathrm{SA}},\mathbf{D}_{\mathrm{MLP}}\}$.
                \ENDIF
                \STATE Update $\Theta_l$ using Adam to minimize $\mathcal{L}^{(l)}$.
            \ENDFOR
        \ENDFOR
    \end{algorithmic}

    \smallskip
    \noindent\textbf{\textcolor{teal}{\# Stage 4: Parameter Folding}}
    \begin{algorithmic}[1]
        \FOR{each MoT block $\widehat{\mathcal{B}_l}$ in $\widehat{\mathcal{M}}$}
            \STATE Fold optimized CSR scaling vectors into the corresponding model parameters.
            \STATE Incorporate learned clipping ratios into activation quantization scales.
        \ENDFOR
        \STATE \textbf{return} $\widehat{\mathcal{M}}$.
    \end{algorithmic}

\end{algorithm}

We employ the Adam optimizer for 20,000 reconstruction iterations with a warm-up ratio of 0.2. The learning rates for the weight rounding parameters and CSR scaling vectors are set to $10^{-3}$ and $5\times10^{-4}$, respectively. The activation clipping ratios are initialized during calibration and subsequently refined throughout reconstruction. To stabilize the weight quantization grid and avoid interference with rounding optimization, we freeze $\mathbf{D}_{\mathrm{SA}}$ and $\mathbf{D}_{\mathrm{MLP}}$ after the warm-up phase, while $\mathbf{D}_{\mathrm{QK}}$ and $\mathbf{D}_{\mathrm{CA},i}$ remain trainable throughout reconstruction. All scaling vectors are parameterized in the logarithmic domain to ensure positivity.

\section{Analysis of Token- and Step-wise Activation Variations}
\label{Chapt_Appendix_Token_Step_Variation}

\begin{figure}[htbp]
\centering
\begin{subfigure}{0.24\linewidth}
    \includegraphics[width=\linewidth]{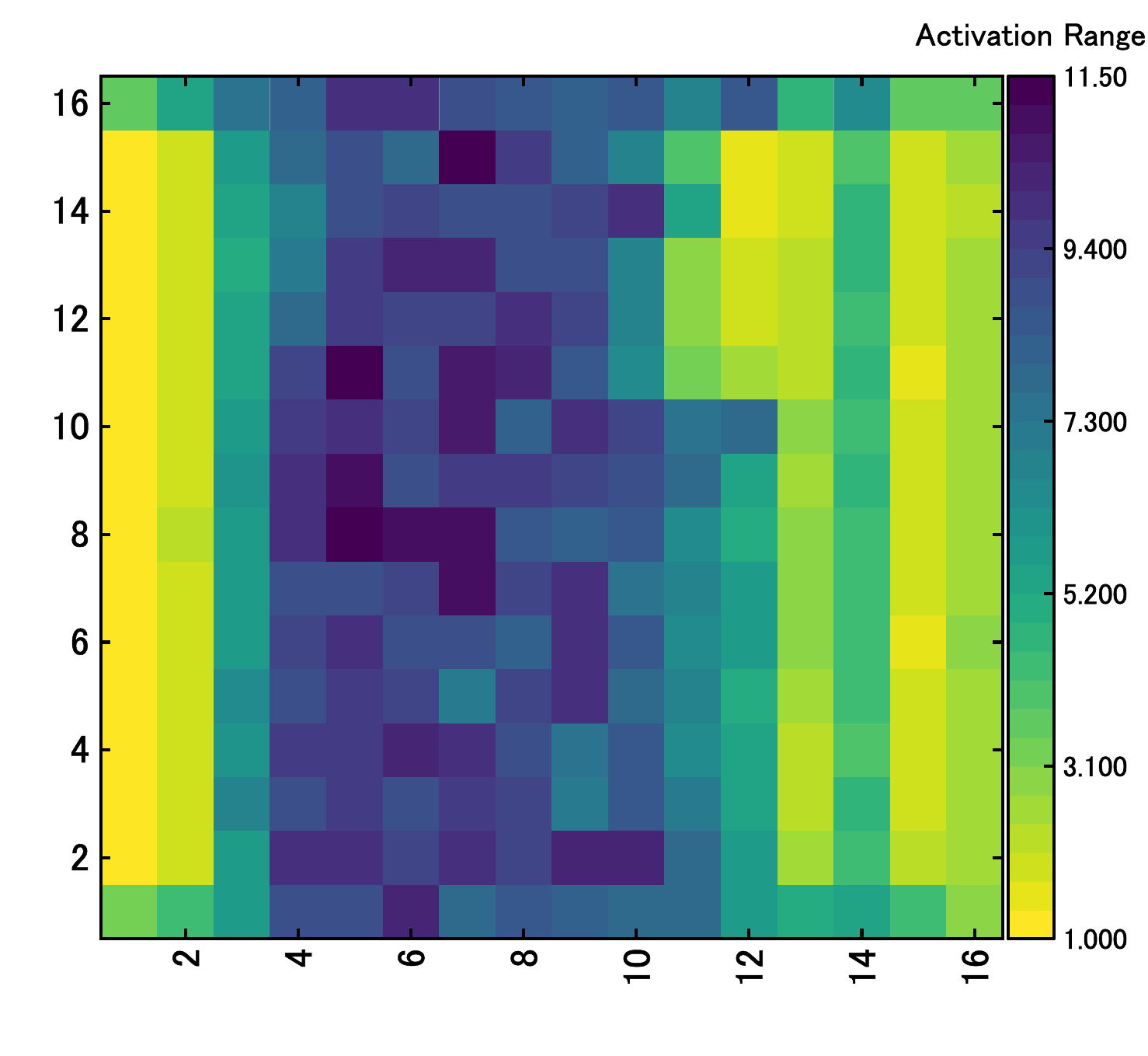}
    \caption{Calculator.}
    \label{}
\end{subfigure}
\hfill
\begin{subfigure}{0.24\linewidth}
    \includegraphics[width=\linewidth]{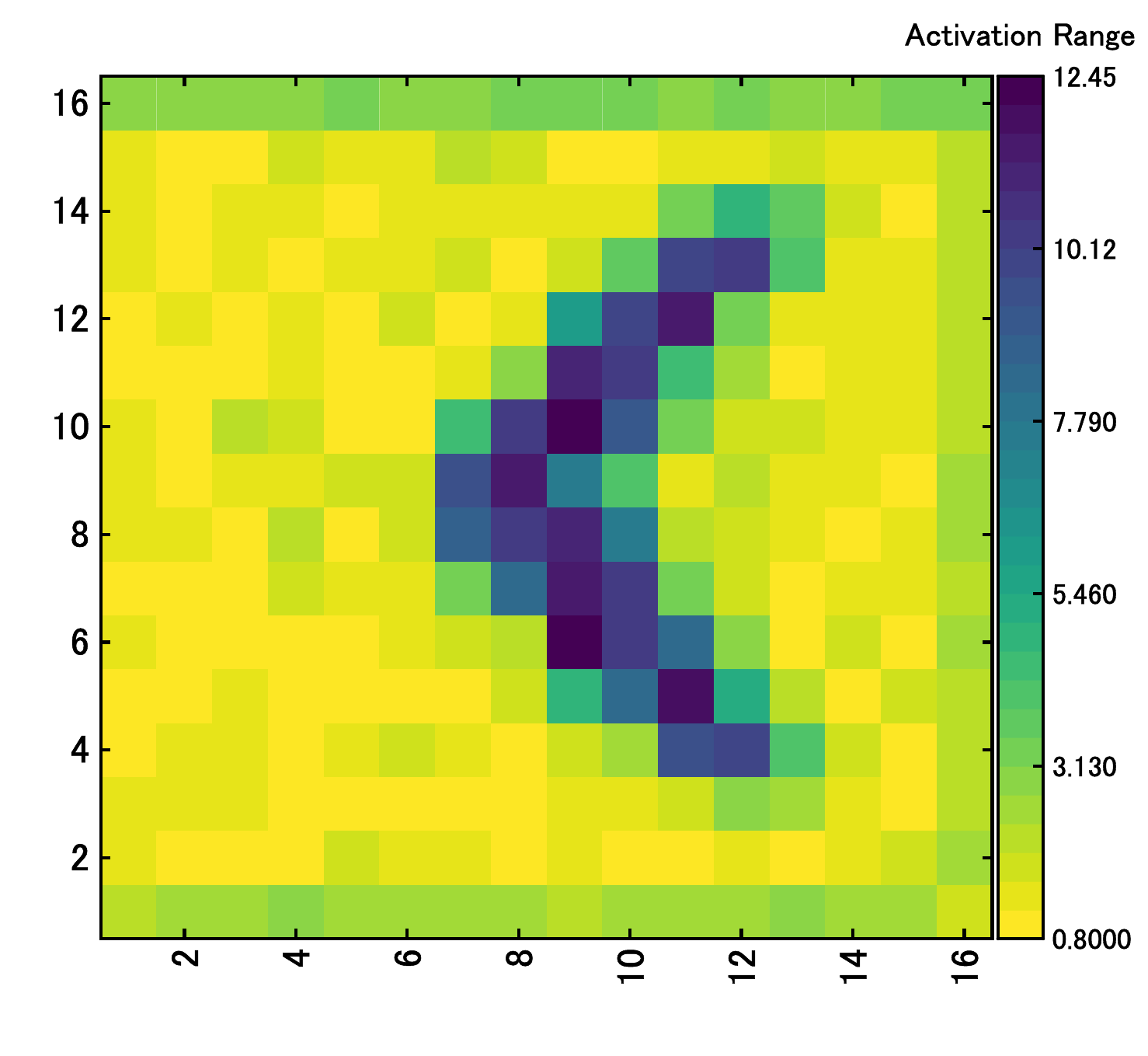}
    \caption{Mask.}
    \label{}
\end{subfigure}
\hfill
\begin{subfigure}{0.24\linewidth}
    \includegraphics[width=\linewidth]{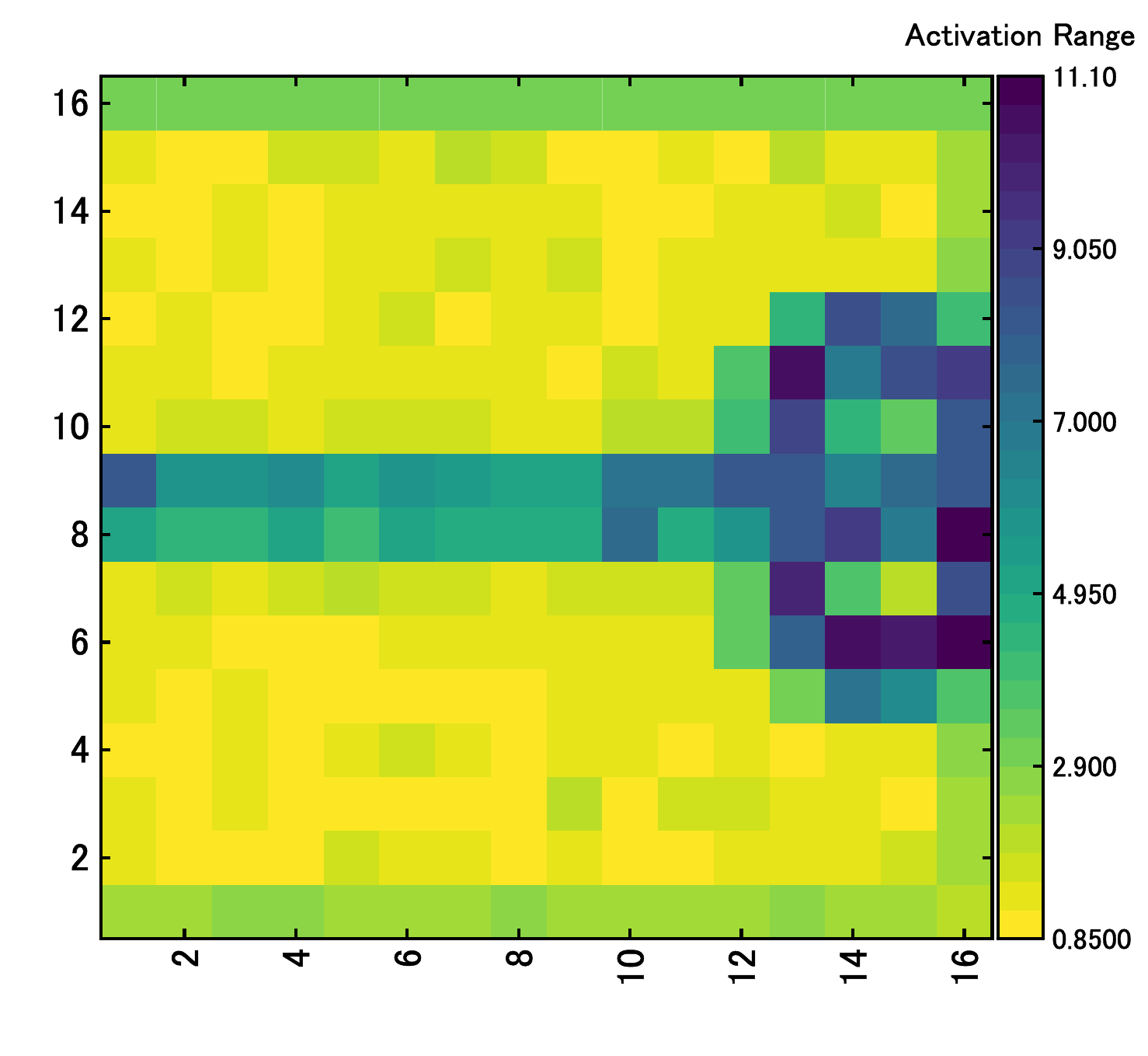}
    \caption{Scissors.}
    \label{}
\end{subfigure}
\hfill
\begin{subfigure}{0.24\linewidth}
    \includegraphics[width=\linewidth]{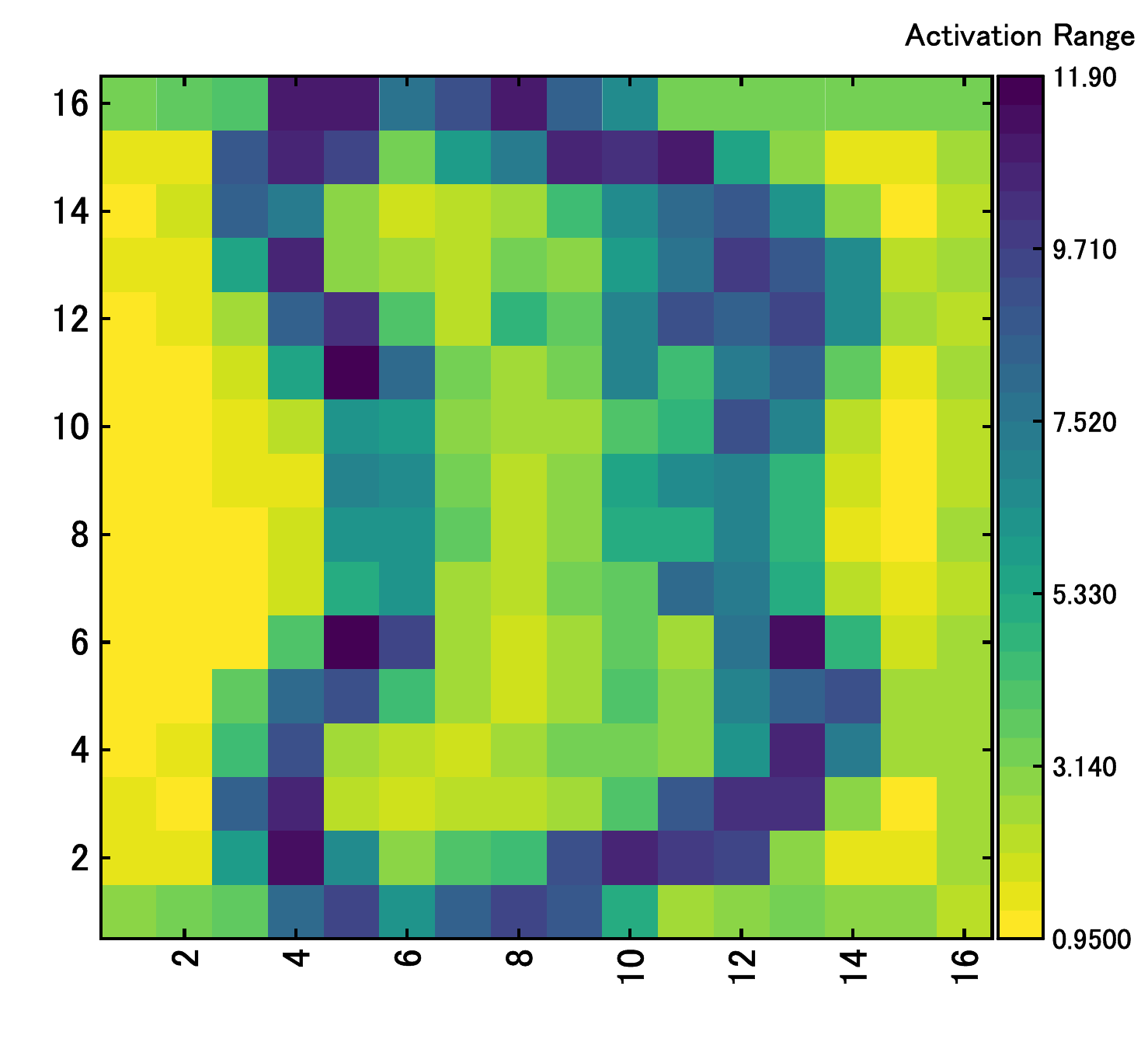}
    \caption{Game Controller.}
    \label{}
\end{subfigure}
\caption{Spatial distributions of per-token activation ranges across four representative objects, visualized on the same slice ($z=8$) of the $16^3$ shape token grid along the height axis. Activations are collected at the input of the second MLP linear layer in block 19 of the SS generator at the final sampling step (step 25, conditional pass). Activation ranges exhibit geometry-dependent spatial patterns, resulting in sample-dependent quantization ranges even at identical token positions.}
\label{Fig_Appendix_Shape_Tok_Dep}
\end{figure}

To motivate the activation quantization configuration adopted in Sec.~\ref{Chapt_Preliminaries}, we investigate the token- and step-wise variations in activation distributions within the SS generator. Fig.~\ref{Fig_Appendix_Shape_Tok_Dep} visualizes the per-token activation ranges of four representative objects on the same spatial slice of the $16^3$ shape token grid, where the activation range of each token is defined as the difference between its maximum and minimum activations across channels. The spatial distributions of activation ranges exhibit distinct patterns closely associated with object geometry. Even within a single sample, activation ranges can differ by more than an order of magnitude across tokens. Moreover, tokens at identical spatial positions can exhibit substantially different activation ranges across samples owing to variations in object geometry.

\begin{figure}[htbp]
\centering
\begin{subfigure}{0.24\linewidth}
    \includegraphics[width=\linewidth]{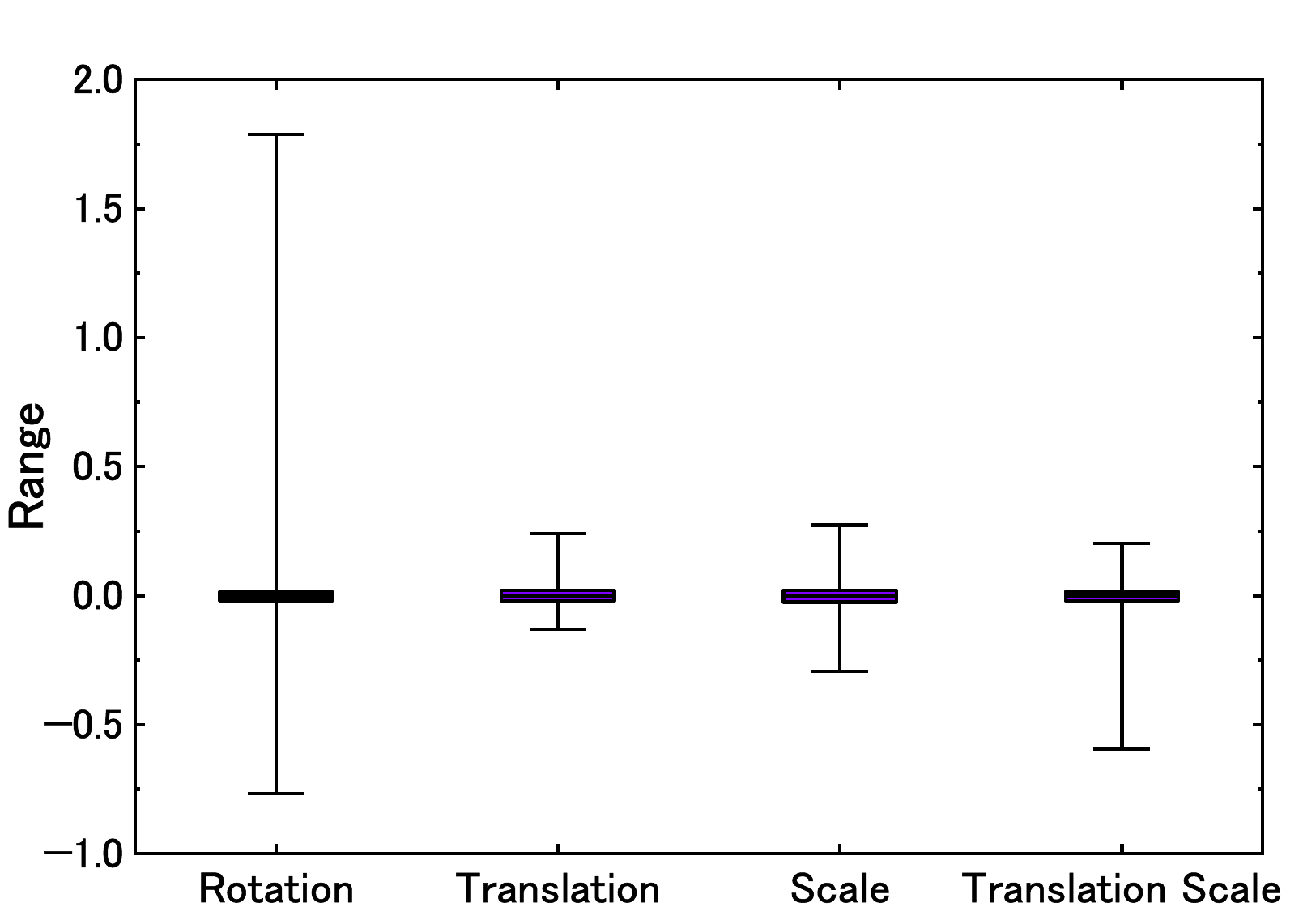}
    \caption{Out Proj of CA in Blk 1.}
    \label{}
\end{subfigure}
\hfill
\begin{subfigure}{0.24\linewidth}
    \includegraphics[width=\linewidth]{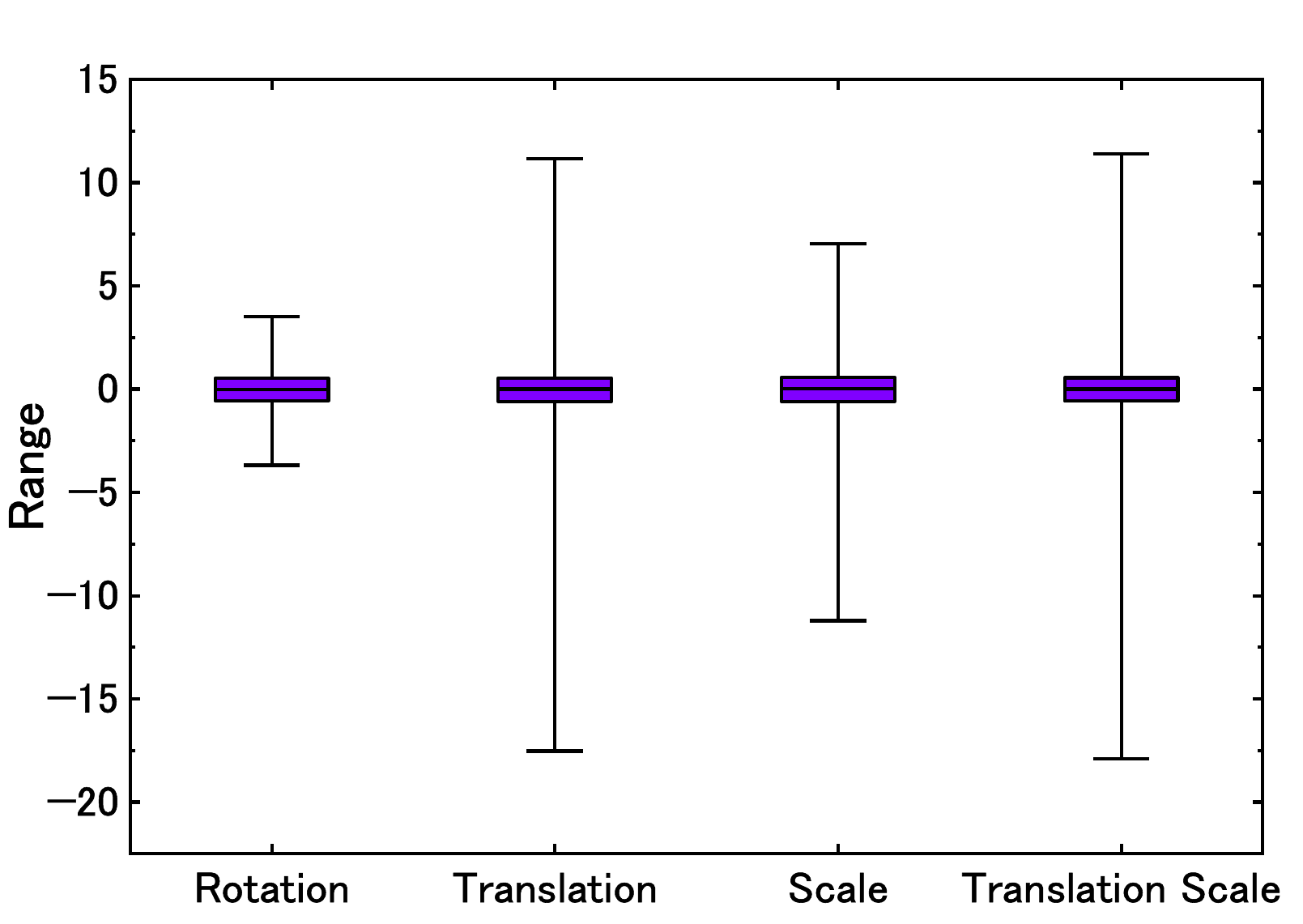}
    \caption{Out Proj of SA in Blk 19.}
    \label{}
\end{subfigure}
\hfill
\begin{subfigure}{0.24\linewidth}
    \includegraphics[width=\linewidth]{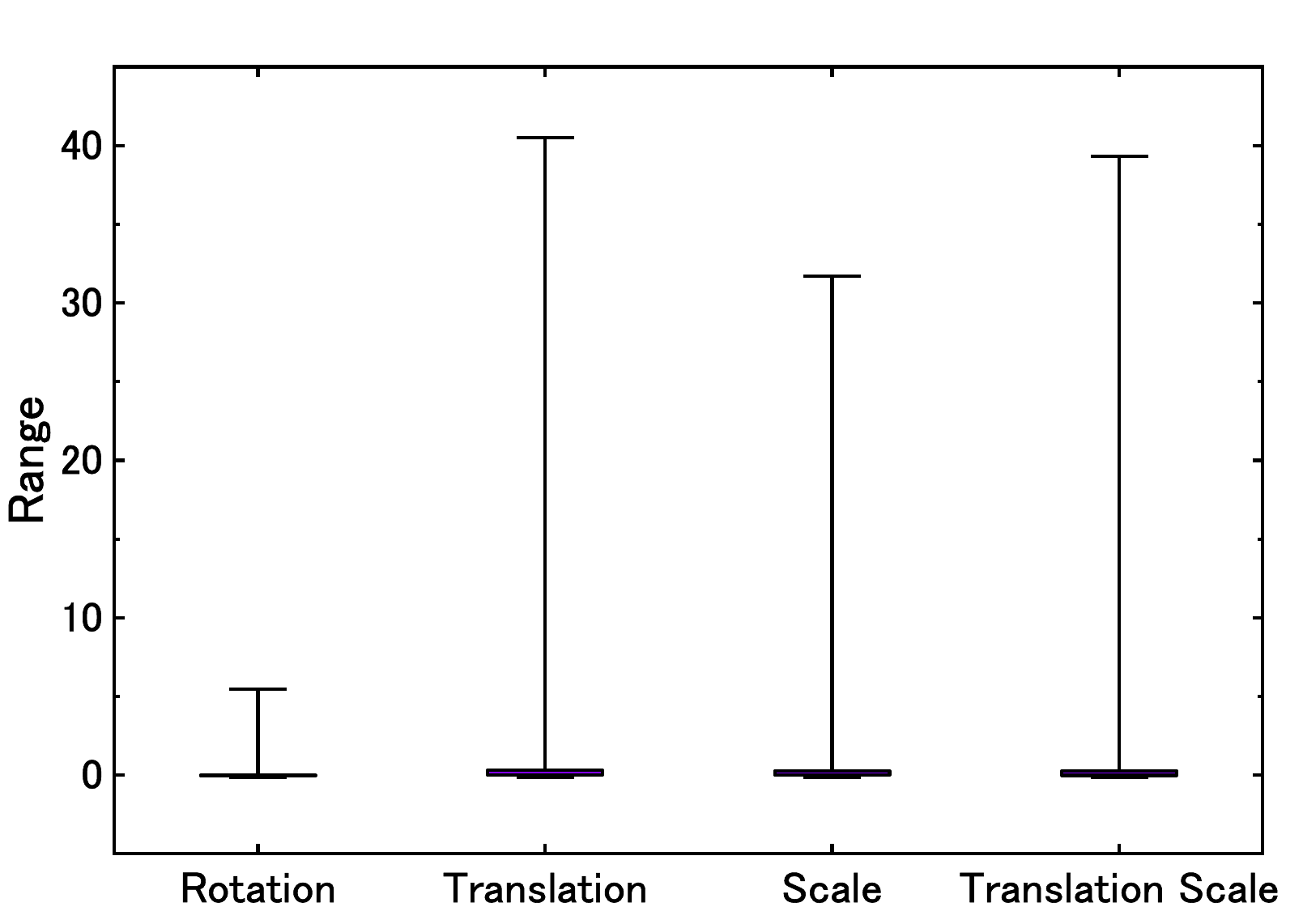}
    \caption{Lin2 Proj of MLP in Blk 21.}
    \label{}
\end{subfigure}
\hfill
\begin{subfigure}{0.24\linewidth}
    \includegraphics[width=\linewidth]{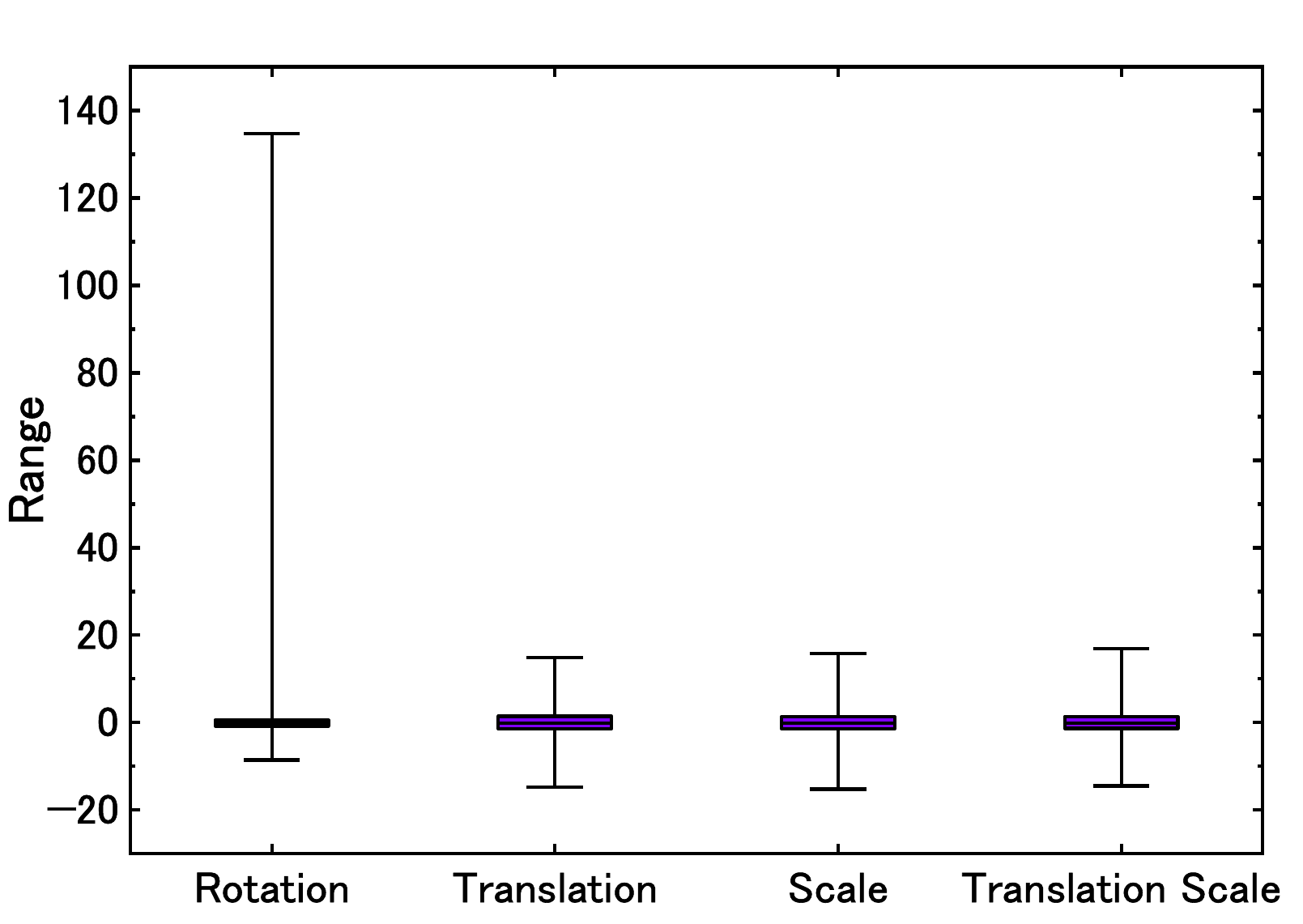}
    \caption{QKV Proj of SA in Blk 24.}
    \label{}
\end{subfigure}
\caption{Activation distributions of pose tokens at four representative layers of the SS generator for a single image (sampling step 11, conditional pass). Pronounced inter-token disparities in activation ranges reveal substantial distributional heterogeneity.}
\label{Fig_Appendix_Pose_Tok_Dep}
\end{figure}

Similar inter-token disparities are observed in the pose stream. Unlike spatially organized shape tokens, individual pose tokens encode distinct geometric attributes, including rotation, translation, scale, and translation scale. As illustrated in Fig.~\ref{Fig_Appendix_Pose_Tok_Dep}, these semantically distinct tokens exhibit heterogeneous activation distributions, with substantial discrepancies in activation ranges even within the same layer and sampling step.

\begin{figure}[htbp]
\centering
\begin{subfigure}{0.24\linewidth}
    \includegraphics[width=\linewidth]{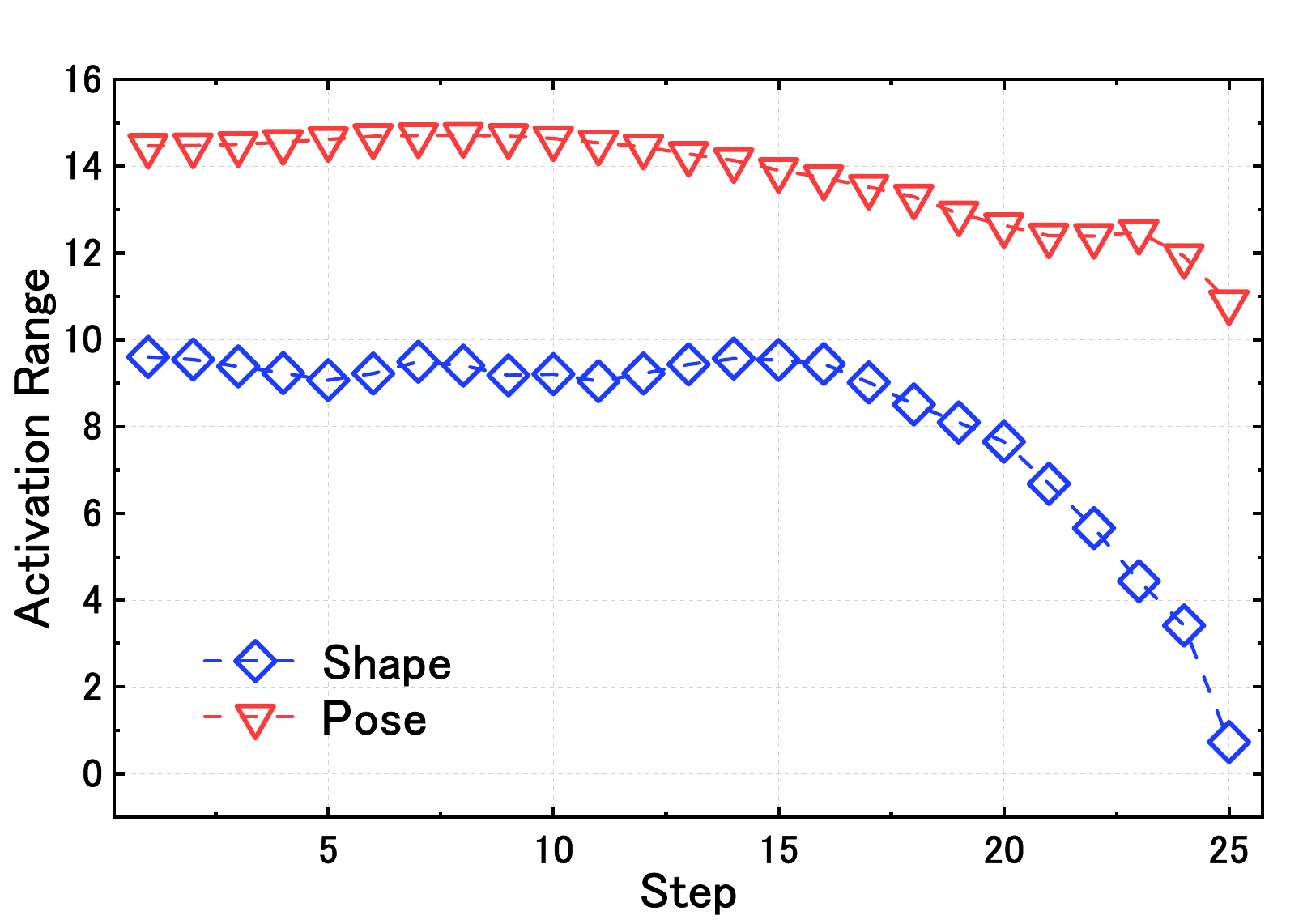}
    \caption{Out Proj of CA in Blk 8.}
    \label{Fig_Appendix_Step_Dep_a}
\end{subfigure}
\hfill
\begin{subfigure}{0.24\linewidth}
    \includegraphics[width=\linewidth]{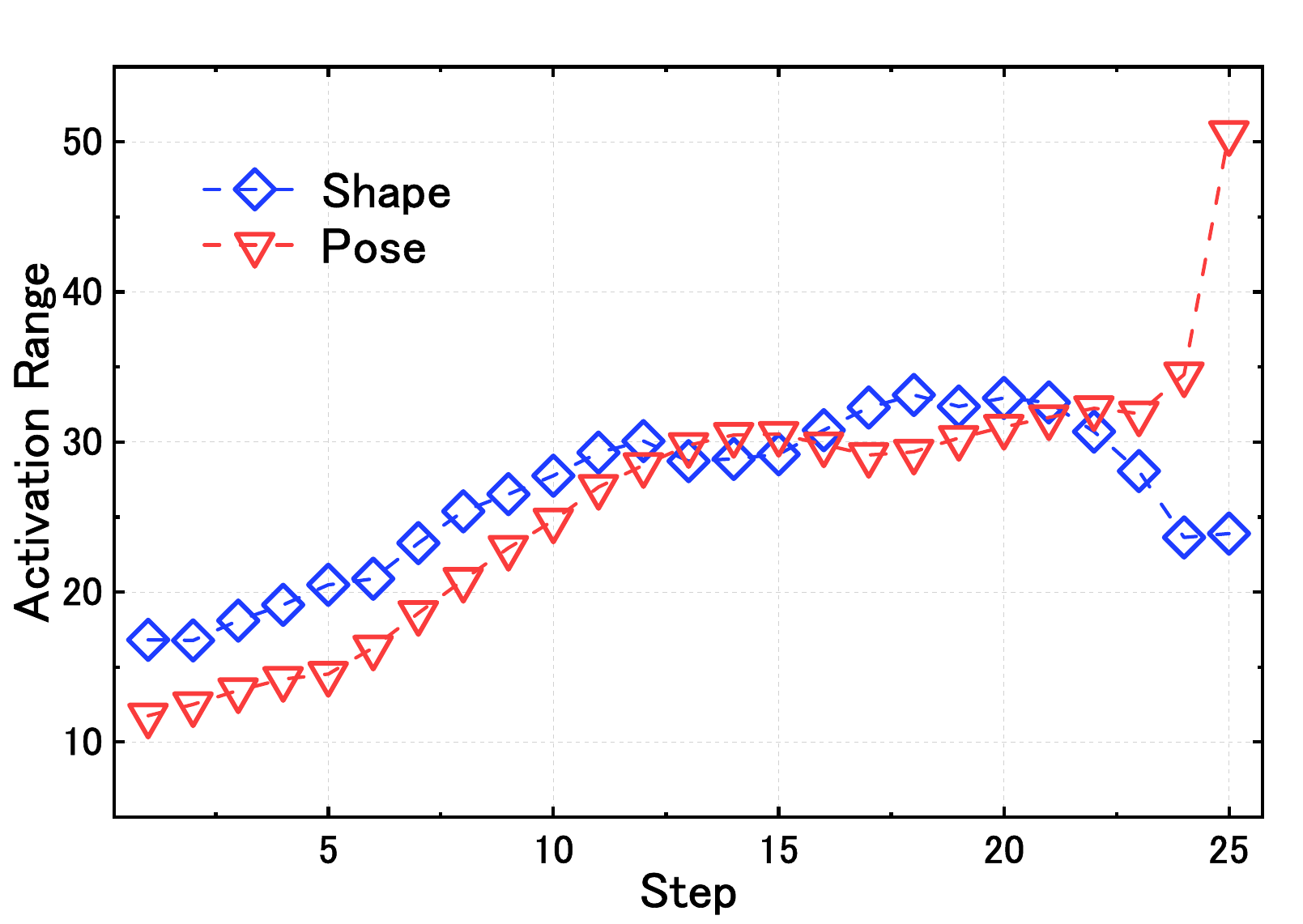}
    \caption{Out Proj of SA in Blk 21.}
    \label{Fig_Appendix_Step_Dep_b}
\end{subfigure}
\hfill
\begin{subfigure}{0.24\linewidth}
    \includegraphics[width=\linewidth]{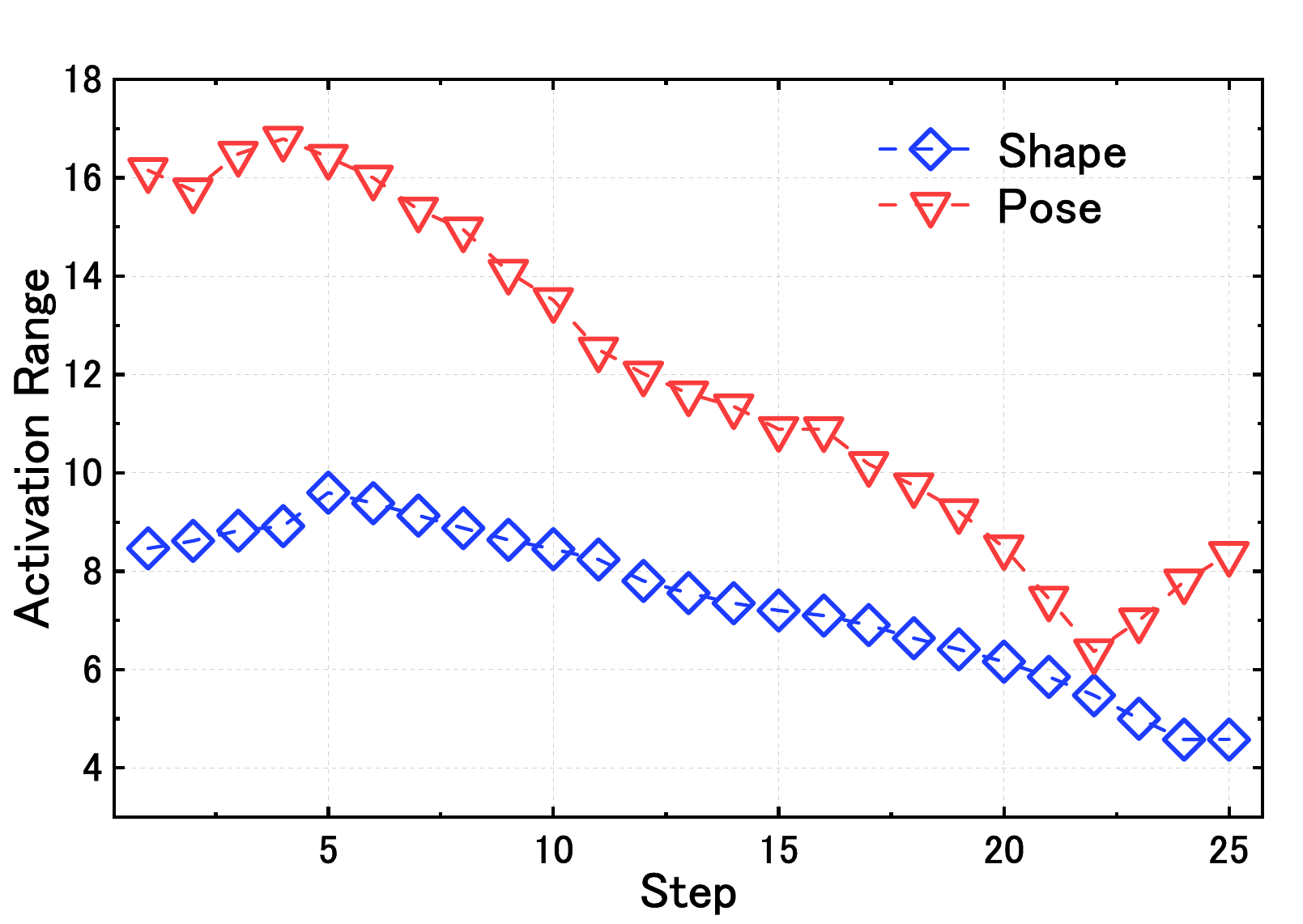}
    \caption{QKV Proj of SA in Blk 10.}
    \label{Fig_Appendix_Step_Dep_c}
\end{subfigure}
\hfill
\begin{subfigure}{0.24\linewidth}
    \includegraphics[width=\linewidth]{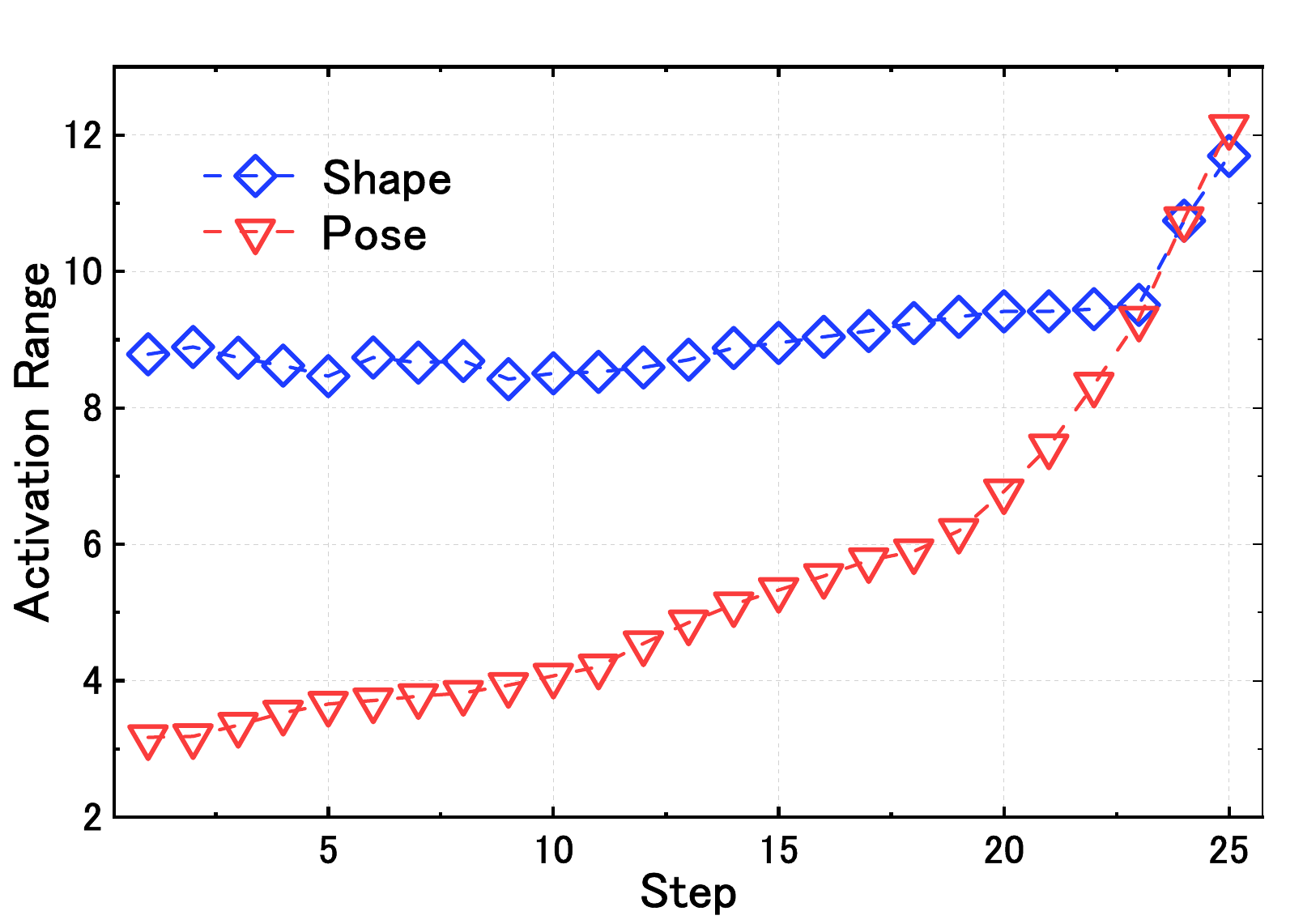}
    \caption{Lin1 Proj of MLP in Blk 4.}
    \label{Fig_Appendix_Step_Dep_d}
\end{subfigure}
\caption{Min-max activation ranges of the shape and pose streams across 25 sampling steps at four selected positions within the SS generator (single image, conditional passes). Activation ranges vary by up to an order of magnitude along the sampling trajectory, making it difficult for a single calibrated quantization scale to effectively accommodate all sampling steps.}
\label{Fig_Appendix_Step_Dep}
\end{figure}

Beyond token-wise variations, activation ranges also fluctuate considerably throughout the iterative generation process. As shown in Fig.~\ref{Fig_Appendix_Step_Dep}, the activation ranges of both streams exhibit pronounced step-dependent variations, reaching up to an order of magnitude over the sampling trajectory. Furthermore, these temporal variations follow distinct patterns across layers and streams. For instance, the activation range of the shape stream decreases sharply toward the end of sampling in Fig.~\ref{Fig_Appendix_Step_Dep_a}, whereas that of the pose stream increases substantially in Fig.~\ref{Fig_Appendix_Step_Dep_d}.

Collectively, these observations highlight the difficulty of accommodating heterogeneous activation ranges across tokens, samples, and sampling steps with statically calibrated quantization parameters. Although step-specific quantization could partially alleviate temporal variations, independently optimizing quantization parameters for each sampling step would incur a reconstruction cost that scales linearly with the number of sampling steps, undermining the efficiency of PTQ. We therefore adopt dynamic per-token asymmetric activation quantization, which adaptively determines the quantization scale and zero-point through a lightweight online min/max search for each token. This configuration accommodates the aforementioned variations without requiring step-specific optimization. The online quantization procedure is further fused into preceding operators to minimize runtime overhead, as detailed in Appendix~\ref{Chapt_Appendix_Acceleration_Engine}.

\section{Cross-Sample Stability of Channel-Wise Activation Distributions}
\label{Chapt_Appendix_Sample_Consistency}

Although activation ranges vary substantially across tokens, samples, and sampling steps, as discussed in Appendix~\ref{Chapt_Appendix_Token_Step_Variation}, the effectiveness of static reparameterization depends on the cross-sample consistency of channel-wise activation patterns. To investigate this property, we collect activation statistics from 100 different samples at three representative reparameterization sites in Block 4 of the SS generator. For each sample, we compute the min-max activation range of each channel across tokens. Let $\mathbf{r}_i\in\mathbb{R}^{64}$ denote the resulting activation range profile over the first 64 channels of the $i$-th sample. We quantify cross-sample consistency using the mean pairwise Pearson correlation coefficient:
\begin{equation}
    r = \frac{2}{N(N-1)} \sum_{1\leq i<j\leq N} \operatorname{Pearson}(\mathbf{r}_i,\mathbf{r}_j),
    \label{Eq_Appendix_Cross_Sample_Correlation}
\end{equation}
where $N=100$ and $\operatorname{Pearson}(\cdot,\cdot)$ denotes the Pearson correlation coefficient between two channel-wise activation range profiles.

\begin{figure}[htbp]
\centering
\begin{subfigure}{0.49\linewidth}
    \includegraphics[width=\linewidth]{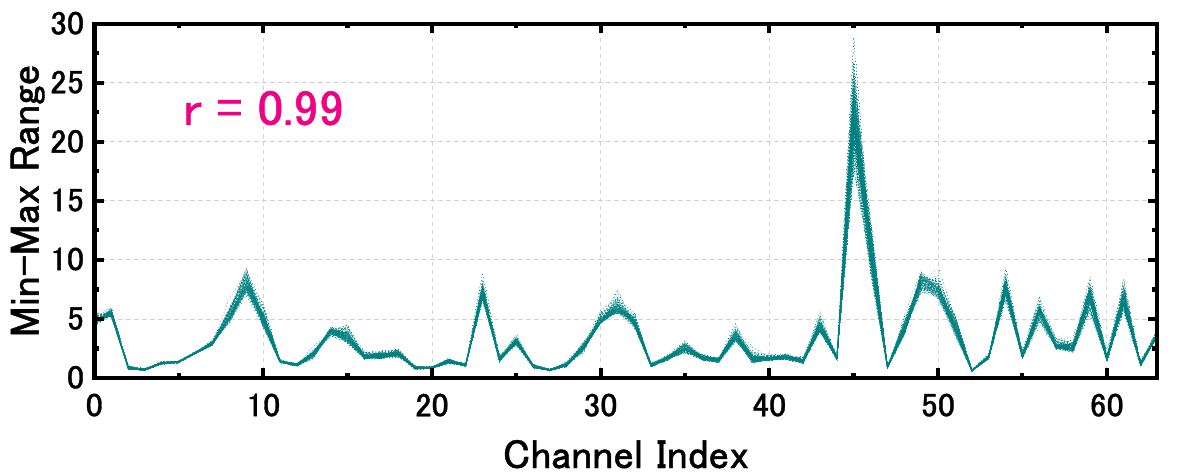}
    \caption{Shape Stream.}
    \label{}
\end{subfigure}
\hfill
\begin{subfigure}{0.49\linewidth}
    \includegraphics[width=\linewidth]{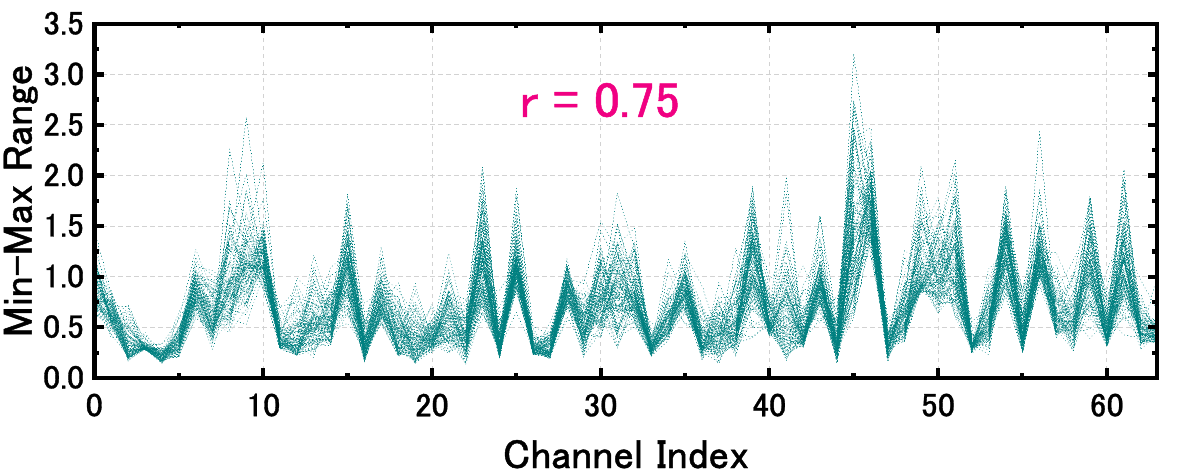}
    \caption{Pose Stream.}
    \label{}
\end{subfigure}
\caption{Channel-wise min-max activation ranges of 100 samples at the self-attention QKV projection of SS generator block 4: (a) shape stream and (b) pose stream. Each dotted line corresponds to one sample, with the first 64 channels shown. $r$ denotes the mean pairwise correlation between sample-wise range profiles. Despite pronounced inter-channel heterogeneity, salient channels remain largely consistent across samples.}
\label{Fig_Appendix_Channel_Var_Sample_AdaLN}
\end{figure}

\begin{figure}[htbp]
\centering
\begin{subfigure}{0.49\linewidth}
    \includegraphics[width=\linewidth]{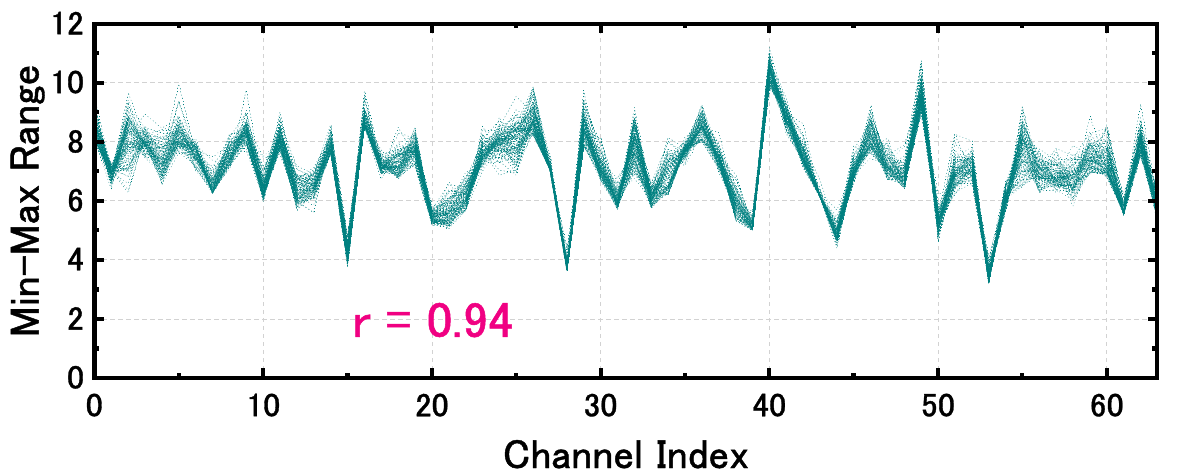}
    \caption{Query.}
    \label{}
\end{subfigure}
\hfill
\begin{subfigure}{0.49\linewidth}
    \includegraphics[width=\linewidth]{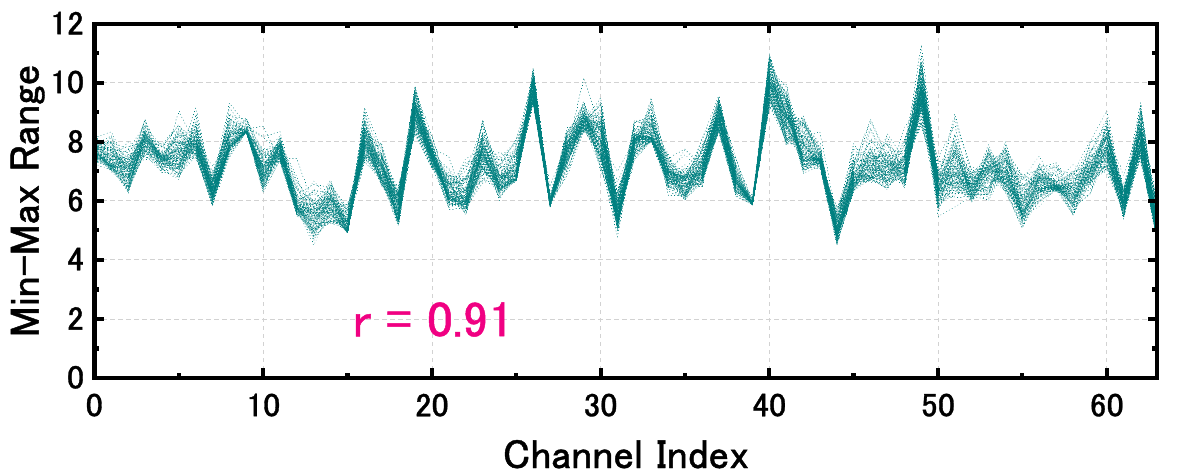}
    \caption{Key.}
    \label{}
\end{subfigure}
\caption{Channel-wise min-max activation ranges of 100 samples at the self-attention post-projection query and key of SS generator block 4: (a) query and (b) key. Each dotted line corresponds to one sample, with the first 64 channels shown. $r$ denotes the mean pairwise correlation between sample-wise range profiles. Despite pronounced inter-channel heterogeneity, salient channels remain largely consistent across samples.}
\label{Fig_Appendix_Channel_Var_Sample_RMSNorm}
\end{figure}

\begin{figure}[htbp]
\centering
\begin{subfigure}{0.49\linewidth}
    \includegraphics[width=\linewidth]{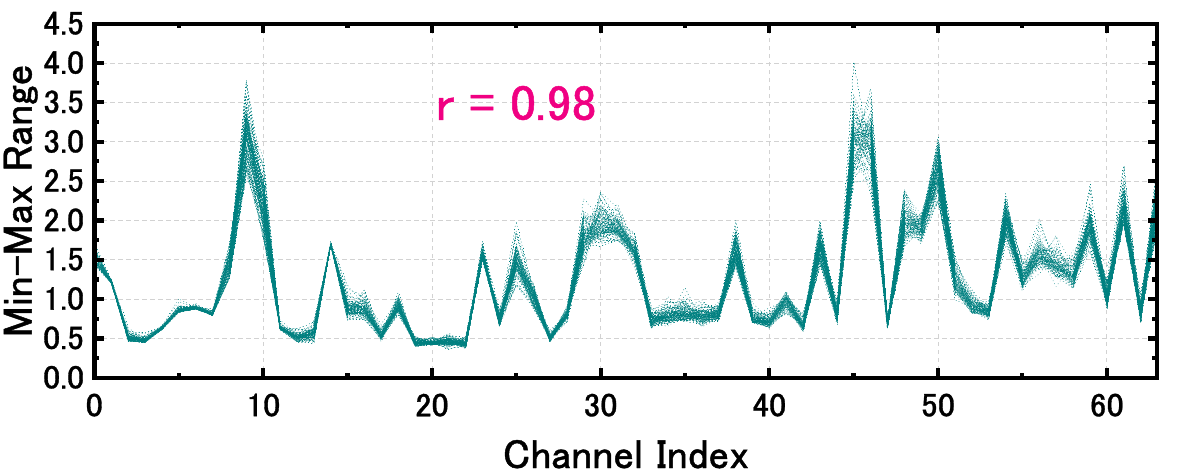}
    \caption{Shape Stream.}
    \label{}
\end{subfigure}
\hfill
\begin{subfigure}{0.49\linewidth}
    \includegraphics[width=\linewidth]{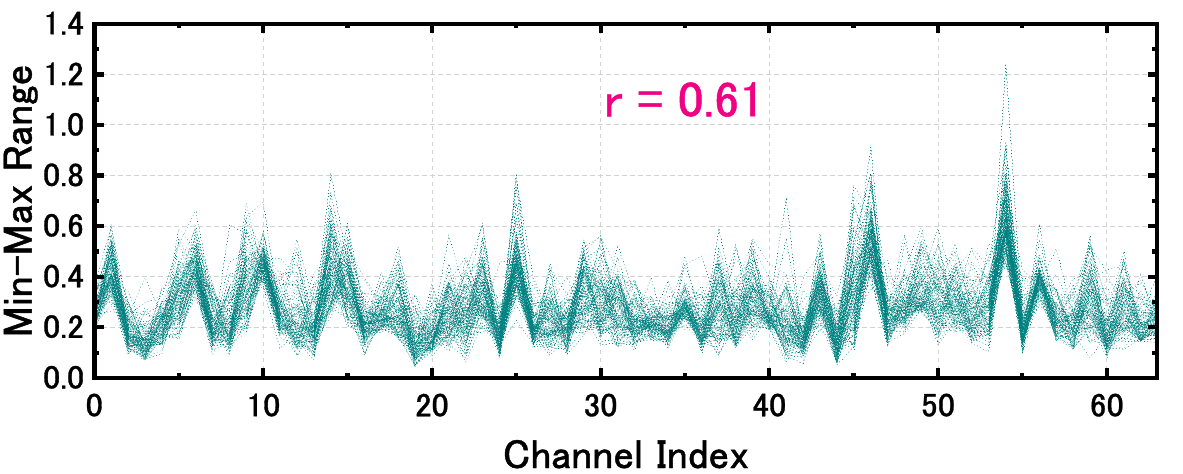}
    \caption{Pose Stream.}
    \label{}
\end{subfigure}
\caption{Channel-wise min-max activation ranges of 100 samples at the cross-attention query projection of SS generator block 4: (a) shape stream and (b) pose stream. Each dotted line corresponds to one sample, with the first 64 channels shown. $r$ denotes the mean pairwise correlation between sample-wise range profiles. Despite pronounced inter-channel heterogeneity, salient channels remain largely consistent across samples.}
\label{Fig_Appendix_Channel_Var_Sample_LN}
\end{figure}

As illustrated in Fig.~\ref{Fig_Appendix_Channel_Var_Sample_AdaLN}, despite the pronounced distributional heterogeneity between the shape and pose streams at the self-attention QKV projection, salient channels remain largely consistent across samples within each stream, yielding correlation coefficients of 0.99 and 0.75, respectively. Similar cross-sample consistency is observed for the post-projection query and key activations in Fig.~\ref{Fig_Appendix_Channel_Var_Sample_RMSNorm}, with correlation coefficients of 0.94 and 0.91, respectively. Furthermore, Fig.~\ref{Fig_Appendix_Channel_Var_Sample_LN} reveals consistent channel-wise activation patterns at the cross-attention query projection, particularly in the shape stream ($r=0.98$). Although the pose stream exhibits greater inter-sample variability ($r=0.61$), prominent activation peaks remain observable at similar channel positions across samples.

These observations suggest that the relative salience of individual channels is largely preserved across input samples despite variations in absolute activation magnitudes. Such consistency enables CSR to derive representative channel-wise scaling vectors from a small calibration dataset and subsequently fold them into existing model parameters without additional inference overhead.

\section{Evaluation Protocols and Dataset Composition}
\label{Chapt_Appendix_Evaluation_Protocols}

\subsection{Evaluation Protocols}

\textbf{Shape Evaluation.} We evaluate the geometric fidelity of reconstructed objects independently of their predicted poses and scales. Specifically, we sample $10^6$ points from the surfaces of both the predicted and ground-truth meshes with probabilities proportional to the surface area. Each point cloud is independently normalized to $[-1,1]^3$ by centering its bounding box at the origin and dividing its coordinates by half of the longest bounding box dimension. We subsequently align the predicted point cloud to the ground truth using multi-start Iterative Closest Point (ICP) with 28 initial rotations, comprising 24 cube rotations and four PCA-based initializations. The alignment yielding the lowest Chamfer distance is selected for further refinement.

Let $\widehat{\mathcal{P}}$ and $\mathcal{P}$ denote the aligned predicted and ground-truth point clouds, respectively, and let $d(\mathbf{x},\mathcal{P})=\min_{\mathbf{p}\in\mathcal{P}}\|\mathbf{x}-\mathbf{p}\|_2$ denote the nearest-neighbor distance. We report the following three shape metrics: \textbf{i)} F1@0.01 measures the harmonic mean of precision and recall at a distance threshold of $\tau=0.01$, defined as:
\begin{equation}
    \mathrm{F1}@\tau = \frac{2\mathrm{Pr}\cdot\mathrm{Re}}{\mathrm{Pr}+\mathrm{Re}},
    \label{Eq_Appendix_Evaluation_F1}
\end{equation}
where precision and recall are computed as:
\begin{equation}
    \mathrm{Pr} = \frac{|\{\mathbf{p}\in\widehat{\mathcal{P}}\mid d(\mathbf{p},\mathcal{P})<\tau\}|}{|\widehat{\mathcal{P}}|},
    \qquad
    \mathrm{Re} = \frac{|\{\mathbf{p}\in\mathcal{P} \mid d(\mathbf{p},\widehat{\mathcal{P}})<\tau\}|}{|\mathcal{P}|}.
    \label{Eq_Appendix_Evaluation_PR}
\end{equation}
\textbf{ii)} Voxel Intersection over Union (vIoU) measures the intersection over union of the occupied voxel sets obtained by voxelizing both aligned point clouds onto a $64^3$ grid spanning $[-1,1]^3$. \textbf{iii)} Earth Mover's Distance (EMD) measures the minimum average Euclidean distance under an optimal one-to-one correspondence between two point sets randomly subsampled from the aligned point clouds:
\begin{equation}
    \mathrm{EMD} = \min_{\pi\in\Pi_N} \frac{1}{N}\sum_{i=1}^{N} \left\|\widehat{\mathbf{p}}_i-\mathbf{p}_{\pi(i)}\right\|_2,
    \label{Eq_Appendix_Evaluation_EMD}
\end{equation}
where $N=2{,}048$ and $\Pi_N$ denotes the set of all permutations of $\{1,\ldots,N\}$. The optimal correspondence is obtained using the Hungarian algorithm.

\textbf{Layout Evaluation.} We evaluate the spatial layout of reconstructed objects in the camera coordinate system of the input image. The predicted and ground-truth meshes are transformed into the camera coordinate system using their respective rotations, translations, and scales. We sample $50{,}000$ surface points from each transformed mesh and report the following three layout metrics: \textbf{i)} 3D Intersection over Union (3D IoU) measures the intersection over union of the axis-aligned bounding boxes of the predicted and ground-truth meshes.
\textbf{ii)} ICP Rotation Error (ICP-Rot) measures the residual orientation error in degrees, defined as the rotation angle of the rigid transformation estimated by ICP to align the predicted point cloud with the ground truth. \textbf{iii)} ADD-S@0.1 measures the fraction of instances whose normalized symmetric average nearest-neighbor distance (ADD-S) falls below 0.1. Specifically, let $\widehat{\mathcal{Q}}$ and $\mathcal{Q}$ denote the predicted and ground-truth point clouds in camera coordinates, respectively. We compute ADD-S as
\begin{equation}
    \mathrm{ADD\text{-}S} = \frac{1}{2D_{\mathrm{gt}}} \left(\frac{1}{|\widehat{\mathcal{Q}}|} \sum_{\mathbf{q}\in\widehat{\mathcal{Q}}} d(\mathbf{q},\mathcal{Q})
    +
    \frac{1}{|\mathcal{Q}|} \sum_{\mathbf{q}\in\mathcal{Q}} d(\mathbf{q},\widehat{\mathcal{Q}})\right),
    \label{Eq_Appendix_Evaluation_ADDS}
\end{equation}
where $D_{\mathrm{gt}}$ denotes the diameter of the ground-truth object.

All metrics are averaged over the eligible test instances. When a model fails to generate a valid mesh, the corresponding instance is assigned a score of zero for F1@0.01, vIoU, 3D IoU, and ADD-S@0.1, and is excluded from the computation of EMD and ICP-Rot, for which the errors are undefined.

\subsection{Dataset Composition}

\begin{table}[htbp]
\centering
\caption{Dataset composition and evaluation splits of SA3DAO and ADT. The training split of SA3DAO is exclusively used for PTQ calibration and reconstruction. No additional calibration is performed on ADT.}
\label{Table_Appendix_Dataset_Composition}
\begin{tabular}{lcc}
\toprule
\textbf{Dataset Property} & \textbf{SA3DAO}~\cite{SAM3D} & \textbf{ADT}~\cite{ADT} \\
\midrule
Data Source & Real-World Photographs & Egocentric Video Frames \\
Calibration Pool Size & 99 & -- \\
Calibration Images Used & 8 & 0 \\
\midrule
Test Images/Frames & 100 & 40 \\
Object Instances per Image & 1 & 26 \\
Shape Evaluation Instances & 100 & 1,040 \\
Layout Evaluation Instances & 93 & 1,040 \\
\midrule
Ground-Truth Geometry & Artist-Created Meshes & Scanned Meshes \\
Input Point Maps & Provided / Estimated & Back-Projected GT Depth \\
\bottomrule
\end{tabular}
\end{table}

Table~\ref{Table_Appendix_Dataset_Composition} summarizes the dataset composition and evaluation splits used in our experiments.

\textbf{SA3DAO.} SA3DAO~\cite{SAM3D} is a real-world 3D object reconstruction benchmark comprising 199 images with corresponding object masks (\texttt{objects\_0001-0100.zip}). Since ground-truth meshes are publicly available for only a subset of these samples, we define the training and test splits based on the availability of 3D annotations. Specifically, the 99 samples without publicly available 3D annotations constitute our training split, from which eight samples are randomly selected for PTQ calibration and reconstruction. The remaining 100 samples with artist-created ground-truth meshes constitute our test split, ensuring that the calibration and evaluation sets are strictly disjoint. All 100 test samples are used for shape evaluation, while layout evaluation is conducted on the 93 samples with ground-truth poses and point maps. For the remaining seven samples, we employ the built-in depth estimation model, MoGe, to generate the input point maps for shape evaluation.

\textbf{ADT.} Aria Digital Twin (ADT)~\cite{ADT} is an egocentric video dataset featuring complex indoor environments with ground-truth depth, instance segmentation, object poses, and scanned 3D meshes. Following the evaluation scale of SAM3D~\cite{SAM3D}, we construct a test split comprising 40 frames from distinct video sequences. Since the exact frame indices used in the original work are not publicly available, we adopt a deterministic frame selection strategy to ensure reproducibility. Specifically, we retain rigid objects with available ground-truth meshes, a visibility ratio of at least 0.7, and a 2D bounding box area of at least $1{,}000$ pixels. Candidate frames are ranked by the proximity of their eligible object counts to 26, followed by the number of distinct object categories and the total bounding box area, both in descending order. We select at most one frame from each sequence, resulting in $1{,}040$ object instances across 40 frames, covering 69 distinct objects from 46 categories. The median bounding box area accounts for approximately 0.6\% of the image area, and only 27\% of the instances are fully visible, presenting additional challenges arising from small objects and partial occlusions. We further extend the original layout evaluation to shape reconstruction using the corresponding scanned meshes as geometric ground truth. Input point maps are obtained by back-projecting the ground-truth depth maps. The selected frame indices are provided in our code repository to facilitate reproducibility.

All quantized models are evaluated on ADT without additional calibration or reconstruction, allowing us to assess the generalizability of quantization parameters calibrated on single-object photographs to cluttered egocentric scenes.

\section{Ablation Study of Individual Schemes in Cross-Stream Reparameterization}
\label{Chapt_Appendix_CSR_Ablation}

To further investigate the contribution of each reparameterization scheme in CSR, we conduct additional ablation studies under W4A4 quantization on SA3DAO, with GPR enabled throughout. As shown in Table~\ref{Table_CSR_Ablation}, all three reparameterization schemes independently improve layout estimation across all evaluated metrics. Among them, \textbf{AdaLN}-based \textbf{Cross-Stream Activation Balance} yields the most substantial improvements in 3D IoU and ADD-S@0.1, increasing them by 24.3\% and 9.7\%, respectively. These results highlight the importance of accommodating heterogeneous activation distributions across the shape and pose streams under the shared modulation constraint. \textbf{RMSNorm}-based \textbf{Query-Key Balance} provides modest yet consistent improvements across all three metrics, while \textbf{LayerNorm}-based \textbf{Cross-Attention Query Reshaping} achieves the largest individual reduction in ICP-Rot, from 25.00 to 24.07. Combining all three schemes yields the best performance across all metrics, demonstrating their complementary benefits in mitigating activation distribution heterogeneity without introducing additional inference overhead.

\begin{table}[htbp]
\centering
\caption{Ablation study of individual reparameterization schemes in CSR under W4A4 quantization on SA3DAO.}
\label{Table_CSR_Ablation}
\begin{tabular}{ccc|ccc}
\toprule
\textbf{RMSNorm} & \textbf{AdaLN} & \textbf{LayerNorm} & \textbf{3D IoU ($\uparrow$)} & \textbf{ICP-Rot ($\downarrow$)} & \textbf{ADD-S@0.1 ($\uparrow$)} \\
\midrule
 & & & 0.1972 & 25.00 & 0.3333 \\
$\checkmark$ & & & 0.1984 & 24.92 & 0.3441 \\
 & $\checkmark$ & & 0.2452 & 24.60 & 0.3656 \\
 & & $\checkmark$ & 0.2030 & 24.07 & 0.3333 \\
$\checkmark$ & $\checkmark$ & $\checkmark$ & \textbf{0.2478} & \textbf{23.91} & \textbf{0.3763} \\
\bottomrule
\end{tabular}
\end{table}

\section{Implementation Details of Acceleration Engine with Additional Measurement Results}
\label{Chapt_Appendix_Acceleration_Engine}

\subsection{Implementation Details of Acceleration Engine}
\label{Chapt_Appendix_Acceleration_Engine_Implementation_Details}

To demonstrate the practical acceleration achievable through PTQ4SAM3D, we implement a GPU inference engine using CUTLASS~\cite{CUTLASS} and Triton~\cite{Triton}, replacing 867 quantized linear layers and 72 dense attention operators within the original SAM3D pipeline. The acceleration engine exploits low-bit integer Tensor Core computations and kernel fusion, while unquantized components retain their original implementations. The complete acceleration engine is open-sourced in our code repository to facilitate practical deployment and future research. Considering both the quantization performance in Tables~\ref{Table_PTQ4SAM3D_Shape_Results} and~\ref{Table_PTQ4SAM3D_Layout_Results} and the generation latency in Fig.~\ref{Fig_Acceleration_Measurement}, we recommend W8A8 as the preferred configuration for practical deployment, offering the best trade-off between generation quality and inference efficiency by achieving substantial acceleration with negligible accuracy degradation.

\textbf{i) Integer Linear Layers.} Given our per-token asymmetric activation quantization and per-channel symmetric weight quantization, the output of a quantized linear layer can be formulated as:
\begin{equation}
    y_{mn} = s_m^a s_n^w \left(\sum_k x_{mk}^{q}w_{nk}^{q} - z_m^a\sum_k w_{nk}^{q} \right)+b_n,
    \label{Eq_Appendix_Integer_Linear}
\end{equation}
where $m$, $n$, and $k$ index the tokens, output channels, and input channels, respectively. Here, $x_{mk}^{q}$ and $w_{nk}^{q}$ denote the quantized activation and weight, $s_m^a$ and $s_n^w$ are their respective scaling factors, $z_m^a$ is the activation zero-point, and $b_n$ is the bias. Since the weights remain fixed during inference, the weight summation in the zero-point correction term can be precomputed offline. We fuse zero-point correction, dequantization, and bias addition into the GEMM epilogue, avoiding intermediate INT32 memory accesses. For activation quantizers employing clipping during GPR, the learned clipping ratios are incorporated into the quantization scale computation, requiring no additional clipping operations beyond the standard quantization procedure. W4A4 employs INT4 Tensor Core operations where supported, while W4A8 and W8A8 employ INT8 Tensor Core operations. On GPU architectures without native INT4 support (e.g., Blackwell-based GPUs such as the RTX 5090), W4A4 is executed using INT8 kernels.

\textbf{ii) Activation Quantization Fusion.} Dynamic activation quantization introduces additional memory accesses and kernel launches when implemented independently. To mitigate this overhead, we fuse per-token activation quantization into preceding operators, including LayerNorm, AdaLN, and GELU. The fused kernels directly generate integer activation codes and their corresponding quantization parameters without materializing intermediate FP activations in global memory. Quantized activations are further reused across projections sharing the same inputs and quantization configurations.

\textbf{iii) Hybrid FlashAttention Quantization.} We implement hybrid FlashAttention~\cite{FlashAttention2} quantization for the SS generator based on the FlashAttention computation scheme. The query-key dot products are computed using INT8 Tensor Cores, with asymmetric quantization compensated through zero-point correction, while softmax and the subsequent PV products retain FP16 computations. The tiled computation and online softmax avoid materializing the attention matrix. We further exploit the MoT architecture to reuse quantized keys across streams and eliminate explicit key/value concatenation.

\textbf{iv) Runtime Optimization and Model Storage.} We employ CUDA Graphs to reduce kernel launch overhead during iterative generation, capturing the SS backbone and the Transformer blocks of the SLAT generator. After folding the CSR scaling vectors into model parameters, quantized weights are exported as packed integer codes, with two 4-bit weights stored per byte.

\subsection{Experimental Environment and Measurement Protocol}

\textbf{Hardware and Software Environment.} We evaluate our Acceleration Engine on two GPU platforms covering three GPU models, namely the NVIDIA RTX A6000, RTX 3090, and RTX 5090. The detailed hardware and software configurations are described below.

\textbf{i) RTX A6000 Platform.} Measurements are conducted on a workstation equipped with an AMD Ryzen Threadripper PRO 5975WX CPU (32 cores and 64 threads), 220 GiB of system memory, and NVIDIA RTX A6000 GPUs (48 GB, Ampere architecture). All experiments are performed on a single GPU operating at its default power limit of 300 W. The workstation runs Ubuntu 20.04 with Linux kernel 5.15 and NVIDIA driver 550.144. The software environment comprises Python 3.11, PyTorch 2.5.1, CUDA 12.1, cuDNN 9.1, Triton 3.3.1, xFormers 0.0.28, and spconv 2.3.8. Integer GEMM kernels are implemented using CUTLASS 3.5.1 and compiled with NVCC 12.1 (\texttt{-O3}, targeting \texttt{sm\_86}), while the remaining custom kernels are implemented in Triton with just-in-time (JIT) compilation.

\textbf{ii) RTX 3090 Platform.} Measurements are conducted on a server equipped with two Intel Xeon Gold 6330 CPUs (28 cores and 56 threads each, 56 cores and 112 threads in total), 251 GiB of system memory, and an NVIDIA GeForce RTX 3090 GPU (24 GB, Ampere architecture). All experiments are performed on a single GPU operating at its default power limit of 350 W. The server runs Ubuntu 22.04 with Linux kernel 6.8 and NVIDIA driver 580.196. The software environment comprises Python 3.11, PyTorch 2.7.1, CUDA 12.8, cuDNN 9.7, Triton 3.3.1, xFormers 0.0.31, and spconv 2.3.8. Integer GEMM kernels are implemented using CUTLASS 3.5.1 and compiled with NVCC 12.8 (\texttt{-O3}, targeting \texttt{sm\_86}), while the remaining custom kernels are implemented in Triton with JIT compilation.

\textbf{iii) RTX 5090 Platform.} Measurements are conducted on a server equipped with two Intel Xeon Gold 6330 CPUs (28 cores and 56 threads each, 56 cores and 112 threads in total), 251 GiB of system memory, and NVIDIA GeForce RTX 5090 GPUs (32 GB, Blackwell architecture). All experiments are performed on a single GPU operating at its default power limit of 575 W. The server runs Ubuntu 22.04 with Linux kernel 6.8 and NVIDIA driver 580.196. The software environment comprises Python 3.11, PyTorch 2.7.1, CUDA 12.8, cuDNN 9.7, Triton 3.3.1, xFormers 0.0.31, and spconv 2.3.8. Integer GEMM kernels are implemented using CUTLASS 3.5.1 and compiled with NVCC 12.8 (\texttt{-O3}, targeting \texttt{sm\_120}), while the remaining custom kernels are implemented in Triton with JIT compilation.

\textbf{Latency Measurement.} We report the average end-to-end wall-clock latency per object over all 100 test samples of SA3DAO, using the same inputs, random seed, and sampling configurations as in the accuracy evaluation. Each model is evaluated in a single process on an otherwise idle GPU with a batch size of one, processing all samples sequentially. Before measurement, we perform one untimed warm-up inference to exclude the overhead of JIT compilation and CUDA Graph capture.

The timed region covers the entire generation pipeline, from input image loading to the decoded output, including conditional encoding, all 25 sampling steps of each generator, and decoding. Model loading is excluded from latency measurements. We explicitly synchronize the GPU before and after each inference to ensure accurate wall-clock measurements.

\subsection{Additional Measurement Results}

\textbf{i) Generation Speed.} Fig.~\ref{Fig_Acceleration_Measurement} and Table~\ref{Table_Appendix_Acceleration_3090} summarize the end-to-end generation latency of PTQ4SAM3D across three GPU platforms under different quantization configurations. Compared with the FP16 baseline, PTQ4SAM3D achieves up to 1.57$\times$, 1.64$\times$, and 1.72$\times$ speedups on the RTX A6000, RTX 3090, and RTX 5090, respectively. All three quantization configurations consistently deliver substantial inference acceleration across the evaluated GPU architectures.

\begin{table}[htbp]
\centering
\caption{End-to-end inference latency of SAM3D under different quantization configurations on the NVIDIA RTX 3090 (24 GB).}
\label{Table_Appendix_Acceleration_3090}
\begin{tabular}{c|cccc}
\toprule
 & \textbf{W4A4} & \textbf{W4A8} & \textbf{W8A8} & \textbf{FP16} \\
\midrule
\textbf{Generation Speed (Sec/Sample)} & 9.33 & 9.94 & 10.02 & 15.34 \\
\midrule
\textbf{Speedup} & 1.64$\times$ & 1.54$\times$ & 1.53$\times$ & 1.00$\times$ \\
\bottomrule
\end{tabular}
\end{table}

On the Ampere-based RTX A6000 and RTX 3090, W4A4 achieves the highest speedups by leveraging native INT4 Tensor Core operations for quantized linear layers. W4A8 and W8A8 exhibit nearly identical generation latency, as both configurations employ INT8 Tensor Core operations despite their different weight precisions. Nevertheless, the reduced weight precision of W4A8 offers additional opportunities for acceleration on customizable hardware platforms, such as FPGAs and dedicated edge accelerators, where mixed-precision arithmetic units can directly exploit the reduced operand bit-widths to improve computational parallelism and reduce data movement.

On the Blackwell-based RTX 5090, all three quantization configurations achieve comparable speedups ranging from 1.71$\times$ to 1.72$\times$. As discussed in Appendix~\ref{Chapt_Appendix_Acceleration_Engine_Implementation_Details}, the absence of native INT4 Tensor Core support for integer GEMM requires our acceleration engine to execute W4A4 using INT8 kernels. Consequently, all three configurations share the same arithmetic precision for quantized linear layers, resulting in similar end-to-end generation latency. Nevertheless, packed 4-bit weights can reduce memory traffic during inference, potentially contributing to incremental latency improvements. Notably, even without native INT4 computation, the RTX 5090 achieves the highest relative speedup among the evaluated platforms, demonstrating the effectiveness of our INT8-based execution and kernel fusion optimizations.

\begin{table}[htbp]
\centering
\caption{Model weight storage and compression ratios across different quantization configurations.}
\label{Table_Appendix_Weight_Compression}
\begin{tabular}{c|cccc}
\toprule
 & \textbf{W4A4} & \textbf{W4A8} & \textbf{W8A8} & \textbf{FP} \\
\midrule
\textbf{Storage (GiB)} & 1.93 & 1.93 & 2.57 & 5.48 \\
\midrule
\textbf{Compression Ratio} & 2.84$\times$ & 2.84$\times$ & 2.13$\times$ & 1.00$\times$ \\
\bottomrule
\end{tabular}
\end{table}

\textbf{ii) Model Storage.} Table~\ref{Table_Appendix_Weight_Compression} summarizes the model weight storage requirements and compression ratios of PTQ4SAM3D under different quantization configurations. Compared with the original FP model, W4A4 and W4A8 reduce the weight storage from 5.48 GiB to 1.93 GiB, achieving a compression ratio of 2.84$\times$. Both configurations exhibit identical storage requirements owing to their 4-bit weight precision. W8A8 reduces the model weight storage to 2.57 GiB, corresponding to a compression ratio of 2.13$\times$. These results demonstrate that PTQ4SAM3D substantially reduces the storage requirements of SAM3D, facilitating deployment on resource-constrained platforms.

\section{Activation Distribution Analysis of PTQ4SAM3D}
\label{Chapt_Appendix_Distribution_Analysis}

To further investigate the effectiveness of PTQ4SAM3D in reshaping activation distributions, we compare the original FP SAM3D with its quantized counterpart after completing the entire optimization procedure described in Appendix~\ref{Chapt_Appendix_Training_Algorithm}, including parameter calibration, block-wise reconstruction, and parameter folding. We visualize activation distributions at three representative reparameterization sites in Block 6 of the SS generator. All activations are collected during the conditional pass of the 13th sampling step, with 30 consecutive channels visualized for each comparison. To quantify inter-channel range disparities, we report the ratio of the maximum channel-wise activation range to the median channel-wise activation range. A smaller ratio indicates less pronounced range disparities between the most extreme and typical channels.

\begin{figure}[htbp]
\centering
\begin{subfigure}{0.24\linewidth}
    \includegraphics[width=\linewidth]{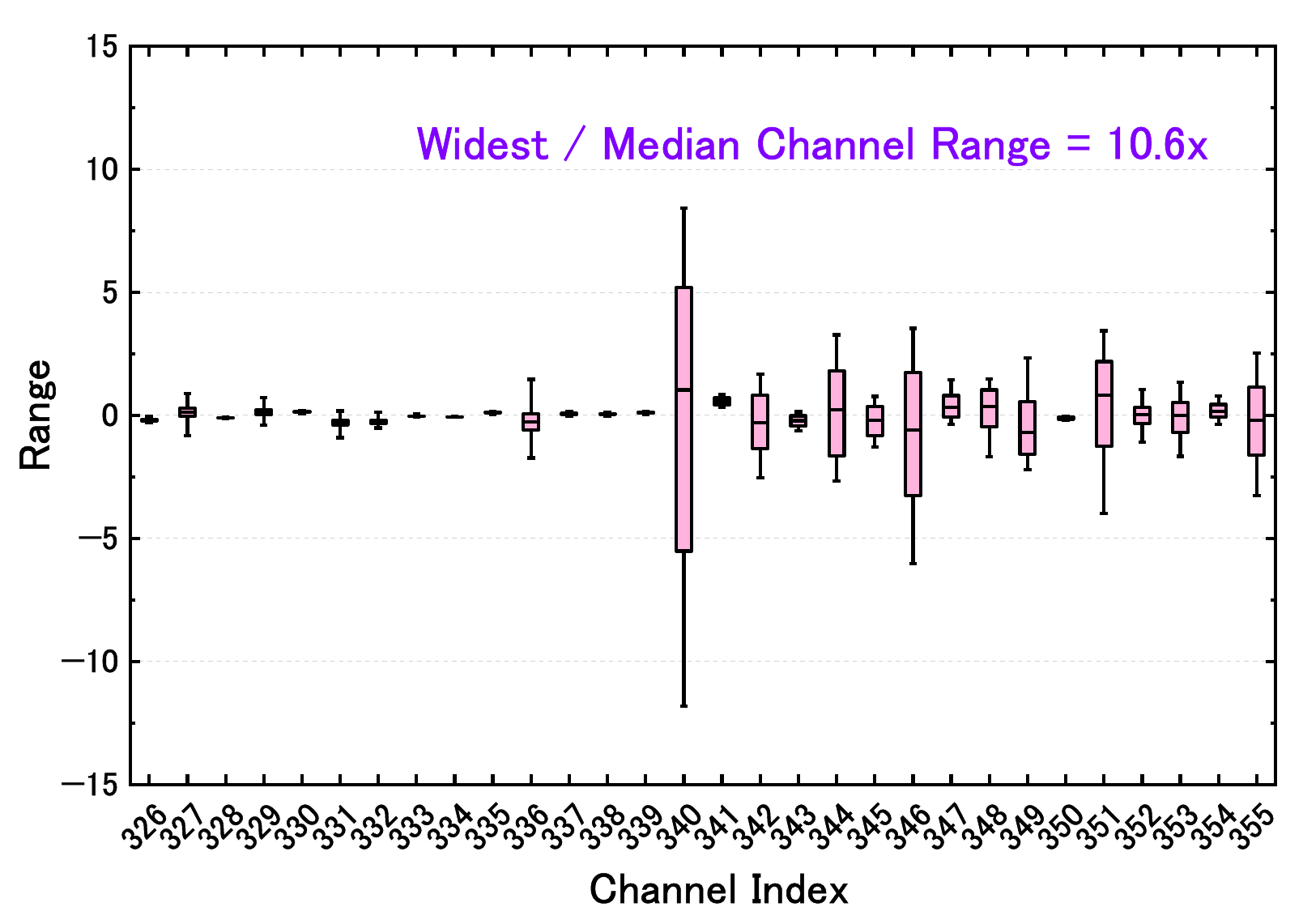}
    \caption{Original SAM3D: shape.}
    \label{}
\end{subfigure}
\hfill
\begin{subfigure}{0.24\linewidth}
    \includegraphics[width=\linewidth]{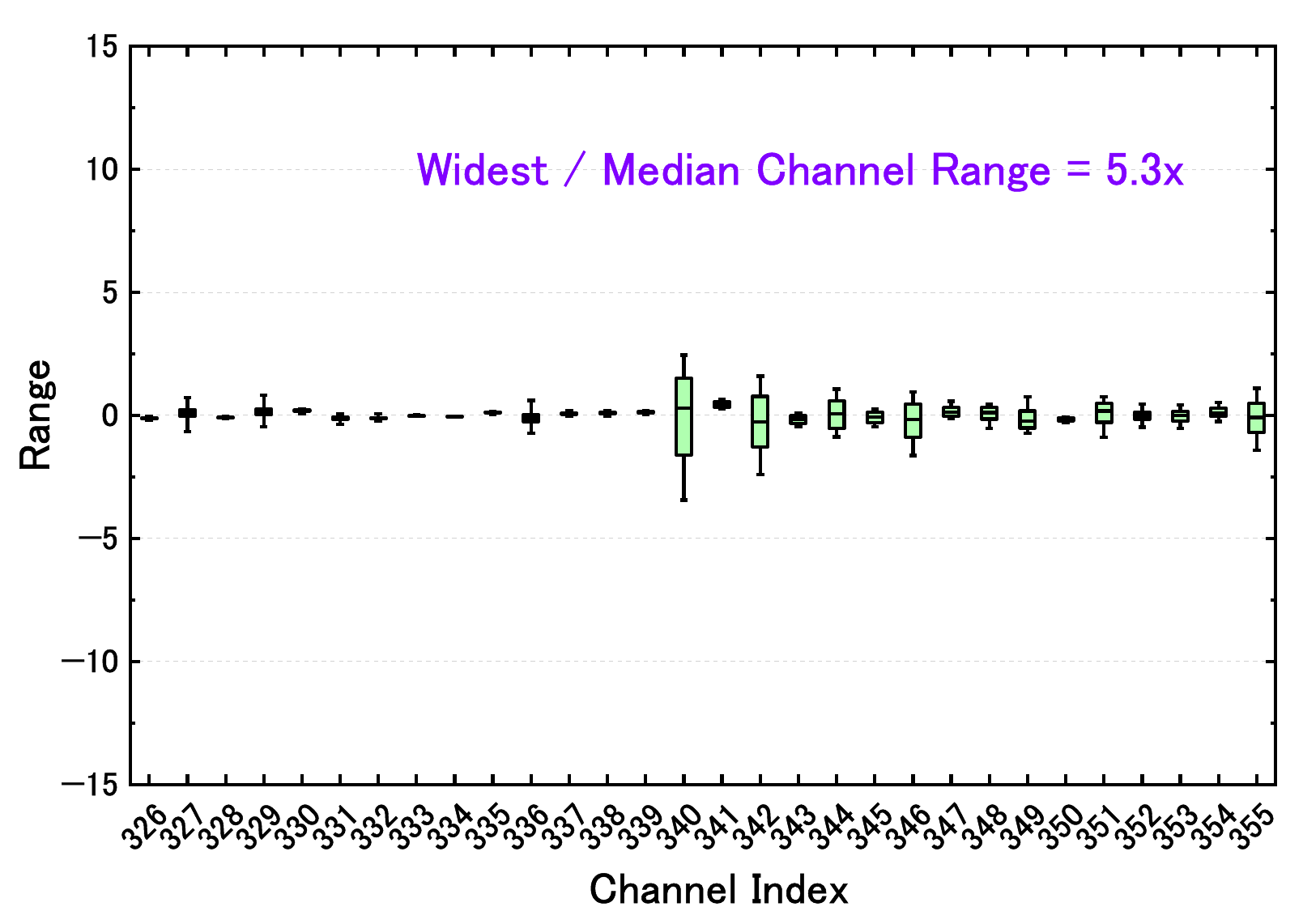}
    \caption{PTQ4SAM3D: shape.}
    \label{}
\end{subfigure}
\hfill
\begin{subfigure}{0.24\linewidth}
    \includegraphics[width=\linewidth]{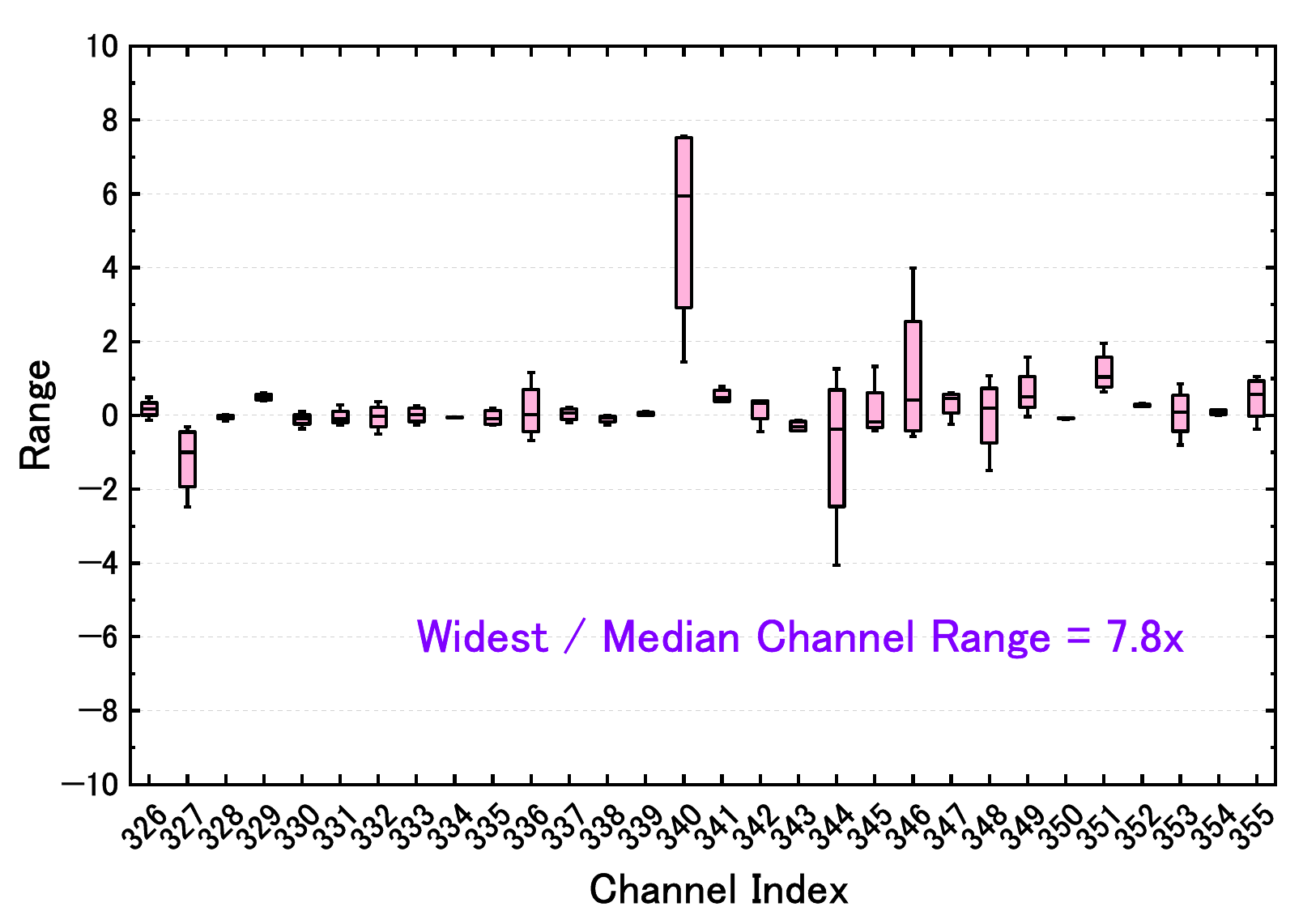}
    \caption{Original SAM3D: pose.}
    \label{}
\end{subfigure}
\hfill
\begin{subfigure}{0.24\linewidth}
    \includegraphics[width=\linewidth]{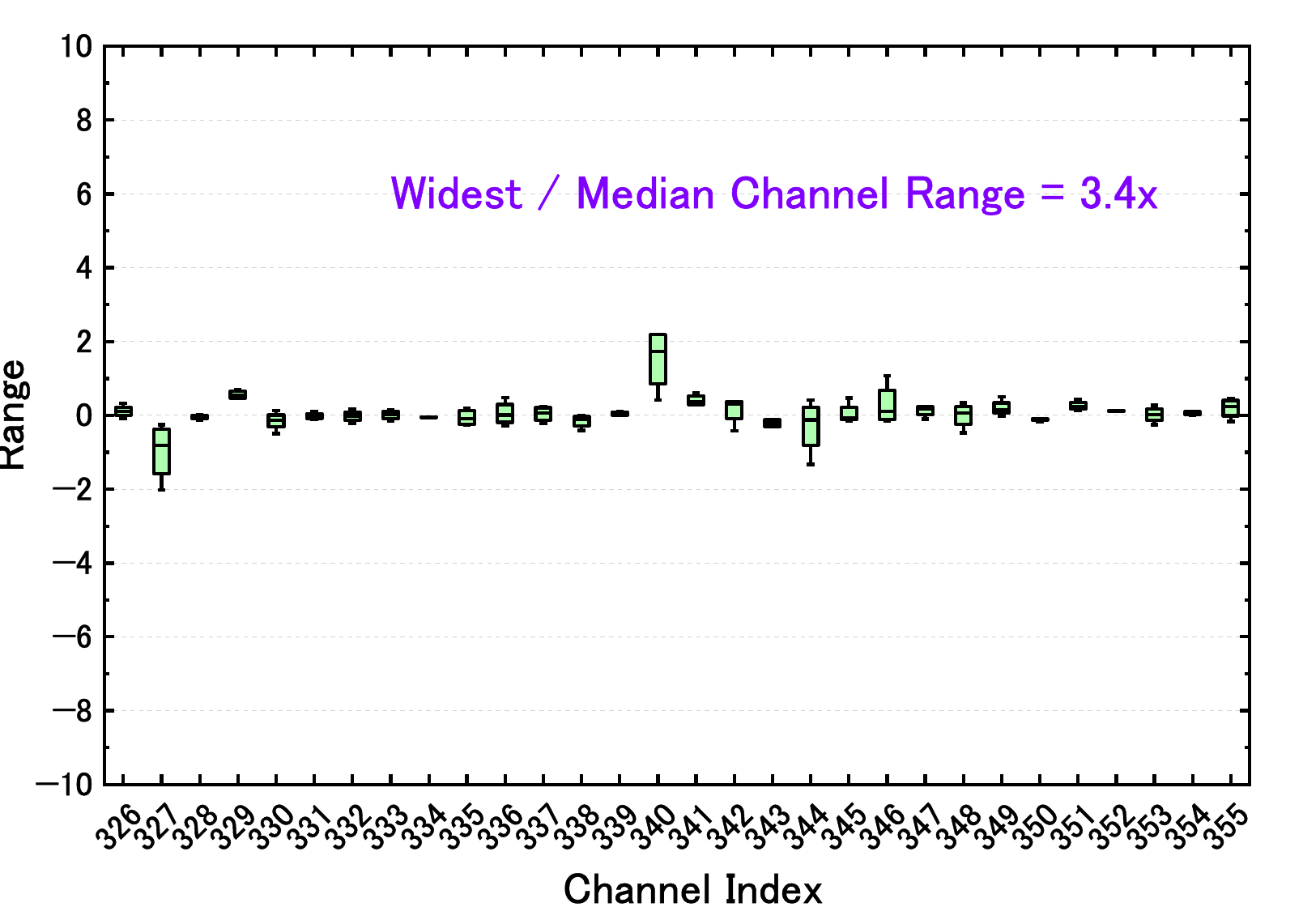}
    \caption{PTQ4SAM3D: pose.}
    \label{}
\end{subfigure}
\caption{Activation distributions at the self-attention QKV projection of the original SAM3D and PTQ4SAM3D for both shape and pose streams. Activations are collected from 30 consecutive channels in Block 6 of the SS generator (sampling step 13, conditional pass). PTQ4SAM3D effectively suppresses activation outliers in both streams despite their distinct channel-wise salience patterns.}
\label{Fig_Appendix_CSR_Effect_AdaLN}
\end{figure}

\textbf{Cross-Stream Activation Balance.} As illustrated in Fig.~\ref{Fig_Appendix_CSR_Effect_AdaLN}, the original shape and pose streams exhibit pronounced activation outliers at the self-attention QKV projection inputs, with salient channels occurring at different positions. After optimization, PTQ4SAM3D effectively suppresses these outliers, reducing the maximum-to-median range ratio from 10.6 to 5.3 in the shape stream and from 7.8 to 3.4 in the pose stream. These observations demonstrate that CSR can simultaneously alleviate inter-channel range disparities in both streams despite their distinct scaling requirements and shared AdaLN modulation parameters.

\begin{figure}[htbp]
\centering
\begin{subfigure}{0.24\linewidth}
    \includegraphics[width=\linewidth]{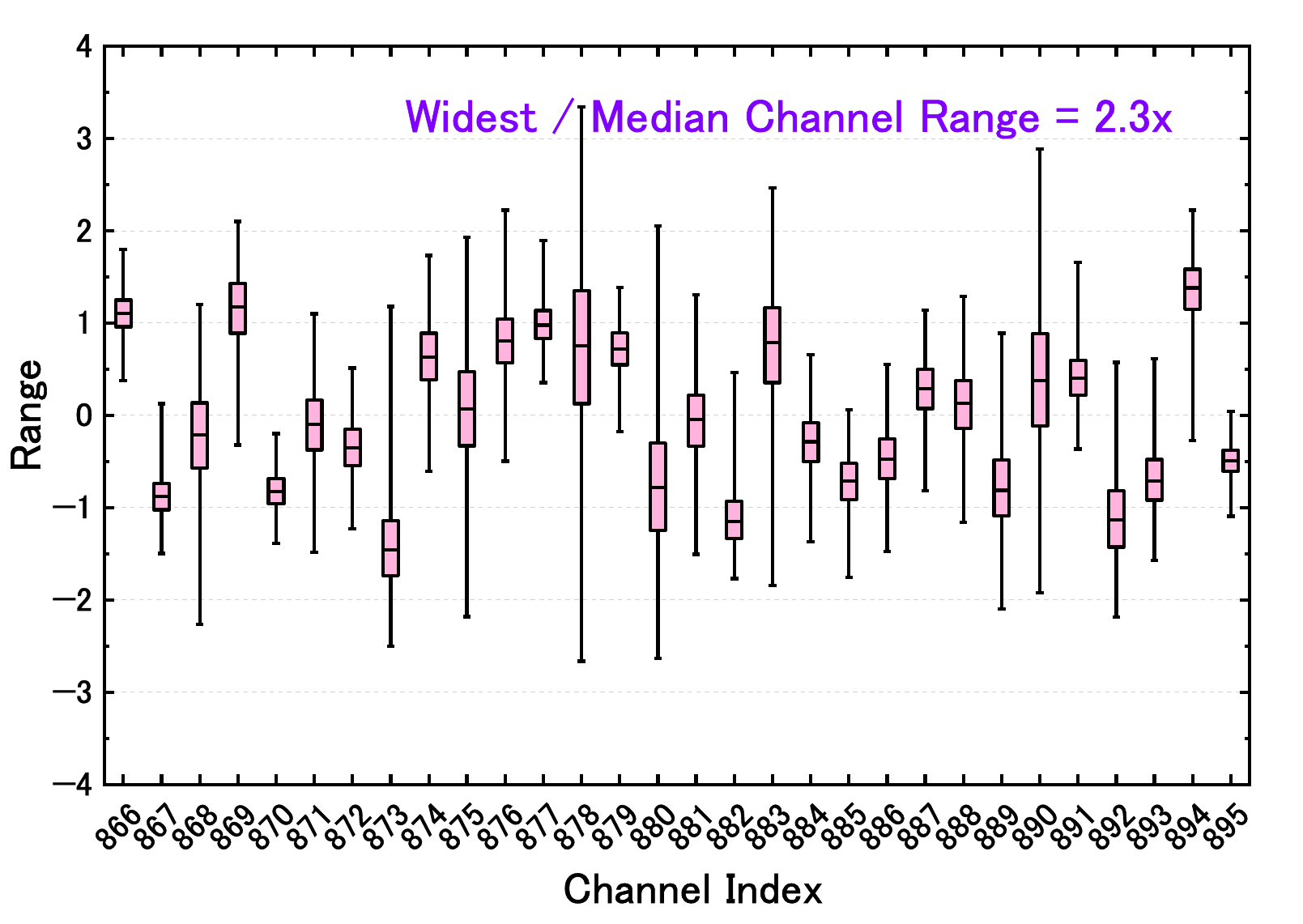}
    \caption{Original SAM3D: query.}
    \label{}
\end{subfigure}
\hfill
\begin{subfigure}{0.24\linewidth}
    \includegraphics[width=\linewidth]{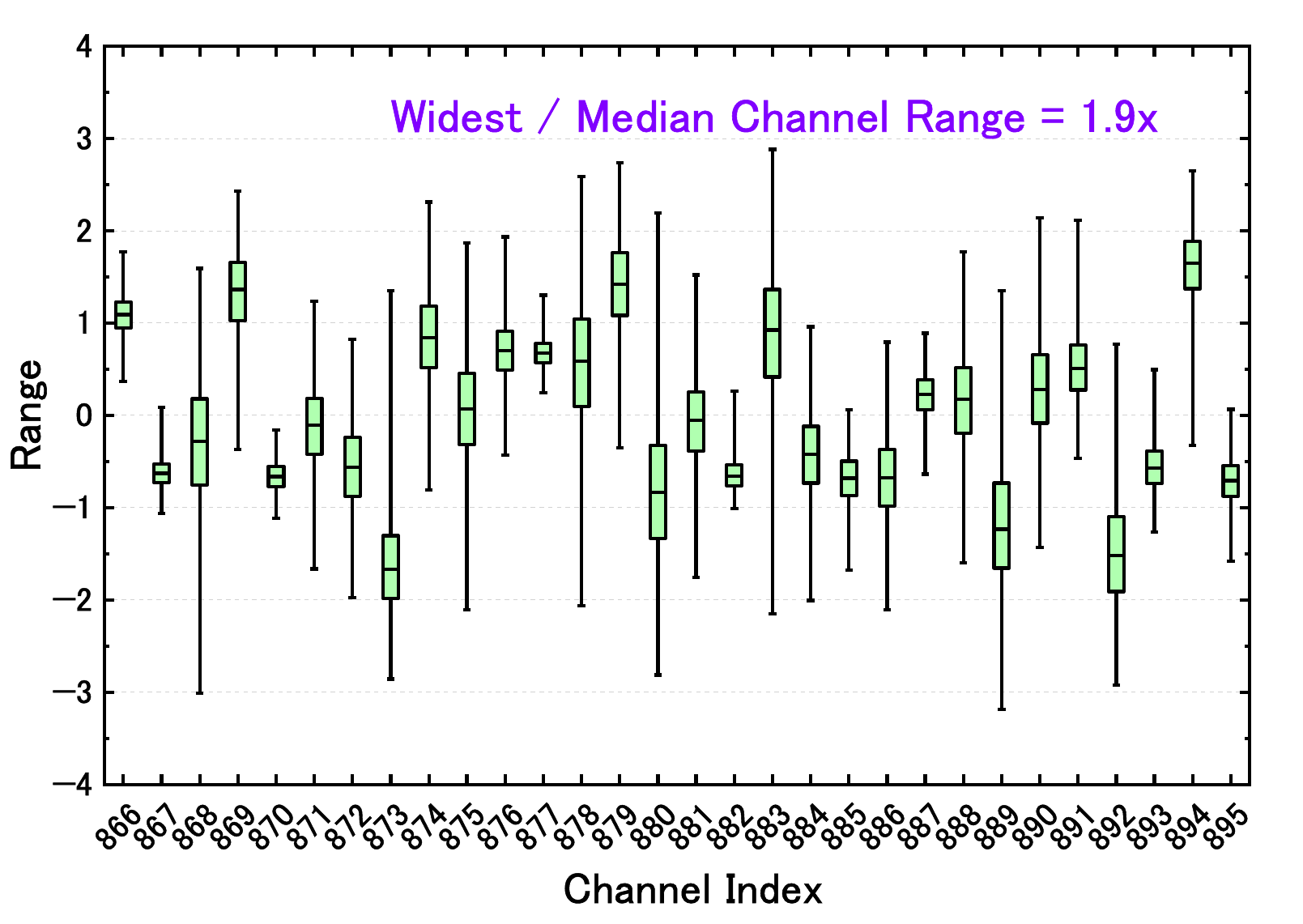}
    \caption{PTQ4SAM3D: query.}
    \label{}
\end{subfigure}
\hfill
\begin{subfigure}{0.24\linewidth}
    \includegraphics[width=\linewidth]{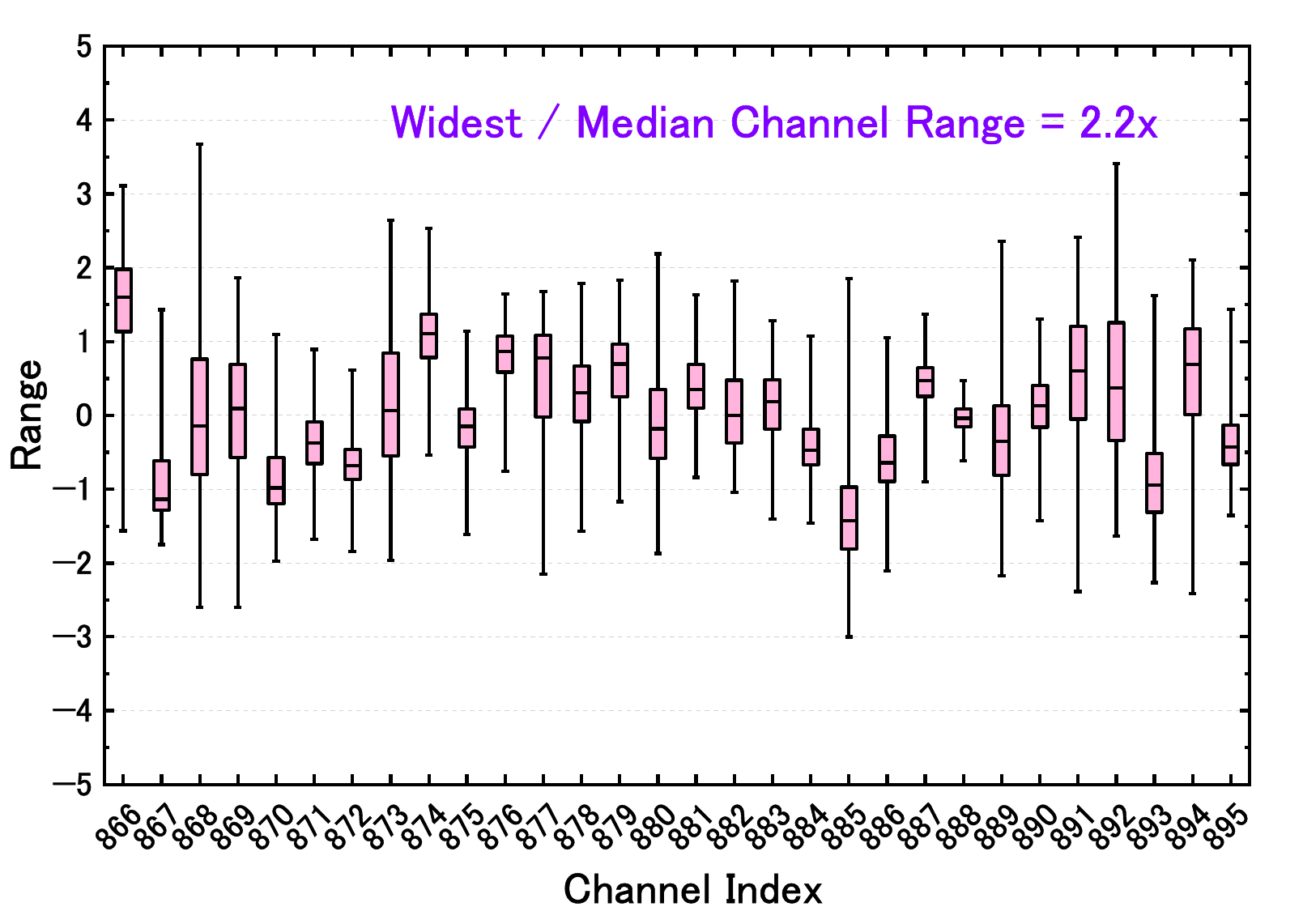}
    \caption{Original SAM3D: key.}
    \label{}
\end{subfigure}
\hfill
\begin{subfigure}{0.24\linewidth}
    \includegraphics[width=\linewidth]{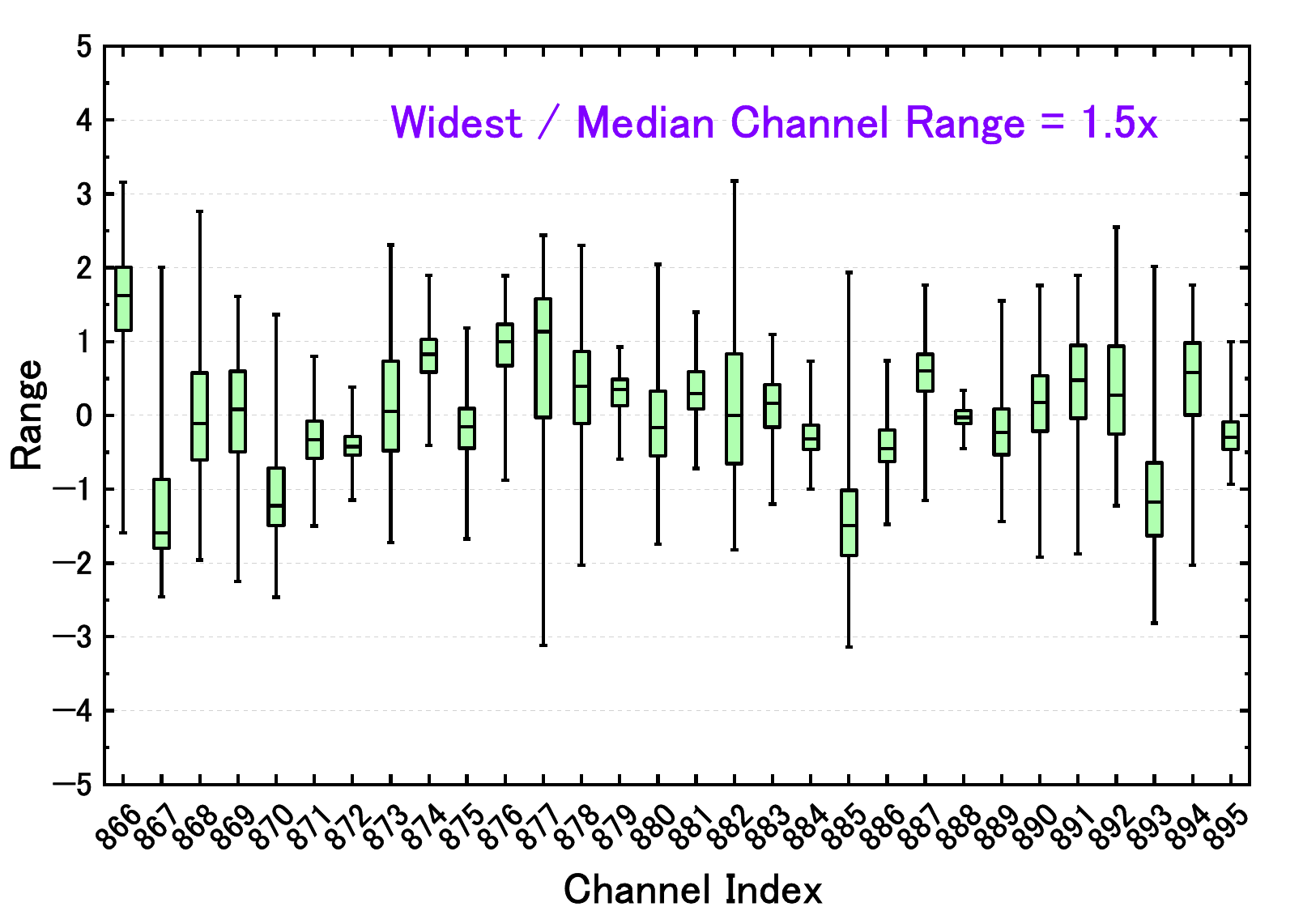}
    \caption{PTQ4SAM3D: key.}
    \label{}
\end{subfigure}
\caption{Post-normalization query and key activation distributions in the self-attention layers of the original SAM3D and PTQ4SAM3D. Activations are collected from 30 consecutive channels in Block 6 of the SS generator (sampling step 13, conditional pass). PTQ4SAM3D further mitigates inter-channel range disparities in both query and key activations.}
\label{Fig_Appendix_CSR_Effect_RMSNorm}
\end{figure}

\textbf{Query-Key Activation Balance.} Fig.~\ref{Fig_Appendix_CSR_Effect_RMSNorm} presents the distributions of query and key activations following RMSNorm. Although these activations exhibit relatively moderate inter-channel range disparities compared with the QKV projection inputs, further improvements are observed after optimization. Specifically, the maximum-to-median range ratios decrease from 2.3 to 1.9 for queries and from 2.2 to 1.5 for keys. These results illustrate the effectiveness of reciprocal scaling in balancing query and key activation magnitudes while preserving the mathematical equivalence of intra- and cross-stream attention prior to quantization.

\begin{figure}[htbp]
\centering
\begin{subfigure}{0.24\linewidth}
    \includegraphics[width=\linewidth]{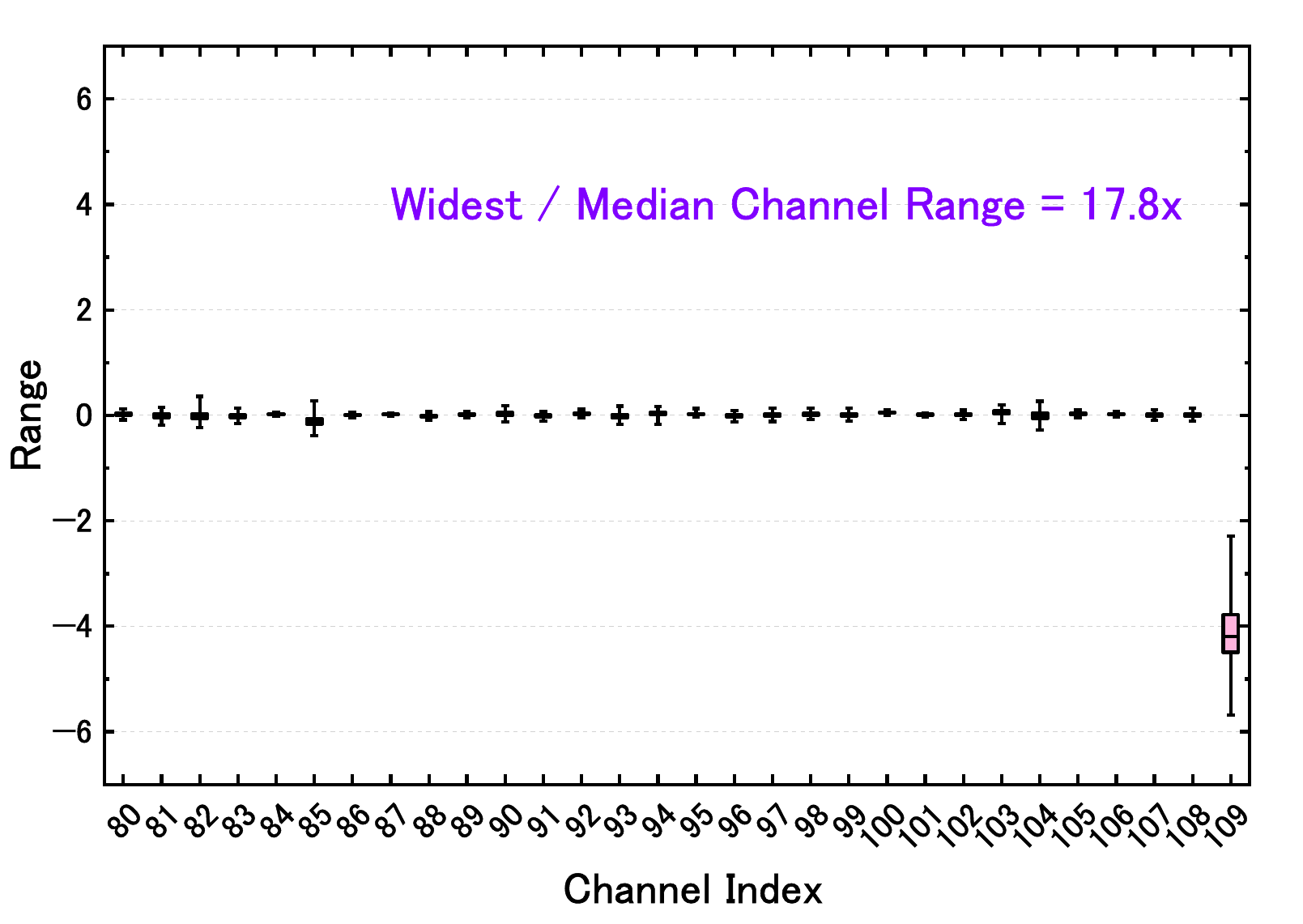}
    \caption{Shape w/o CSR.}
    \label{}
\end{subfigure}
\hfill
\begin{subfigure}{0.24\linewidth}
    \includegraphics[width=\linewidth]{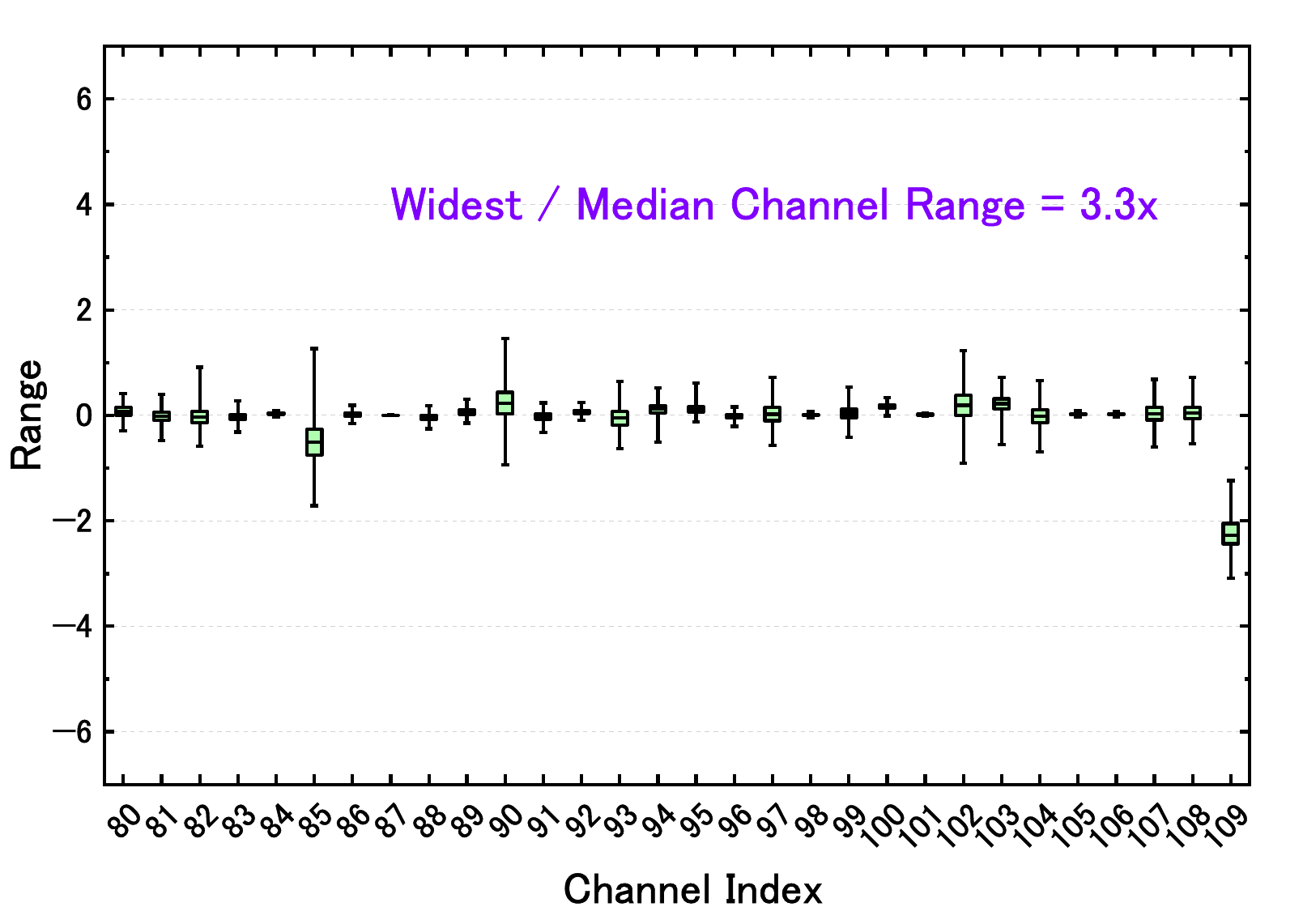}
    \caption{Shape w/ CSR.}
    \label{}
\end{subfigure}
\hfill
\begin{subfigure}{0.24\linewidth}
    \includegraphics[width=\linewidth]{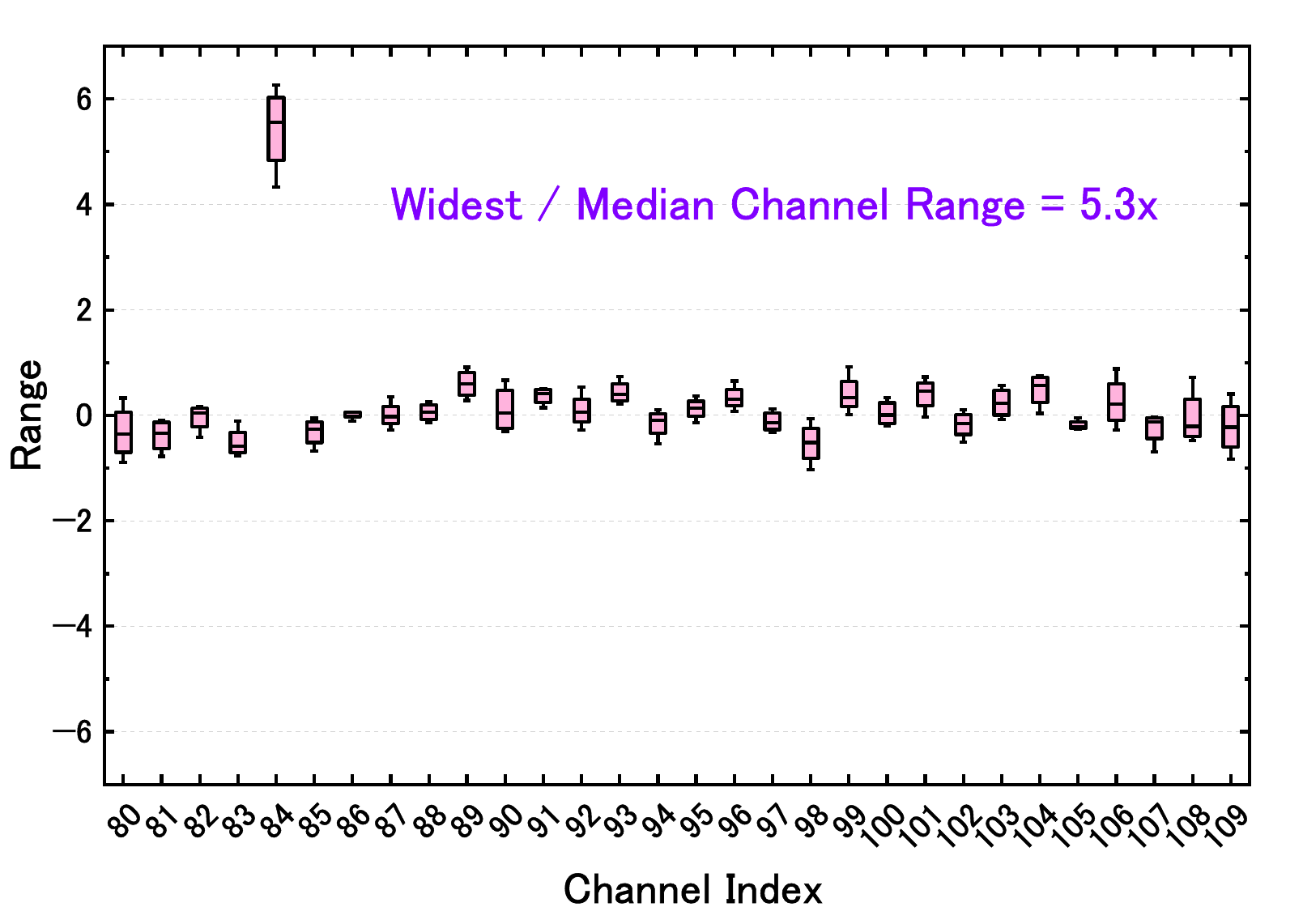}
    \caption{Pose w/o CSR.}
    \label{}
\end{subfigure}
\hfill
\begin{subfigure}{0.24\linewidth}
    \includegraphics[width=\linewidth]{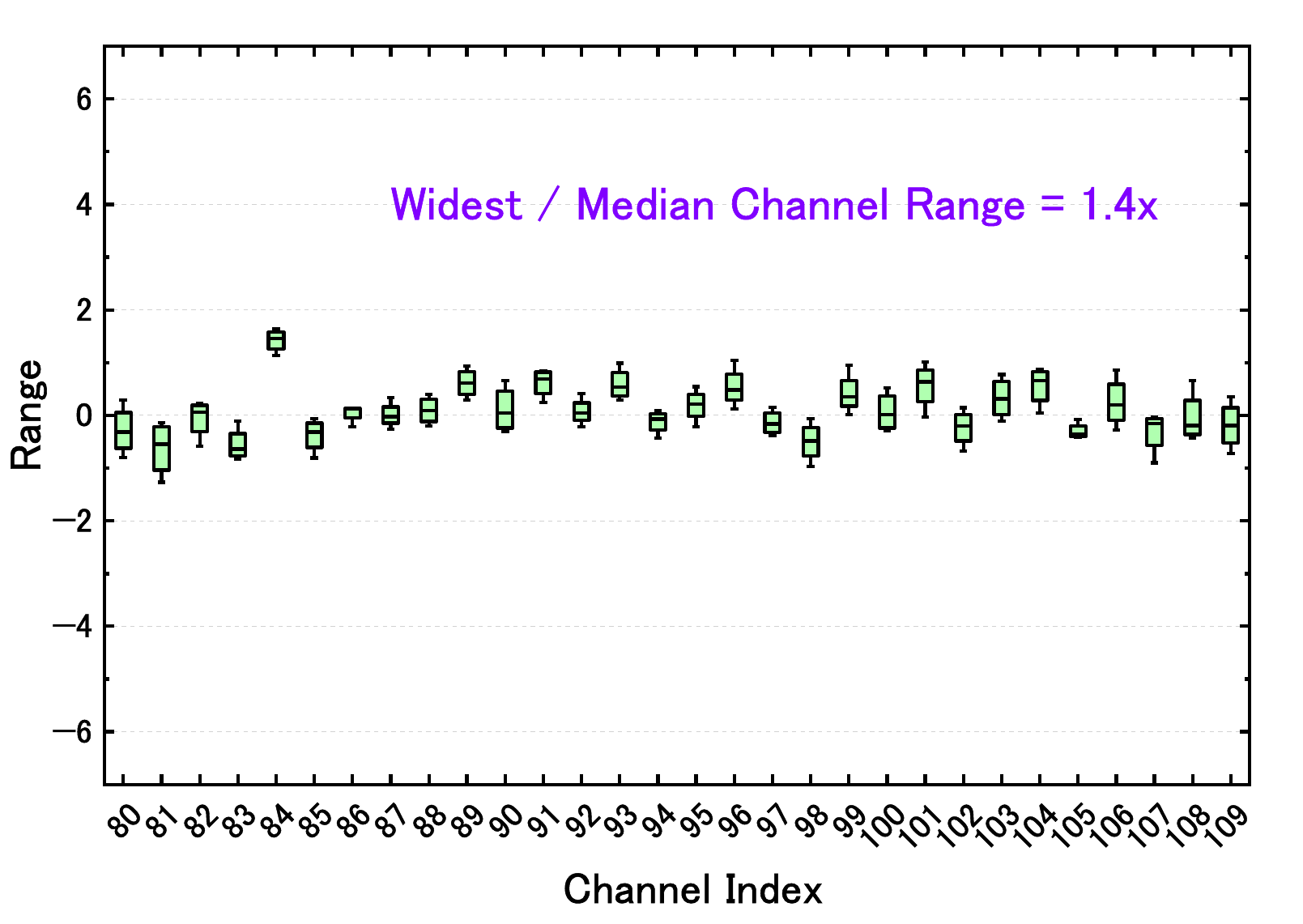}
    \caption{Pose w/ CSR.}
    \label{}
\end{subfigure}
\caption{Activation distributions at the cross-attention query projection of the original SAM3D and PTQ4SAM3D for both shape and pose streams. Activations are collected from 30 consecutive channels in Block 6 of the SS generator (sampling step 13, conditional pass). PTQ4SAM3D substantially reduces inter-channel range disparities, yielding more balanced activation distributions.}
\label{Fig_Appendix_CSR_Effect_LN}
\end{figure}

\textbf{Cross-Attention Query Reshaping.} As shown in Fig.~\ref{Fig_Appendix_CSR_Effect_LN}, the cross-attention query projection activations exhibit particularly pronounced outliers, with a small number of channels dominating the overall activation range. By exploiting the stream-specific LayerNorm parameters, PTQ4SAM3D accommodates the distinct channel-wise activation distributions of the two streams through independent range equalization. Consequently, the maximum-to-median range ratio decreases substantially from 17.8 to 3.3 in the shape stream and from 5.3 to 1.4 in the pose stream, yielding considerably more balanced activation distributions.

Overall, PTQ4SAM3D consistently mitigates inter-channel activation range disparities across all examined reparameterization sites. By reducing the influence of extreme channels on per-token quantization scales, the reshaped distributions allow more effective utilization of the limited quantization levels, particularly under aggressive low-bit quantization. These observations provide further insight into the quantization performance improvements achieved by PTQ4SAM3D without additional inference overhead.

%%%%%%%%%%%%%%%%%%%%%%%%%%%%%%%%%%%%%%%%%%%%%%%%%%%%%%%%%%%%%%%%%%%%%%%%%%%%%%%
%%%%%%%%%%%%%%%%%%%%%%%%%%%%%%%%%%%%%%%%%%%%%%%%%%%%%%%%%%%%%%%%%%%%%%%%%%%%%%%

\end{document}